\pdfoutput=1
\documentclass[11pt]{article}
\usepackage[preprint]{acl}
\usepackage{times}
\usepackage{latexsym}
\usepackage[T1,T2A]{fontenc}
\usepackage[utf8]{inputenc}
\usepackage[main=english,russian]{babel}
\usepackage{microtype}
\usepackage{inconsolata}
\DeclareFontFamilySubstitution{T2A}{ptm}{Tempora-TLF}
\DeclareFontFamilySubstitution{T2A}{zi4}{cmtt}
\usepackage{graphicx}
\newif\ifarxiv
\arxivtrue 

\ifarxiv
    \newcommand{\includefigure}[2][]{%
        \includegraphics[#1]{svg-inkscape/#2_svg-raw.pdf}%
    }
\else
    \usepackage{svg}
    \svgsetup{inkscapeopt={--export-text-to-path}}
    \newcommand{\includefigure}[2][]{%
        \includesvg[#1,inkscapelatex=false]{#2}%
    }
\fi
\usepackage{amssymb}
\usepackage{algorithm}
\usepackage{algpseudocode}
\usepackage{amsmath}
\usepackage{makecell}
\usepackage{multirow}
\usepackage{booktabs}

\usepackage{xcolor}
\usepackage{tabularx}
\usepackage{chngcntr}
\counterwithin{figure}{section}
\counterwithin{table}{section}

\title{SignFlow-SLT: Towards Practical Continuous Russian Sign Language Translation Through Data, Architecture, and Training}
\author{
  Ilya Ovodov \\
  \texttt{iovodov@gmail.com} \\\And
  Petr Surovtsev \\
  \texttt{petr.surovcev@gmail.com} \\\AND
  Marina Bessmertnaia \\
  \texttt{marinapersimmon@gmail.com} \\\And
  Ilia Mistiurin \\
  \texttt{mistyurin.ilya.im@gmail.com} \\\AND
  Maxim Kashirin \\
  \texttt{max.ai.kashirin@gmail.com} \\\And
  Mars Karamov \\
  \texttt{karamov.m55@gmail.com} \\\AND
  Alexander Kapitanov \\
  \texttt{kapitanovalexander@gmail.com} \\\And
  Alexander Nagaev \\
  \texttt{a.o.nagaev.work@gmail.com} \\\AND
  Sber AI, Moscow, Russia
}

\begin{document}
\maketitle
\raggedbottom 

\begin{abstract}
We present SignFlow-SLT, a gloss-free sign language translation system that translates continuous Russian Sign Language (RSL) and Signed Russian (SR) directly from RGB video into written Russian. This work investigates the interplay between training data composition, model architecture, and training strategy in developing practical SLT systems. We construct a large-scale corpus comprising 2.33 million video recordings totaling approximately 6,100 hours and demonstrate the importance of independently formulated utterances by native signers for generalization to natural signing. We introduce a two-level spatiotemporal video encoder and a stagewise training strategy that progressively transitions from isolated sign recognition to translation with lightweight and full-size language models. We demonstrate the benefits of joint training on RSL and Signed Russian. To improve fingerspelling recognition within a unified SLT model, we combine synthetic fingerspelling sequences with an auxiliary spelling task, achieving 94\% in terms of \(1-\mathrm{CER}\) on the Znaki benchmark. Overlapping video chunking, combined with training optimization techniques, enables efficient end-to-end training on long video sequences. We also develop an LLM-based semantic evaluation metric calibrated against human judgments, achieving a Spearman correlation with human ratings of 0.92 compared with 0.57 for BLEU-4. Together, the proposed methods yield a mean semantic translation score on a benchmark of natural RSL utterances of 4.22 on a five-point scale, compared with 4.48 for professional human translations. The model weights and inference code are publicly available.
\end{abstract}

\section{Introduction}
\label{sec:01}

According to the All-Russian Society of the Deaf, Russia has more than 150,000 deaf Russian Sign Language (RSL) users \citep{vogAbout2024}, while the total number of RSL users is estimated at no fewer than 240,000 \citep{hseRSLInterpreters2025}. In 2026, the Society reported approximately 1,250 RSL interpreters working within its network, compared with an estimated demand for 5,000--6,000 interpreters \citep{deafnetVOGInterpreters2026}. This substantial shortage of professional interpreters limits deaf people's access to education, healthcare, social services, financial services, and other essential services.

RSL is a natural language with its own grammar and lexicon, distinct from those of spoken and written Russian. For many RSL users, written Russian is a second language, and proficiency in written Russian varies among RSL users, potentially limiting their access to written information. This makes automatic sign language translation an important accessibility technology.

Alongside RSL, Signed Russian (SR) is used in Russia. SR largely preserves the grammatical structure of spoken Russian. Despite partially overlapping sign vocabularies, RSL and SR differ substantially in syntactic organization \citep{grenoble1992OverviewRussianSign}. At the same time, their shared visual and lexical patterns provide a basis for joint training of translation models.

This work addresses \textit{Sign Language Translation} (SLT): converting videos of continuous signing into written text. Whereas \textit{Isolated Sign Language Recognition} (ISLR) identifies individual signs and  \textit{Continuous Sign Language Recognition} (CSLR) predicts gloss sequences, SLT aims to convey the meaning of signed utterances, including their grammatical, contextual, and spatial relations.

Major SLT challenges include the richness of spatiotemporal information and the need to capture both fine-grained movements and long-range dependencies, sign coarticulation, and variability across signers and recording conditions. Fingerspelling---representing words through sequences of manual alphabet letters---poses an additional challenge.

The scarcity of large-scale gloss-annotated datasets and the high cost of manual gloss annotation have motivated \textit{gloss-free SLT} methods that learn directly from video--text pairs. Recent approaches explore specialized video encoders, vision--language pretraining, and multi-stage training strategies \citep{zhouGlossfreeSignLanguage2023,chen2024C2RLContentContext,chen2024factorized,jiaoVisualAlignmentPretraining2025}. The absence of explicit gloss supervision makes the availability of large, high-quality parallel corpora particularly important.

We present \textbf{SignFlow-SLT}, a system that translates RGB videos of continuous RSL and SR into written Russian without requiring gloss annotations of continuous signing. The system comprises an MViTv2-based spatiotemporal video encoder, a projection module, and an encoder--decoder language model. The video encoder is pretrained on the Logos isolated-sign dataset \citep{ovodovLogosWellTemperedPretrain2025}. We investigate configurations based on mBART and T5Gemma 2.

Our main contributions are as follows.

\textbf{Training corpus construction.} We compiled an RSL and SR corpus containing 2.33 million videos totaling approximately 6,100 hours and covering approximately 50,000 Russian text lemmas. We propose a structured data collection method based on LLM-generated sentences used as recording prompts, crowdsourced recordings, and expert validation. A sentence-ordering algorithm enables progressive expansion of vocabulary coverage and the construction of nested training subsets. We also develop methods for collecting freely formulated utterances, connected texts, and video material from public sources.

\textbf{Training data composition and generalization.} We show that, as the training corpus grows, increasing the naturalness of signed utterances can yield greater gains than further expanding the structured portion of the corpus. Utterances formulated independently by RSL signers make the largest contribution to improved translation of natural signing. YouTube videos also yield substantial gains relative to the amount of additional training data. We also investigate the effect of overlapping signers between training and test sets while maintaining non-overlapping target texts across the training and test sets.

\textbf{Video encoder architecture.} We propose a two-level architecture that combines local spatiotemporal processing with long-range dependency modeling. Experiments on isolated sign recognition demonstrate its advantage over a ResNet-based frame encoder followed by temporal aggregation. We introduce FaceCrop, a face-guided video cropping method that normalizes signer position and scale and improves recognition accuracy.

\textbf{Stagewise training.} We develop a sequential training strategy comprising isolated-sign pretraining of the video encoder, translation training with a lightweight language model, and subsequent transition to a full-size pretrained language model. This strategy improves training effectiveness by gradually increasing task complexity, data volume, and model capacity.

\textbf{Joint training on RSL and SR.} We experimentally demonstrate that, despite grammatical differences between RSL and SR, jointly training on both signing varieties improves RSL translation over training on RSL alone.

\textbf{Fingerspelling recognition within a unified SLT model.} We propose two complementary methods: generating synthetic fingerspelling sequences from recordings of isolated fingerspelled letters and introducing an auxiliary \textit{spelling} task. Combining these methods yields 1\(-\)CER scores of $94.0\%$ with T5Gemma 2 and $91.5\%$ with mBART on the Znaki test set \citep{surovtsevZnakiRussianFingerspelling2026}, without a separate specialized fingerspelling recognition model.

\textbf{Long-video processing and efficient training.} We develop a method that encodes overlapping video chunks and subsequently merges their feature sequences. Combined with activation checkpointing, dynamic batch construction, and computational load balancing in distributed training, it reduces GPU memory requirements and enables processing longer video sequences without further reducing frame rate.

\textbf{Semantic translation evaluation.} We develop an LLM-as-a-judge metric calibrated against expert ratings of translation quality. On approximately 5,000 samples, its Spearman rank correlation with expert scores reaches 0.92, compared with 0.57 for BLEU-4 and 0.64 for ROUGE-L. Among the existing metrics evaluated, COMET \citep{reiCOMETNeuralFramework2020} performs best (0.87), providing an effective alternative to LLM-as-a-judge for large-scale experiments and regular evaluation during training.

Together, these methods substantially improve translation quality for natural signing. On the Free test, a set of videos containing general-topic RSL utterances independently formulated by native signers, the model achieves a mean semantic evaluation score of 4.22 out of 5, compared with 4.48 for professional interpreter translations under the same evaluation protocol. Nevertheless, translation quality remains uneven across subject areas, utterance types, and recording conditions.

The SignFlow-SLT model and software implementation have been released publicly\footnote{\url{https://github.com/ai-forever/SignFlow-SLT}}. Some results reported in this work were obtained using experimental model configurations and may differ from those of the publicly released model.
\section{Related Work}
\label{sec:02}

\subsection{Training Data}

Large-scale parallel corpora for continuous sign language translation differ substantially in their video collection and text annotation procedures. Table~\ref{tab:02-datasets} summarizes major large-scale datasets and widely used SLT benchmarks.

\begin{table}[t]
\centering
\footnotesize
\setlength{\tabcolsep}{3pt}
\caption{Large parallel corpora of continuous signing and standard SLT benchmarks. YouTube-ASL is a subset of YouTube-SL-25.}
\label{tab:02-datasets}
\begin{tabularx}{\columnwidth}{@{}llr>{\raggedright\arraybackslash}X@{}}
\toprule
Dataset & Language & Hours & Reference \\
\midrule
YouTube-SL-25 & Multi. & 3207 & \citep{tanzer2025youtubesl25} \\
JWSign & Multi. & 2530 & \citep{gueuwou2023jwsign} \\
CSL-News & CSL & 1985 & \citep{li2025UniSignUnifiedSign} \\
BOBSL & BSL & 1467 & \citep{albanie2021BBCOxfordBritishSign} \\
YouTube-ASL & ASL & 984 & \citep{uthus2023youtube} \\
OpenASL & ASL & 288 & \citep{shi2022openasl} \\
iSign & ISL & 252 & \citep{joshi2024isign} \\
How2Sign & ASL & 80 & \citep{duarte2021how2sign} \\
CSL-Daily & CSL & 23 & \citep{zhou2021csldaily} \\
PHOENIX-2014T & DGS & 11 & \citep{camgoz2018neural} \\
\bottomrule
\end{tabularx}
\end{table}

YouTube-SL-25 contains 60 hours of Russian Sign Language (RSL; 715 videos from nine channels), while JWSign contains 111 hours of RSL material on religious topics. To our knowledge, no dedicated publicly available RSL parallel corpus of comparable scale exists. Existing linguistic corpora and isolated-sign datasets do not provide the volume of video--text pairs required for SLT \citep{plavunov2026rsl}.

Controlled data collection for SLT typically relies on predefined source texts. In How2Sign, signers translate instructional videos with English subtitles; in CSL-Daily, signers are additionally provided with a reference signing video. This simplifies text annotation and enables control over lexical coverage, but the source text may influence the lexical and grammatical structure of the signed utterances.

Corpora of interpreted television broadcasts (BOBSL, CSL-News) provide large amounts of data but often exhibit limited topical and interpreter diversity. Internet video collections (OpenASL, YouTube-ASL, YouTube-SL-25) provide access to more diverse signing styles, topics, and signers, including naturally produced signing, although the quality and temporal alignment of text annotations vary. JWSign uses parallel translations of religious texts, facilitating cross-linguistic comparisons while constraining the vocabulary and topics. The effects of scaling SLT training with such resources and incorporating additional text corpora have been investigated by \citet{zhang2024ScalingSignLanguage}.

In our alternative data collection approach, native signers freely formulate utterances on a given topic, which are subsequently translated into written Russian. Similar elicitation methods have been used in sign language corpus linguistics (DGS Corpus \citep{schulder2024dgs}; Auslan Corpus \citep{johnston2010auslan}), but their application to large-scale SLT training corpus construction remains largely unexplored. SignFlow-SLT combines this approach with the conventional collection of signed translations of fixed texts, combining the naturalness of freely formulated utterances with controlled annotation quality. Our experiments show that training exclusively on signed translations of predefined texts leads to poor generalization to natural signing, whereas adding freely formulated utterances substantially improves translation quality (Section~\ref{sec:07}).

Corpus size alone does not ensure generalization: overlap in signers or target sentences between training and test sets can lead to overly optimistic performance estimates. These effects are examined by \citet{artiagaRethinkingSignLanguage2025}. We further investigate the effect of signer overlap under a text-disjoint evaluation protocol in Section~\ref{sec:07}.

\subsection{Approaches to Gloss-Free SLT}

Many early sign language translation systems relied on gloss sequences as an intermediate representation, with glosses serving as conventional labels for individual signs. Gloss annotation provides direct supervision for sign recognition but requires expert annotation, while conventional linear gloss sequences do not fully capture the grammatical and spatial structure of signed utterances. Gloss-free SLT instead learns directly from video--text pairs, enabling training on larger corpora without gloss annotations.

GFSLT-VLP \citep{zhouGlossfreeSignLanguage2023} and C2RL \citep{chen2024C2RLContentContext} use vision--language pretraining to bridge the gap between visual and textual representations. Other approaches reporting competitive results on widely used benchmarks such as PHOENIX-2014T and CSL-Daily include FLa-LLM \citep{chen2024factorized}, VAP \citep{jiaoVisualAlignmentPretraining2025}, and Uni-Sign \citep{li2025UniSignUnifiedSign}. Compact representations for long sequences have also been explored, for example the segment-aware encoding of SAGE \citep{lowSAGESegmentAwareGlossFree2025}. Published results must be compared cautiously because differences in pretraining data, model architectures, and evaluation protocols complicate direct comparisons and make it difficult to isolate the effects of individual methodological choices \citep{sincan2025unbiased}.

Many systems use body, hand, and facial keypoints. Keypoint-based representations reduce input dimensionality and can mitigate sensitivity to signer appearance, but keypoint estimation errors, particularly under hand occlusion or rapid finger movements, can result in substantial information loss. Uni-Sign augments pose-based representations with RGB features to compensate for inaccuracies in keypoint estimation. SignFlow-SLT instead processes RGB video directly, eliminating the need for explicit pose estimation and the associated risk of information loss.

A common approach to RGB-based SLT combines a 2D frame-wise encoder with a temporal aggregation module \citep{min2021visual,zhouGlossfreeSignLanguage2023,chen2024C2RLContentContext}. This design can reduce computational costs, but temporal interactions are modeled only after frame-level feature extraction. SignFlow-SLT uses joint spatiotemporal encoding based on MViTv2 \citep{li2022mvitv2}: local spatiotemporal attention reduces computational cost, while subsequent global attention blocks capture long-range temporal dependencies. Section~\ref{sec:04} compares the proposed encoder with a frame-wise architecture and the original MViTv2.

\subsection{Stagewise Training}

Pretraining video encoders on isolated sign recognition and subsequently transferring them to continuous sign language tasks has been explored in prior work \citep{varol2021ReadAttendTemporal,ovodovLogosWellTemperedPretrain2025}.

Subsequent pretraining can involve auxiliary objectives, such as CLIP-style contrastive video--text alignment in GFSLT-VLP \citep{zhouGlossfreeSignLanguage2023} or pseudo-gloss supervision in C2RL \citep{chen2024C2RLContentContext}.

SignFlow-SLT instead uses an intermediate translation training stage with a lightweight language model. A related strategy is used in FLa-LLM \citep{chen2024factorized}, which first trains a visual encoder with a lightweight decoder and subsequently introduces a full-size pretrained LM while keeping the visual encoder frozen. VAP \citep{jiaoVisualAlignmentPretraining2025} also employs a lightweight Transformer, together with visual--textual alignment and pseudo-gloss-to-text translation; in the final stage, the video encoder is trained jointly with a full-size mBART model.

In our experiments, adding CLIP and PseudoGloss to the primary translation objective, separately or together, yielded only marginal and inconsistent improvements in translation quality. By contrast, replacing the intermediate translation objective with the two auxiliary objectives substantially degraded translation quality. Accordingly, the intermediate stage in SignFlow-SLT trains directly for translation.

When transitioning to a full-size LM, both the video encoder and projection module continue to be trained, while the full-size LM is initialized from its original pretrained weights. We hypothesize that the intermediate translation stage produces visual representations better aligned with the language modeling task, thereby reducing the amount of adaptation required from the pretrained LM and helping preserve its linguistic knowledge. The approaches and ablation results are compared in Section~\ref{sec:05}.

\subsection{Multilingual Joint Training}

Prior work has demonstrated the benefits of cross-lingual transfer for both continuous sign recognition \citep{wei2023ImprovingContinuousSign,hu2022CollaborativeMultilingualContinuous,ovodovLogosWellTemperedPretrain2025} and sign language translation \citep{yin2022MLSLTMultilingualSign,zhang2024ScalingSignLanguage,tanzer2025youtubesl25}. Joint training can leverage shared visual patterns across sign languages while increasing the effective amount of training data. In contrast to conventional multilingual SLT, our approach jointly trains on RSL and Signed Russian (SR), which share a substantial portion of their sign vocabulary but differ in grammatical structure. Both are translated into the same target language, written Russian. In addition to expanding the training corpus, SR provides a structurally simpler translation task: its sign order more closely follows Russian word order, and its signs have a more direct correspondence to Russian words. We hypothesize that training on SR facilitates the learning of individual sign representations, partially compensating for the lack of explicit gloss supervision in RSL.

\subsection{Fingerspelling}

Fingerspelling recognition is typically formulated as a standalone task of predicting character sequences from signing videos. Specialized datasets and recognition methods include iterative visual attention to hand regions \citep{shi2019FingerspellingRecognitionWild,korotaevHandReaderAdvancedTechniques2026}. For RSL, Bukva contains videos of isolated fingerspelled letters, while Znaki contains videos of fingerspelled sequences \citep{surovtsevBukvaRussianSign2026,surovtsevZnakiRussianFingerspelling2026}.

Fingerspelling recognition within unified SLT models remains underexplored. To our knowledge, \citep{tanzer2025fingerspelling} is the only prior study specifically addressing fingerspelling within an SLT model. It confirms our observation that SLT models struggle with fingerspelling. The main improvement proposed in this work is the use of a byte-level language model (ByT5). The authors also investigate the incorporation of dedicated fingerspelling data, but report no consistent improvements from these modifications. The reported CER values are broadly comparable to those of our baseline models trained without our proposed fingerspelling-specific techniques described in Section~\ref{sec:08}. However, differences in datasets and evaluation protocols preclude a direct quantitative comparison.

\subsection{Evaluation Metrics}

BLEU and ROUGE are widely used in SLT evaluation, but primarily quantify surface-level lexical overlap rather than semantic equivalence. We show that they are poorly suited as standalone SLT quality measures. Semantically critical errors, such as reversing subject--object relations or substituting a key word in a long sentence, may have only a minor impact on lexical overlap scores, while substantially changing the meaning.

In machine translation, alternatives include learned semantic metrics such as COMET \citep{reiCOMETNeuralFramework2020} and evaluation with large language models. GEMBA \citep{kocmi2023gemba} demonstrates strong agreement between LLM-based evaluation and human judgments of machine translation quality. AutoCalibrate \citep{liu2024calibrating} leverages human judgments to refine evaluation criteria without updating the parameters of the evaluator LLM.

For SLT, an LLM-based evaluator conditioned on 12 manually annotated in-context examples in its prompt was described by \citet{jang2025context}. \citet{yazdani2026evaluation} investigate the sensitivity of BLEU, ROUGE, chrF, BLEURT, and LLM-based metrics to paraphrasing, hallucinations, and variations in text length. LLM-based metrics are generally more sensitive to semantic equivalence, although they may exhibit systematic biases.

We further demonstrate the limitations of BLEU and ROUGE by evaluating their agreement with expert judgments and their ability to assess professional translations. We extend this line of research by systematically calibrating an LLM-based evaluator against ratings from a panel of experts, optimizing the evaluation prompt, selecting in-context examples, and comparing evaluator models, and quantify agreement between automatic metrics and human ratings on an evaluation benchmark comprising approximately 5,000 samples. We also evaluated a locally deployed LLM and COMET as alternatives that reduce reliance on proprietary LLM APIs.
\section{Training Dataset Collection and Construction}
\label{sec:03}

Training continuous sign language translation models requires a dataset of video--text pairs, with a written translation for each video. Compared with isolated sign recognition, continuous SLT must additionally account for interactions between signs, fingerspelling, non-manual components, and context-dependent constructions. Large-scale gloss annotation requires substantial expert effort. We therefore adopt a gloss-free approach.

For SignFlow-SLT, we constructed a large-scale corpus pairing RGB videos of Russian Sign Language (RSL) and Signed Russian (SR) with corresponding written Russian texts. Continuous signing videos were not gloss-annotated: each sample was paired only with text conveying the meaning of the signed utterance.

Initially, the corpus was constructed by sentence generation using large language models (LLMs), followed by recording on a crowdsourcing platform. As the project progressed, additional sources were introduced: freely formulated utterances, connected multi-sentence texts, dialogues, and videos from public platforms. These sources differ in both vocabulary and recording conditions.

The impact of different data collection methods on training effectiveness is investigated in Section~\ref{sec:07}.

By November 2026, the latest corpus version, V19, had reached the scale reported in Table~\ref{tab:03-corpus-overview}. Table~\ref{tab:03-corpus-stats} provides statistics for individual corpus versions. The final models presented in this report were trained on V18.

For evaluation, we constructed the V8\_2K benchmark
by restricting the V8 validation set to the 2,000 most
frequent lemmas. The resulting benchmark comprises
10,318 video clips and 3,662 unique target sentences.

\begin{table}[t]
\centering
\small
\caption{V19 corpus statistics (rounded values).}
\label{tab:03-corpus-overview}
\begin{tabular}{lr}
\toprule
Measure & Value \\
\midrule
Videos & 2.33M \\
Total duration & 6,136 h \\
Unique Sentences & 1M \\
Lemmas & 50.4k \\
\bottomrule
\end{tabular}
\end{table}

\begin{table*}[t]
\centering
\caption{Corpus statistics by version. Unique sentence counts for RSL and SR are not additive because some sentences occur in both subsets. Percentage values refer to video counts rather than unique sentence counts.}
\label{tab:03-corpus-stats}
\begin{tabular}{p{6cm}cccc}
\toprule
\textbf{Measure} & \textbf{V8} & \textbf{V15} & \textbf{V18} & \textbf{V19} \\
\midrule
Total videos & 349k & 1\,293k & 2\,158k & 2\,327k \\
Total video duration (h) & 955 & 3,267 & 5,624 & 6,136\\
Total unique sentences & 115k & 334k & 866.1k & 1\,022k\\
Total signers & 304 & 462 & 551 & 564 \\
RSL corpus (unique sentences / share of videos, \%) & 24.4k / 44\% & 188k / 43\% & 441k / 43\% & 505k / 43\%\\
SR corpus (unique sentences / share of videos, \%) & 101k / 56\% & 317k / 57\% & 685k / 57\% & 778k / 57\%\\
Training set (unique sentences / share of videos, \%) & 89.7k / 83\% & 263.5k / 80\% & 702.3k / 80.4\% & 825k / 80\% \\
Validation set (unique sentences / share of videos, \%) & 25.3k / 17\% & 70.5k / 20\% & 163.8k / 19.6\% & 197k / 20\% \\
\bottomrule
\end{tabular}
\end{table*}

\subsection{Structured Generation of Text Prompts}
\label{subsec:structured-collection}

We first constructed a pool of text prompts for video recording.

We started with a frequency list of approximately 20,000 Russian lemmas. For each lemma, an LLM generated 20 sentences in conversational and formal business styles, without domain-specific constraints. Lemma frequencies in the existing corpus were also taken into account to guide sentence generation.

\begin{figure}[t]
\centering
\includefigure[width=\columnwidth]{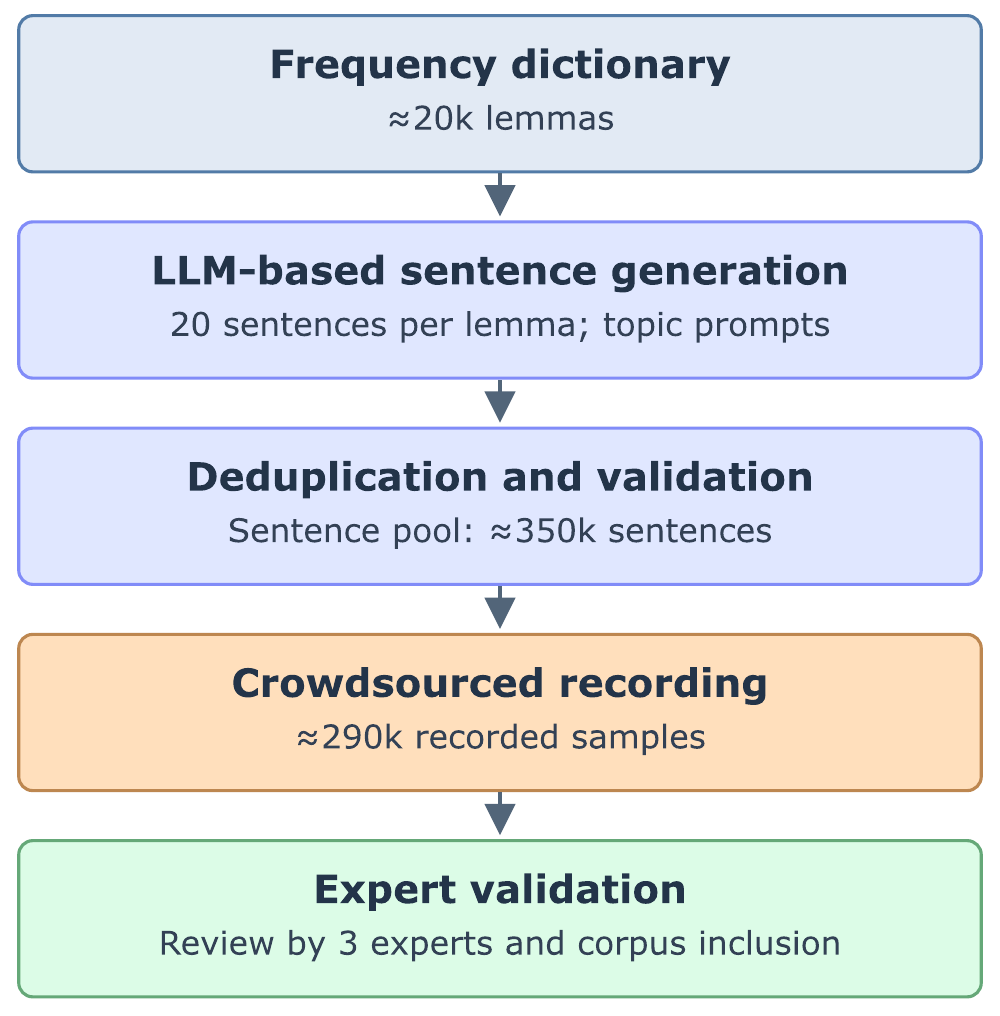}
\caption{Structured video corpus construction based on sentence generation.}
\label{fig:structured-collection}
\end{figure}

After generation, duplicate sentences were removed, RSL experts assessed whether the sentences were suitable for translation and recording, and lemma frequencies were balanced. This yielded a pool of approximately 350,000 text samples, of which about 290,000 samples had been recorded at the stage under consideration. Figure~\ref{fig:structured-collection} shows the overall pipeline. These figures describe a particular stage of data collection rather than the final corpus size.
Lemma frequency balancing reduced the number of sentences whose lemmas were all already frequent in the corpus. For each sentence, we computed the minimum corpus-wide frequency of its lemmas and removed the sentence if this minimum exceeded 200.

In addition to general lexical coverage, specialized prompts were generated for banking, urban life, family relationships, and cafes. Based on model error analysis and expert feedback, we also increased the representation of interrogative and negative constructions, fingerspelling, and numerical information.

\subsection{Sentence Reordering and Nested Corpus Versions}
\label{subsec:corpus-ordering}

An initial objective was to construct a sequence of nested subsets from the complete sentence pool. The objective was to maximize contextual diversity within a limited vocabulary, facilitating training on smaller subsets. To achieve this, we proposed a structural method for the dataset collection.

To construct nested corpus versions, we reordered the generated sentences to maximize contextual diversity while limiting vocabulary growth. The objective was to introduce previously unseen lemmas as slowly as possible as samples were added sequentially.

\begin{figure}[t]
\centering
\includefigure[width=0.94\linewidth]{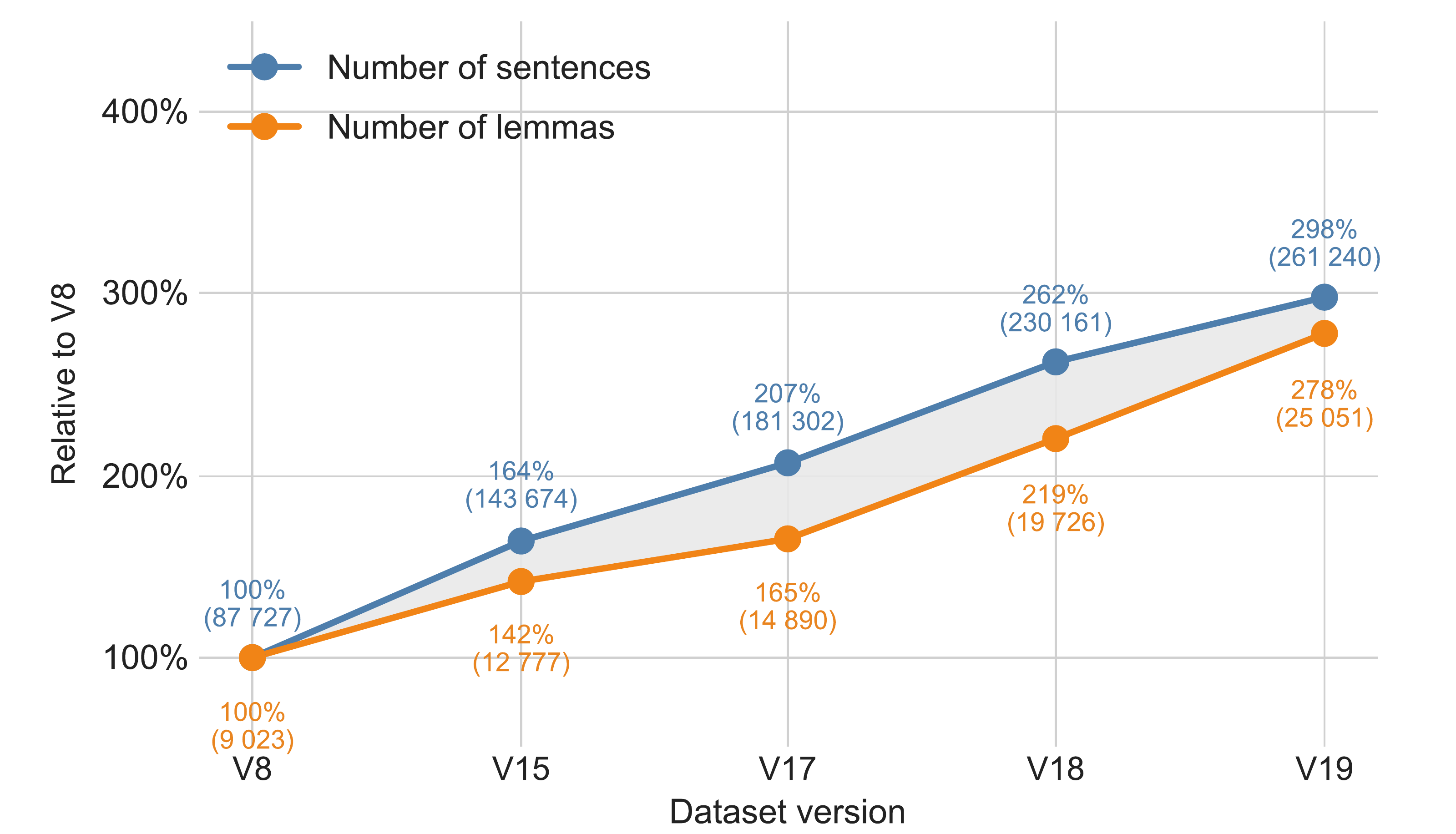}
\caption{Sentence pool size and vocabulary size at different stages of data collection, with statistics for the first stage of controlled LLM sentence generation.}
\label{fig:sents_lemms}
\end{figure}

Let \(S=\{s_1,\ldots,s_N\}\) be the reordered sequence of prepared sentences, \(L(s)\) the set of lemmas in sentence \(s\), and \(V_k\) the vocabulary of the first \(k\) selected sentences:
\begin{equation}
V_k=\bigcup_{i=1}^{k}L(s_i).
\label{eq:corpus-vocabulary}
\end{equation}
A natural measure of vocabulary growth is
\begin{equation}
\Delta(s\mid V_k)=\lvert L(s)\setminus V_k\rvert.
\label{eq:corpus-novel-lemmas}
\end{equation}
Prioritizing samples with small \(\Delta\) yields a sequence of nested subsets
\begin{equation}
D_1\subset D_2\subset\cdots\subset D_m,
\label{eq:corpus-nested}
\end{equation}
with a progressively expanding vocabulary. This ordering controls the growth of lexical complexity and allows intermediate corpus versions to be used at successive training stages, as discussed in Section~\ref{sec:05}. Figure~\ref{fig:sents_lemms} shows dataset growth across versions, presenting statistics for the first stage of controlled LLM sentence generation.

\subsection{Crowdsourced Recording and Expert Validation}
\label{subsec:annotation-validation}

Videos were recorded through the TagMe crowdsourcing platform. Deaf and hard-of-hearing people, as well as sign language interpreters and teachers, were eligible to participate.
All signers were admitted after reviewing the instructions and successfully completing test tasks for the respective signing system. Under the structured collection protocol, signers received a text and recorded its content in RSL or SR. To reduce erroneous or fraudulent submissions, videos were recorded directly using the camera rather than uploaded from a media library.

Quality was controlled at two levels. Technical checks excluded excessively short videos and recordings with insufficient resolution or frame rate; the source videos were converted to a common format for further processing. Content validation assessed whether the signed utterance matched the text prompt. Under the initial validation protocol, each video was reviewed by three experts and accepted by majority vote. To increase the likelihood of obtaining a correct recording for each prompt, the same prompt was assigned to multiple signers.

Expert validation, however, became the main bottleneck in collection speed and cost. Two methods for reducing this workload were subsequently evaluated.

\paragraph{Selective validation of reliable signers.}
Signers eligible for partial validation had submitted more than 2,000 videos with an acceptance rate of at least 90\%. Fifteen RSL signers and 24 SR signers met these criteria. Experts subsequently checked 10\% of their new submissions. Signers whose acceptance rates declined were removed from the partial validation scheme. Under this method, approximately 105,000 videos (220 hours of video) were accepted. Based on an average review time of 23 seconds per expert per video, this approach saved approximately 1,800 hours of expert work, equivalent to about 8 hours per hour of video.

\paragraph{Automatic preliminary validation.}
Each new video was translated by the current model, and the resulting text was compared with the original prompt after lemmatization. Lexical agreement between the translation and the prompt was measured using lemma-set intersection over union (IoU):
\begin{equation}
\operatorname{IoU}_{L}(A,B)=\frac{\lvert A\cap B\rvert}{\lvert A\cup B\rvert},
\label{eq:lemma-iou}
\end{equation}
where \(A\) is the set of lemmas in the original text and \(B\) is the set of lemmas in the automatic translation. If \(\operatorname{IoU}_{L}>0.9\), the sample was accepted automatically; otherwise, it was sent for expert review. By November 2026, approximately 32,000 videos (72 hours of video) had been collected using this method, saving 576 hours of annotation time, based on an estimated 8 hours of expert work per 1 hour of video.

Lemma matching does not guarantee semantic equivalence: swapping the subject and object, omitting negation, and other errors can alter meaning despite nearly identical lemma sets. Furthermore, using the current model for selection may bias the training corpus toward samples it already translates successfully. Automatic validation therefore cannot be regarded as an independent expert assessment of data quality.

\subsection{Freely Formulated Utterances}
\label{subsec:free-collection}

Despite its lexical diversity, structured data collection protocol has a fundamental limitation: the LLM generates texts in written Russian, which signers then translate into sign language. Such recordings do not always reflect how RSL users naturally formulate their own utterances.

This limitation became apparent when evaluating the model on a test set in which signers formulated their own messages (the Free test): translation quality was substantially lower than on recordings based on LLM-generated prompts (the Golden test). A detailed comparison of the benchmarks and experimental results is presented in Sections~\ref{sec:07} and~\ref{sec:10}.

In the new collection protocol, the LLM provided a topic or real-life situation rather than a complete sentence. Signers formulated their own utterances, recorded them in sign language, and provided written translations. Topic prompts proved useful: without topic constraints, participants tended to produce similar utterances, reducing lexical and grammatical diversity.

To better approximate real-world video capture conditions, we also relaxed recording constraints: the phone could be held in one hand, the camera could move, and individual signs could be partially outside the frame. This increased diversity in both content and visual conditions.

By November 2026, this dataset comprised approximately 636 hours of video and 270,000 unique sentences, accounting for about 10\% of the total corpus duration and 27\% of its unique sentences.

\subsection{Connected Texts and Dialogues}
\label{subsec:long-text-collection}

Initially, most collected videos contained individual sentences. To train translation models on longer utterances, we collected connected texts: an LLM generated thematically related stories and dialogues, predominantly comprising three to five sentences, which signers recorded in a single video.

A practical limitation was the need to memorize a relatively long text prompt. When recording with a phone, the signer stands at a distance from the device, making it difficult to read the text from the screen; even longer messages may require a teleprompter.

For the connected text material specifically, 44,840 videos totaling approximately 210 hours were collected. The average video duration was 17 seconds, nearly twice that of the earlier short recordings. This connected-text source accounted for approximately 3.4\% of the corpus duration.

\subsection{Corpus Construction from YouTube Videos}
\label{subsec:youtube-collection}

Publicly available videos containing signing provided an additional data source. Compared with crowdsourced recordings, they offer greater diversity of topics, signers, settings, and communication styles. However, their preparation requires detecting signing intervals and matching them with correct written translations.

\begin{figure}[h]
\centering
\includefigure[width=\columnwidth]{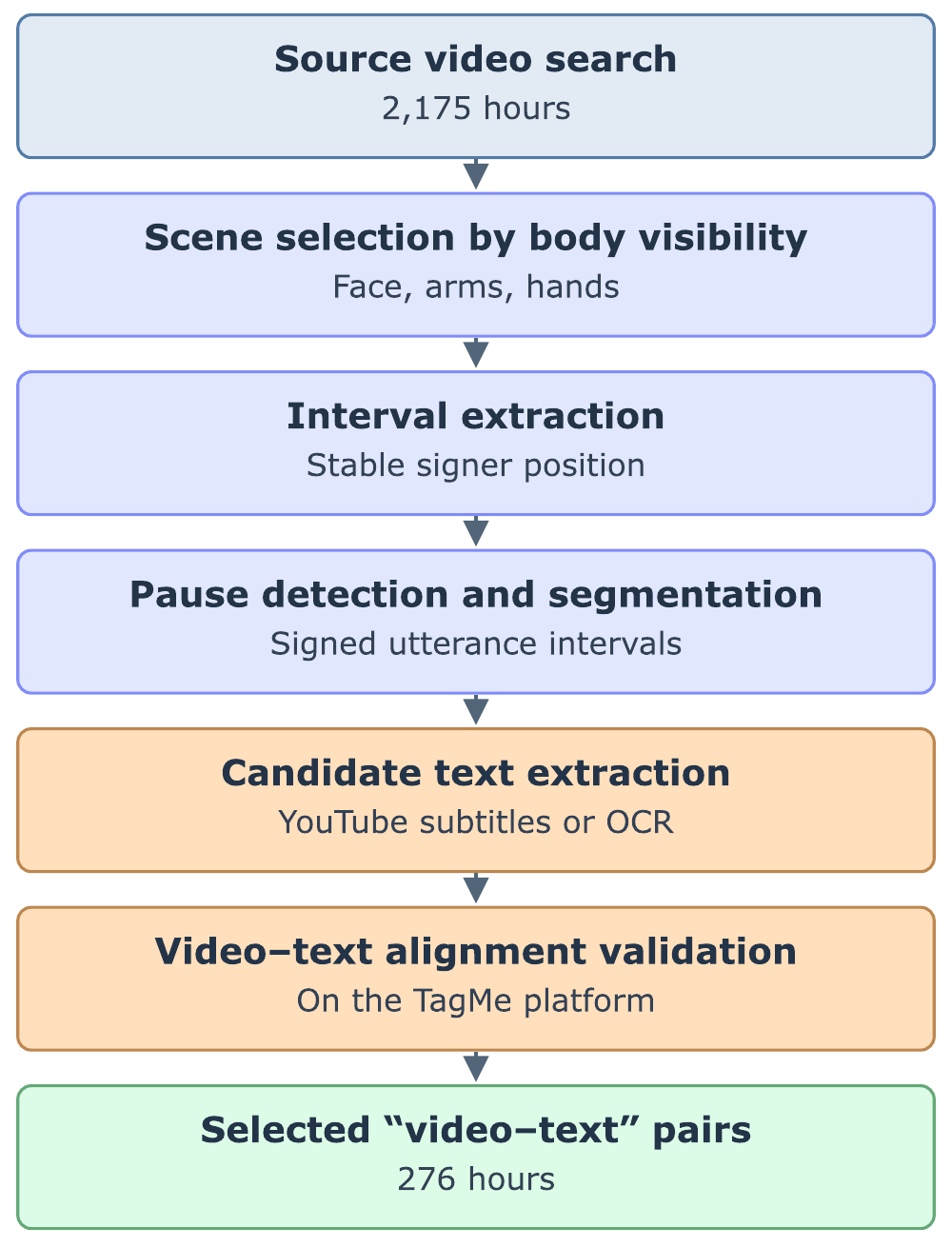}
\caption{YouTube corpus processing pipeline: from source videos to validated video--text pairs.}
\label{fig:youtube-pipeline}
\end{figure}

\begin{figure*}[t]
\centering
\includefigure[width=0.94\linewidth]{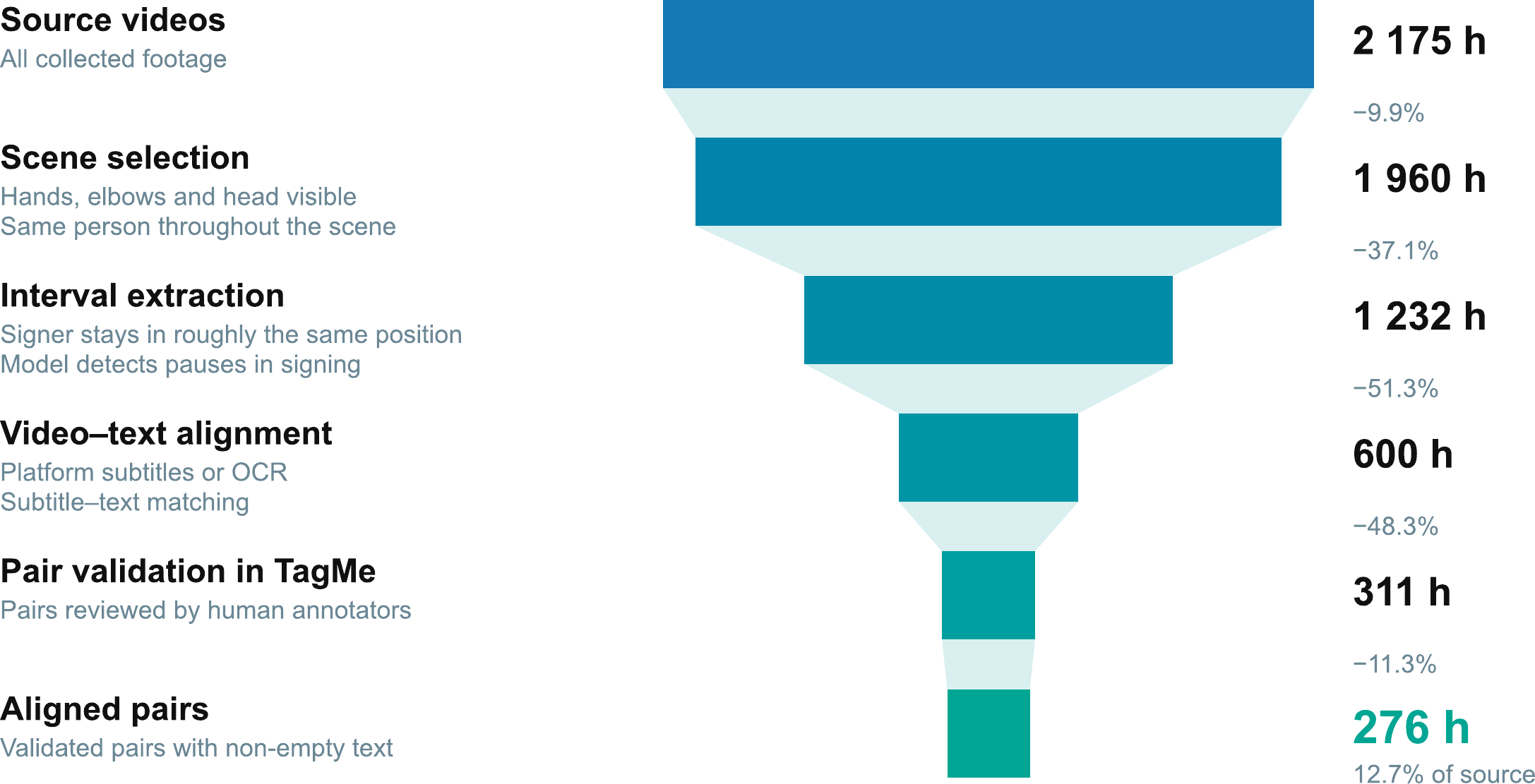}
\caption{Quantitative breakdown of YouTube data across filtering stages.}
\label{fig:youtube_items}
\end{figure*}

Videos were searched using tags related to RSL and sign languages. Initially, 2,175 hours of video were identified. Processing followed a sequential pipeline (Figure~\ref{fig:youtube-pipeline}). We then identified intervals in which the signer's position within the frame remained relatively stable. A dedicated pause detection model was used to segment long signing sequences (Figure~\ref{fig:youtube_items}).

Short video segments were matched with candidate texts from YouTube subtitles or on-screen text extracted using OCR. The correspondence between videos and candidate texts was validated on TagMe. Reviewers could indicate that no signing was present or that none of the proposed translations was suitable.

The resulting segments were typically 15--40 seconds long. Filtering and alignment validation yielded approximately 276 hours, or 12.7\% of the original video duration.

\subsection{Final Training Corpus Composition}
\label{subsec:corpus-composition}

The final training corpus combines sign language videos recorded by participants in response to our prompts with videos collected from YouTube and processed by our team. Each source serves a distinct purpose: structured data collection protocol provides controlled lexical coverage, free-form collection increases the diversity of natural utterances, connected texts improve the representation of long sequences, and YouTube adds diverse topics and recording conditions.

\begin{figure}[h]
\centering
\includefigure[width=\columnwidth]{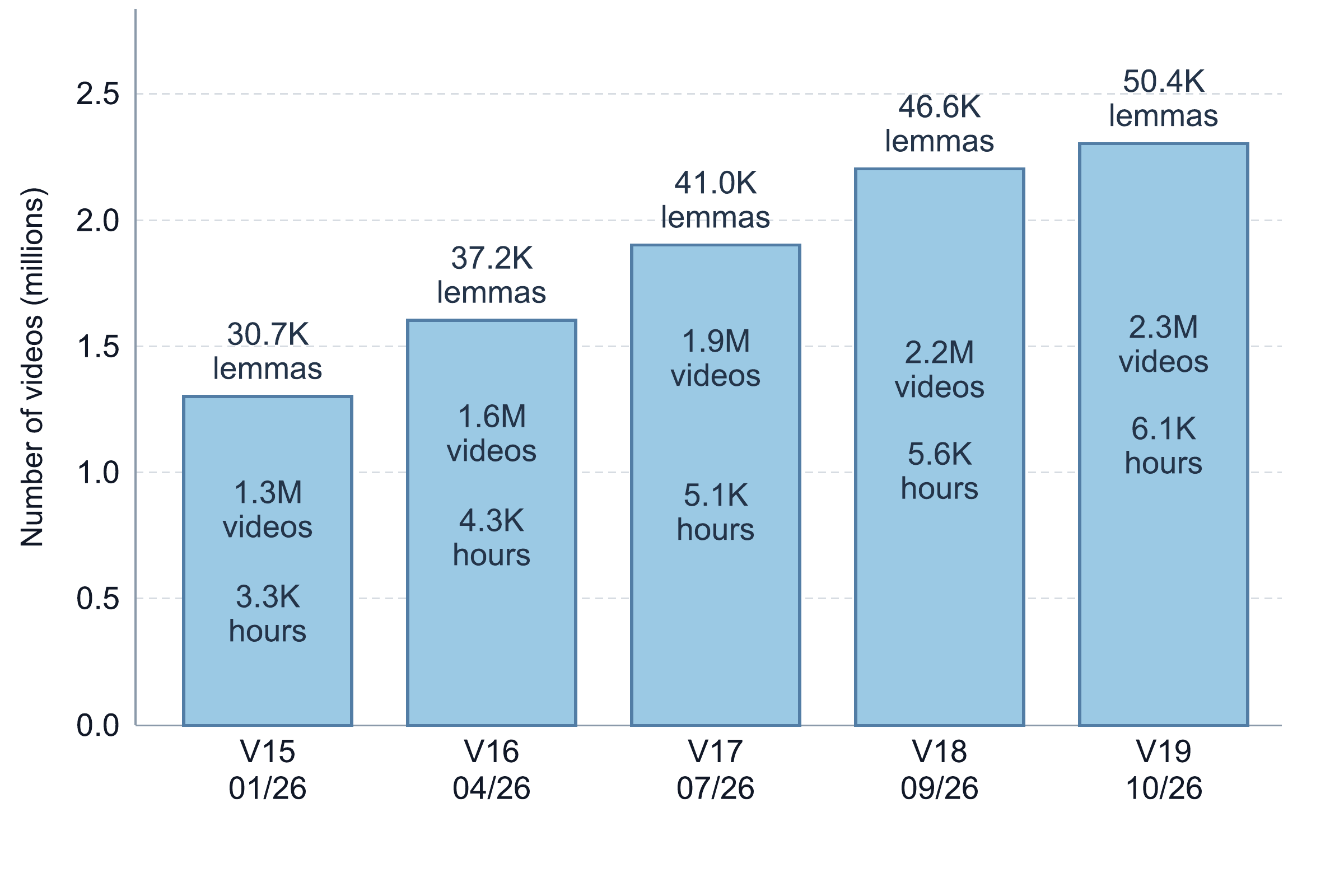}
\caption{Corpus growth across versions (number of videos, hours, and lemma vocabulary size).}
\label{fig:data_versions}
\end{figure}

Corpus growth across versions is shown in Figure~\ref{fig:data_versions}. Table~\ref{tab:03-corpus-sources} summarizes the contributions of the individual data sources.

\begin{table*}[t]
\centering
\small
\caption{Composition of the V19 corpus by data source.}
\label{tab:03-corpus-sources}
\begin{tabularx}{\textwidth}{@{}l l X@{}}
\toprule
Source & Reported volume & Purpose and characteristics \\
\midrule
Structured LLM prompts & approx. 5,014 h & Controlled lexical coverage and targeted constructions.\\
Free-form collection & approx. 636 h & Utterances independently formulated by signers in response to topic prompts.\\
Connected texts & approx. 210 h & Videos containing several thematically related sentences.\\
YouTube & approx. 276 h & Natural videos with diverse signers, conditions, and topics.\\
\bottomrule
\end{tabularx}
\end{table*}

\subsection{Corpus Limitations}
\label{subsec:dataset-limitations}

Despite its substantial size, the corpus has several limitations. First, topic and vocabulary distributions depend on LLM prompts and signer preferences, so corpus size does not guarantee uniform coverage of all areas of everyday communication. Second, recording a prepared Russian text may differ substantially from independently formulating a message in RSL. Third, automatic validation may bias the corpus toward samples that the current model already translates accurately. Finally, YouTube videos may contain segmentation and subtitle alignment errors.

The contribution of different data sources to translation quality was investigated through ablation experiments in Section~\ref{sec:07}.

\section{SignFlow-SLT Architecture}
\label{sec:04}
\subsection{Overall Architecture}
SignFlow-SLT is an end-to-end gloss-free SLT model that translates continuous RGB signing videos into written Russian.

\begin{figure*}[t]
\centering
\includefigure[width=\textwidth]{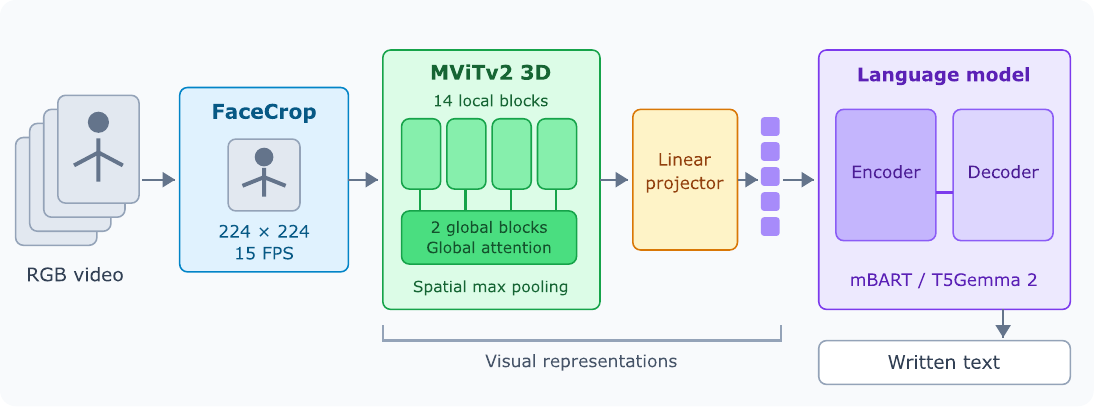}
\caption{Overall architecture of SignFlow-SLT.}
\label{fig:fig_04_01_Architecture}
\end{figure*}

The architecture comprises FaceCrop preprocessing, a spatiotemporal video encoder, a trainable projector, and a pretrained encoder--decoder language model (Figure~\ref{fig:fig_04_01_Architecture}).

The video encoder is based on MViTv2 \citep{li2022mvitv2} and is trained using our previously developed ISLR pipeline \citep{kvanchiani2024TrainingStrategiesIsolated,ovodovLogosWellTemperedPretrain2025}. SignFlow-SLT introduces two improvements:
\begin{itemize}
\item FaceCrop to increase the effective spatial resolution of informative regions;
\item separation of attention into local and global levels.
\end{itemize}
For SLT, an ordered sequence of video tokens replaces the single representation used for classification. Training proceeds in stages, starting with ISLR (Section~\ref{sec:05}).

\subsection{Video Preprocessing Including FaceCrop}
Input videos recorded at 30~fps are temporally subsampled to 15~fps by retaining every second frame. The video encoder operates at this reduced frame rate.

Resizing the entire frame may leave insufficient spatial detail in the hands and face to recognize handshapes, fingerspelling, and non-manual features. FaceCrop determines the cropping region from the position and size of the face, preserving the relative spatial arrangement of the hands, head, and torso.

\begin{figure*}[t]
\centering
\includefigure[width=\textwidth]{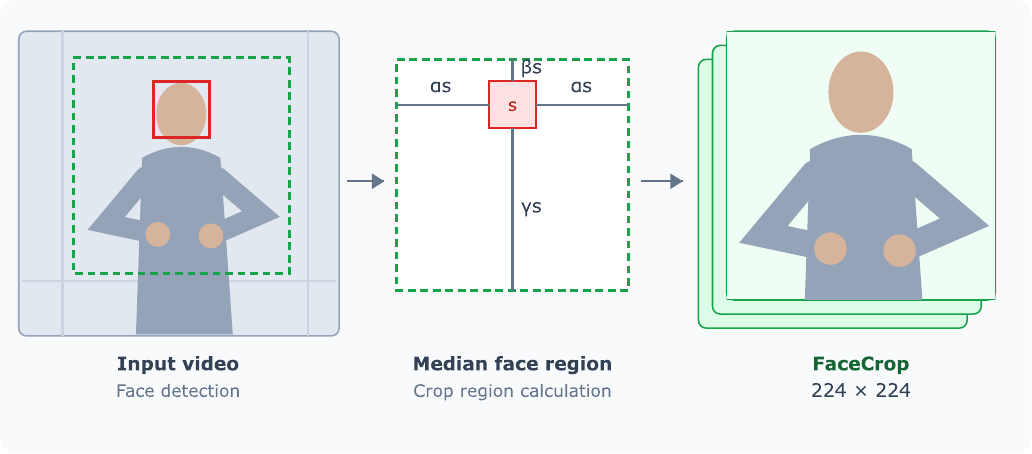}
\caption{Illustration of the FaceCrop preprocessing procedure. Red indicates the face region and green the cropping region. Proportions are schematic.}
\label{fig:fig_04_02_FaceCrop}
\end{figure*}

The face is detected using YuNet \citep{wu2023yunet}\footnote{\url{https://github.com/opencv/opencv_zoo/tree/main/models/face_detection_yunet}} in five reference frames sampled at 30\%, 40\%, 50\%, 60\%, and 70\% of the video duration. Detected face bounding boxes are converted to squares, and their median coordinates and side length are computed. Let $(x_f,y_f)$ denote its upper-left corner and $s_f$ its side length. The crop boundaries are defined as:
\begin{equation}
\begin{aligned}
x_l&=x_f-\alpha s_f,&x_r&=x_f+(1+\alpha)s_f,\\
y_t&=y_f-\beta s_f,&y_b&=y_f+(1+\gamma)s_f.
\end{aligned}
\end{equation}
The asymmetric vertical margins accommodate the signing space below the face (Figure~\ref{fig:fig_04_02_FaceCrop}). The same cropping region is applied to all frames to ensure spatial stability.

During training, the coefficients are $\alpha=1.85$, $\beta=0.85$, and $\gamma=2.85$. The region is resized to $300\times300$ and cropped to $224\times224$ after augmentation. At inference time, CenterCrop is used, which is geometrically equivalent to directly resizing the region to $224\times224$ with coefficients $\alpha'\approx1.25$, $\beta'\approx0.25$, and $\gamma'\approx2.25$.

Padding is applied where the cropping region extends beyond the image boundaries. If no face is detected, the image is padded to a square, resized to $300\times300$ and center-cropped. The encoder receives RGB video rather than keypoints.

\subsection{Two-Level Video Encoder Architecture}
\subsubsection{Hierarchical Structure of Sign Language Representations}
Continuous signing exhibits hierarchical structure at multiple temporal scales: low-level articulatory features (including handshapes, movements, and non-manual features), signs as structured combinations of articulatory features, and utterance semantics determined by interactions between signs, grammar, and context. Movement recognition primarily relies on local temporal context, whereas sign-level representations and translation benefit from progressively longer context. Translation requires the entire utterance because sign order may differ from word order.

Hierarchical representation learning has been explored in TSPNet \citep{li2020tspnet}, which uses a temporal semantic pyramid, and SignLLM \citep{gong2024llms}, which employs two levels of discrete visual representations before the language model.

\begin{figure*}[t]
\centering
\includefigure[width=\textwidth]{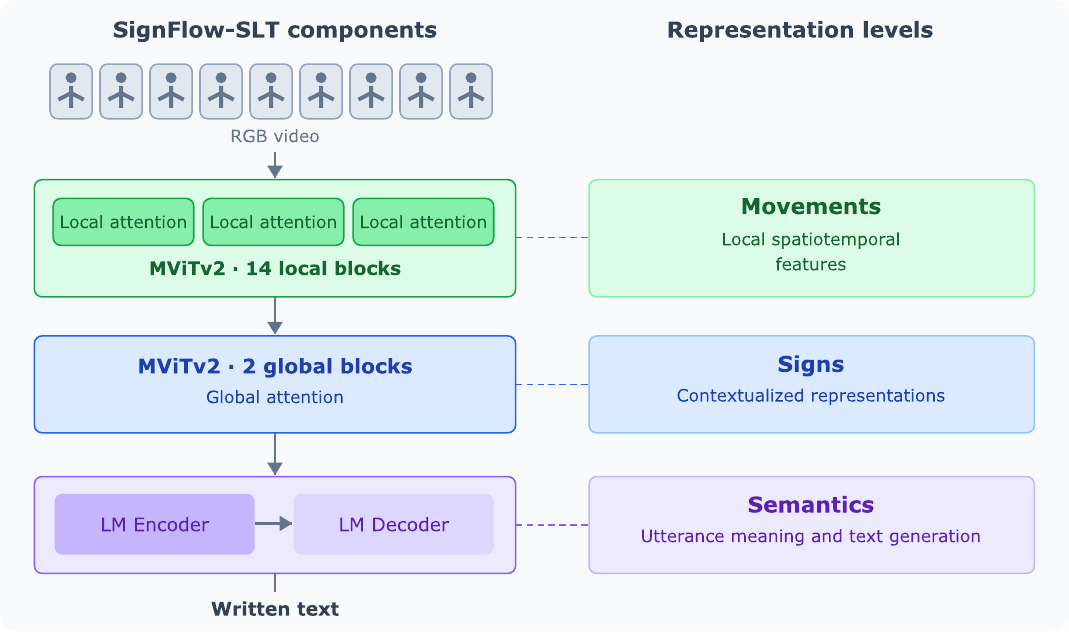}
\caption{Conceptual correspondence between architectural components and levels of sign language organization. Dashed lines indicate the hypothesized functional correspondence.}
\label{fig:fig_04_03_Hierarchy}
\end{figure*}

SignFlow-SLT takes a different approach, combining a two-level spatiotemporal video encoder with an encoder--decoder LM (Figure~\ref{fig:fig_04_03_Hierarchy}). Local blocks focus on movement features, global blocks integrate them into contextualized sign representations, and the LM models semantic dependencies and generates text. This constitutes an architectural inductive bias rather than an experimentally established correspondence with linguistic levels. Unlike SignLLM, our approach does not use explicit discretization; ISLR pretraining facilitates the formation of intermediate representations (Section~\ref{sec:05}).

\subsubsection{Modification of MViTv2}
A common approach in CSLR and SLT is to model spatial and temporal dependencies separately: a two-dimensional CNN independently extracts frame-level features, which are subsequently aggregated over time using one-dimensional convolutions, recurrent networks, or attention \citep{min2021visual,hu2022CollaborativeMultilingualContinuous,zhouGlossfreeSignLanguage2023,chen2024C2RLContentContext,lowSAGESegmentAwareGlossFree2025}.

Because information from neighboring frames interacts only after frame-level representations have been formed, spatial information important for movement recognition may be lost.

The SignFlow-SLT video encoder jointly models spatial and temporal dependencies from its early layers. Different attention spans at different levels limit computational cost.

\begin{figure*}[t]
\centering
\includefigure[width=\textwidth]{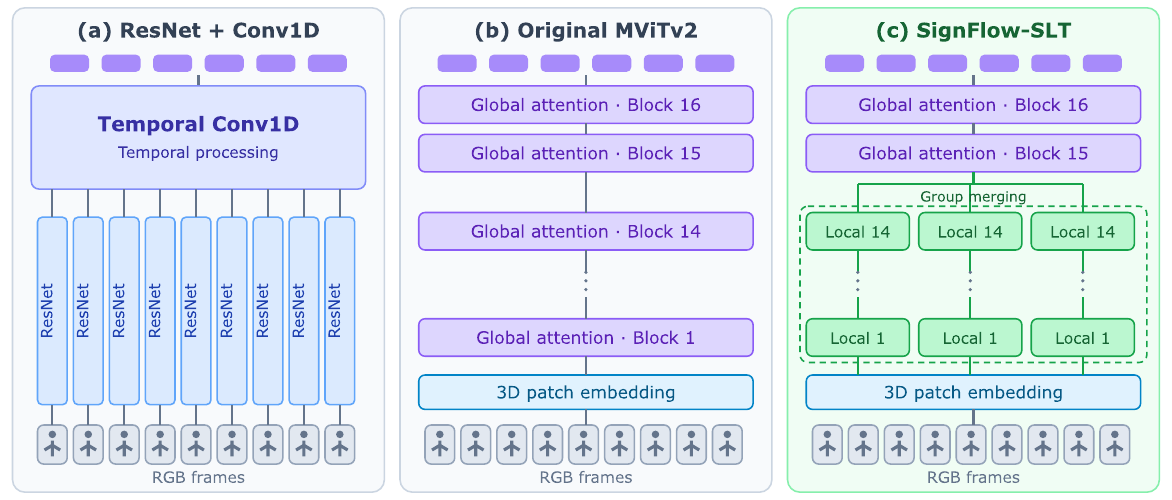}
\caption{Comparison of ResNet + Conv1D (a), the original MViTv2 (b), and the two-level SignFlow-SLT video encoder (c). Grouping is performed after 3D patch embedding.}
\label{fig:fig_04_04_Encoders}
\end{figure*}

The 16 blocks in SignFlow-SLT are divided into two levels (Figure~\ref{fig:fig_04_04_Encoders}):
\begin{itemize}
\item Local Spatiotemporal Attention: after 3D patch embedding, the sequence is divided into non-overlapping groups of three temporal elements. The first 14 blocks process these groups independently.
\item Global Spatiotemporal Attention: the representations are combined in their original temporal order; the final two blocks attend to the entire sequence being processed.
\end{itemize}
The groups are folded into the batch dimension and processed by a transformer with shared parameters; the inverse transformation is applied before the first global block.

\subsubsection{Computational Complexity and Long Videos}
For fixed spatial dimensions, the global attention computation scales quadratically with temporal sequence length: $O(T^2)$, where $T$ is the temporal sequence length after 3D patch embedding. With local attention, the sequence is divided into $T/g$ groups of size $g$, yielding a total complexity of $O((T/g)\cdot g^2)=O(Tg)$. In the first 14 blocks, complexity is linear in sequence length for fixed $g$. This configuration was selected based on ISLR experiments that showed only a small decrease in accuracy when local attention was used in most blocks.

Complexity remains quadratic in the final two blocks. For long videos, we use chunking: the encoder processes overlapping chunks independently, and their tokens are merged according to their temporal positions and overlaps. The LM receives a single sequence and can model dependencies between distant chunks (Section~\ref{sec:09}). Non-overlapping local groups within MViTv2 and overlapping chunks are distinct mechanisms.

\subsection{Experimental Analysis of the Architecture}
\label{sec:04:ablation}
ISLR experiments allow us to compare video encoder configurations without the influence of the language model.
\subsubsection{Comparison of Video Encoders and the Effect of FaceCrop}
We compared two video encoder architectures representing joint and separate approaches to spatial and temporal modeling on the Logos dataset \citep{ovodovLogosWellTemperedPretrain2025}, following the experimental setup described therein.
For comparison, we used a ResNet50 + Conv1D video encoder similar to that employed in GFSLT-VLP \citep{zhouGlossfreeSignLanguage2023}.
The MViT-S-based encoder achieves substantially higher accuracy than ResNet50 + Conv1D (97.6\% vs. 85.8\%).

We first evaluated FaceCrop using the ISLR training setup of \citet{kvanchiani2024TrainingStrategiesIsolated}. Following \citet{ovodovLogosWellTemperedPretrain2025} , we adapted this setup for joint training on Slovo \citep{kapitanovSlovoRussianSign2023}, WLASL \citep{li2020WLASL}, and AUTSL \citep{sincan2020AUTSLLargeScale}. We then evaluated FaceCrop on Logos using the setup of \citet{ovodovLogosWellTemperedPretrain2025}.
The results are presented in Table~\ref{tab:04-crop}.
\begin{table}[t]\centering
\caption{Effect of FaceCrop on ISLR top-1 accuracy.}\label{tab:04-crop}
\setlength{\tabcolsep}{3pt}
\begin{tabular}{lrrr}\toprule
Dataset & Baseline, \% & FaceCrop, \% & $\Delta$, pp\\\midrule
Slovo & 87.2 & 87.2 & 0.0\\
WLASL & 62.7 & 63.3 & +0.6\\
AUTSL & 96.2 & 96.1 & $-0.1$\\
Logos & 97.25 & 97.4 & +0.15\\\bottomrule
\end{tabular}
\end{table}
FaceCrop increases the spatial detail of informative regions without substantially reducing ISLR accuracy.

\subsubsection{Effect of Local Attention}
\begin{figure*}[t]
\centering
\includefigure[width=\textwidth]{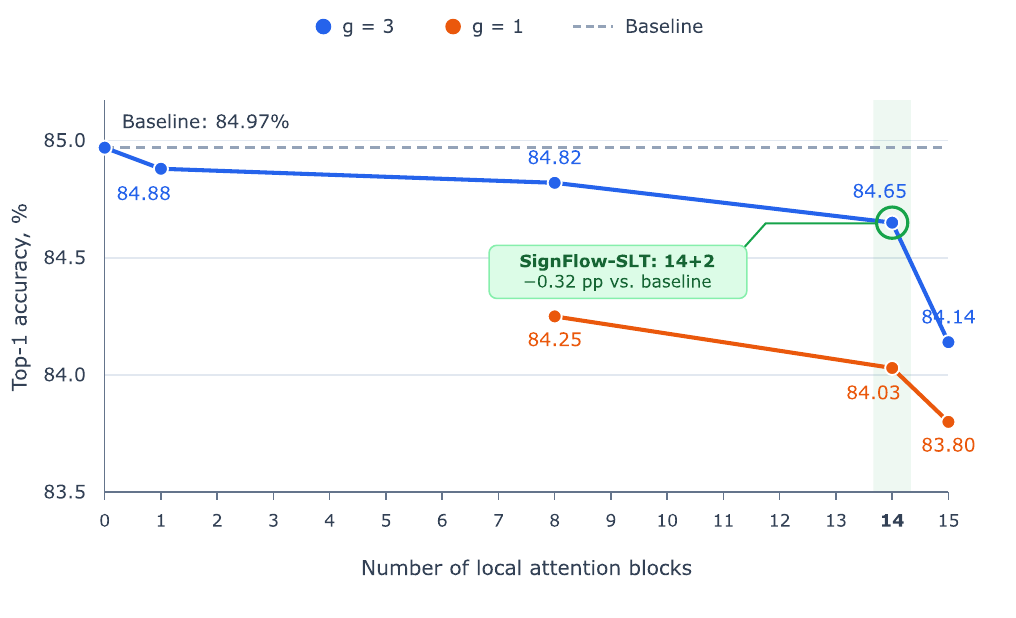}
\caption{ISLR accuracy on Slovo as a function of the number of local attention blocks and temporal group size $g$. The total number of blocks is fixed at 16 in all configurations. The configuration selected for SignFlow-SLT is highlighted in green.}
\label{fig:fig_04_05_LocalAttention}
\end{figure*}

Experiments were conducted on Slovo \citep{kapitanovSlovoRussianSign2023} using the experimental setup of \citet{kvanchiani2024TrainingStrategiesIsolated}.
The baseline MViTv2 uses global attention in all 16 blocks. Figure~\ref{fig:fig_04_05_LocalAttention} presents the results.

With $g=3$, using local attention in the first 14 of 16 blocks reduces accuracy by only 0.32 percentage points (pp). With $g=1$, the decrease is larger in all comparable configurations, indicating the benefit of jointly processing neighboring temporal elements. Increasing the number of local blocks from 14 to 15 with $g=3$ reduces accuracy by a further 0.51 pp, motivating the choice of 14 local and two global blocks.

A similar result was obtained on Logos using the experimental setup of \citet{ovodovLogosWellTemperedPretrain2025}: using 14 local blocks with $g=3$ and two global blocks reduces accuracy from 97.60\% to 97.25\%, an acceptable loss given the substantial reduction in computational cost and memory requirements.

\subsection{Video Token Sequence Construction}
We apply spatial max pooling independently at each temporal position of the output tensor $F\in\mathbb{R}^{C\times T'\times H'\times W'}$:
\begin{equation}
z_{t,c}=\max_{h,w}F_{c,t,h,w}.
\end{equation}
This yields a sequence $Z=(z_1,\ldots,z_{T'})$, where $z_t\in\mathbb{R}^C$. The classification token (CLS) used during ISLR pretraining is discarded. A linear projector maps the features into the LM embedding space:
\begin{equation}
v_t=W_pz_t+b_p.
\end{equation}
The encoder produces approximately one video token per
two subsampled frames (one per four original frames),
corresponding to 7.5 video tokens per second.
The exact sequence length depends on temporal
downsampling and padding. Video tokens do not directly correspond to individual signs.

\subsection{Language Model}
The encoder--decoder LM separates contextualization of visual representations from text generation. Instead of text embeddings, the encoder receives projected video tokens, yielding $H=E_l(V)$, where \(V\) is the projected video token sequence from the input video \(X\). The decoder generates the target token sequence \(Y=(y_1,\ldots,y_M)\) autoregressively:
\begin{equation}
p(Y\mid X)=\prod_{i=1}^{M}p(y_i\mid y_{<i},H).
\end{equation}
The released SignFlow-SLT configuration uses mBART-50 \citep{liuMultilingualDenoisingPretraining2020,tang2020MultilingualTranslationExtensible}, pretrained on a multilingual text corpus. The final research configuration uses T5Gemma 2 \citep{zhangT5Gemma2Seeing2025}, which underwent multimodal pretraining. The overall architecture remains unchanged; Table~\ref{tab:04-params} lists the parameters.
\begin{table*}[t]\centering
\caption{Main parameters of SignFlow-SLT.}\label{tab:04-params}
\begin{tabular}{lll}\toprule
Parameter & mBART & T5Gemma 2 (1B--1B)\\\midrule
Input & RGB & RGB\\
Resolution & $224\times224$ & $224\times224$\\
Frame rate & 15 fps & 15 fps\\
Preprocessing & FaceCrop & FaceCrop\\
Video encoder & MViTv2 & MViTv2\\
Blocks (local + global) & 14+2 & 14+2\\
Local group size & 3 & 3\\
Spatial pooling & Max & Max\\
Projector & Linear & Linear\\
Video feature dimension & 1024 & 1024\\
LM architecture & Encoder--decoder & Encoder--decoder\\
LM embedding dimension & 1024 & 1152\\
Video encoder parameters & $\approx 38$M & $\approx 38$M\\
LM parameters & $\approx 611$M & $\approx 2$B\\
Total parameters & $\approx 650$M & $\approx 2$B\\\bottomrule
\end{tabular}
\end{table*}
The main loss function is token-level cross-entropy over the target text. Gradients propagate through the LM and projector to the video encoder, enabling joint optimization of their trainable parameters (Section~\ref{sec:05}).

\section{Stagewise Training}
\label{sec:05}

\subsection{Motivation and Overall Strategy}

SignFlow-SLT training comprises four stages: video encoder pretraining on isolated signs from Logos (stage 0), translation training with a lightweight LM (stage SLT1), training with the full pretrained mBART LM (stage SLT2), and training with T5Gemma 2 (stage Gemma). The video encoder is trained at all stages.

Our implementation is based on GFSLT-VLP \citep{zhouGlossfreeSignLanguage2023}\footnote{\url{https://github.com/zhoubenjia/gfslt-vlp}}. The Transformer configuration with three encoder and three decoder layers adopted from GFSLT-VLP was originally used to prepare CLIP features (the VLP stage of the GFSLT-VLP pipeline). In SignFlow-SLT, it serves as the translation LM at SLT1. A separate VLP stage yielded insufficient gains and was omitted.

A similar stagewise training strategy is employed in FLa-LLM \citep{chen2024factorized}. However, in FLa-LLM, the first stage trains the video encoder, which is then frozen when switching to the full-size LM; only the LM and adapter are trained thereafter.

Visual Alignment Pre-training (VAP) \citep{jiaoVisualAlignmentPretraining2025} also employs a three-layer Transformer followed by joint training of the video encoder and full-size mBART. Unlike SignFlow-SLT, VAP aligns visual features with frozen token embeddings and uses an intermediate pseudo-gloss-to-text translation task.

\subsection{Video Encoder Pretraining on Logos}

The video encoder (Section~\ref{sec:04}) was pretrained on the ISLR task using Logos \citep{ovodovLogosWellTemperedPretrain2025}. Logos contains approximately 200,000 videos across 2,004 VSSigns classes (groups of visually similar signs). The pretrained encoder achieved 97.4\% top-1 accuracy. The pretrained weights, excluding the classification head, were subsequently used for SLT.

In our experiments, Logos pretraining was critical for successful SLT1 training: initialization from Kinetics-400-pretrained weights failed to yield convergence.

\subsection{Initial Translation Training (SLT1)}

At SLT1, the video encoder is connected to a lightweight mBART-based encoder--decoder model through a trainable linear projector (Table~\ref{tab:05-mbart-config}). The LM's Transformer layers are randomly initialized and trained using translation cross-entropy loss.

The following parameters are initialized from pretrained mBART and remain frozen throughout SLT1 and SLT2: \texttt{shared} (the shared token embedding matrix), \texttt{decoder.embed\_tokens} (decoder input embeddings, which share this matrix in standard mBART), and \texttt{decoder.embed\_positions} (learned absolute positional embeddings of the decoder). The hidden and FFN dimensions (1024 and 4096, respectively) are retained, allowing direct reuse of the pretrained embeddings.

\begin{table}[t]
\centering
\small
\caption{Lightweight SLT1 and full-size mBART configurations.}
\label{tab:05-mbart-config}
\begin{tabular}{lcc}
\toprule
Parameter & SLT1 & mBART \\
\midrule
Encoder layers & 3 & 12 \\
Decoder layers & 3 & 12 \\
Attention heads & 8 & 16 \\
Activation & ReLU & GELU \\
\bottomrule
\end{tabular}
\end{table}

At SLT1, adding the CLIP loss (contrastive video--text alignment from GFSLT-VLP) to the translation cross-entropy loss yielded only a marginal improvement comparable to run-to-run variability. Following the pseudo-gloss supervision approach of Sign2GPT \citep{wong2024sign2gpt}, we constructed pseudo-gloss targets using text lemmas and the Logos vocabulary. Being added to cross-entropy loss, it yielded no improvement. In contrast, using either or both mechanisms without the translation cross-entropy loss, which is central to our method, yielded substantially worse results.
Thus, in our experimental setting, direct translation training with a lightweight LM was more effective than relying exclusively on contrastive alignment \citep{zhouGlossfreeSignLanguage2023} and/or pseudo-gloss supervision \citep{wong2024sign2gpt}.
Still, final training scheme retains CLIP as an auxiliary loss at SLT1.
Neither auxiliary objective improved SLT2 performance; both led to degradation.

\subsection{Training with Full-Size Language Models (SLT2, Gemma)}

\begin{figure*}[t]
\centering
\includefigure[width=0.95\textwidth]{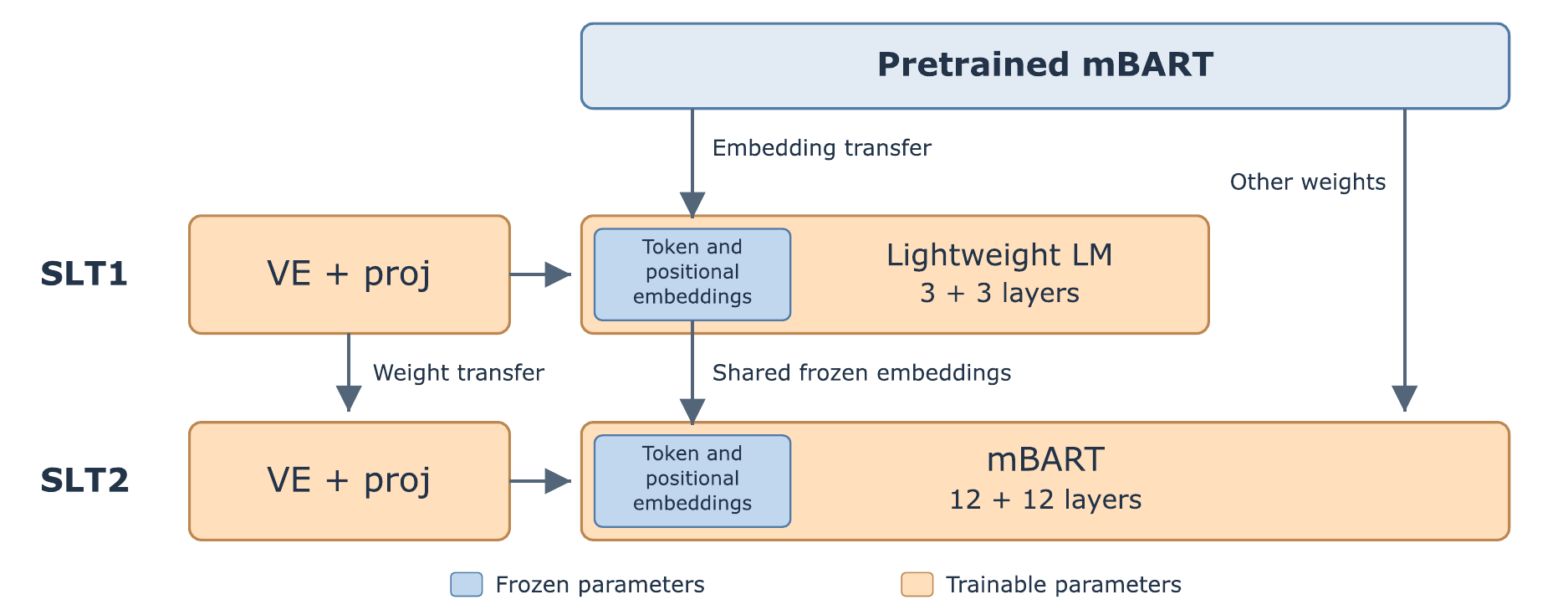}
\caption{Training scheme for SLT1 and SLT2.}
\label{fig:05_02}
\end{figure*}

At SLT2, the lightweight LM is replaced with pretrained mBART (Figure~\ref{fig:05_02}). The video encoder and projector are transferred from SLT1 and continue to be trained jointly with the LM. Reusing the frozen embeddings preserves a common embedding space across SLT1 and SLT2.

Direct training with full-size mBART after ISLR pretraining achieved substantially lower BLEU-4 than the two-stage strategy (Table~\ref{tab:05-training-ablation})\footnote{This ablation study was conducted early in our work using the smaller V8\_5K}.

\begin{table}[t]
\centering
\small
\caption{BLEU-4 on the V8\_2K benchmark (Section~\ref{sec:03}) for alternative training strategies using the V8\_5K dataset.}
\label{tab:05-training-ablation}
\begin{tabular}{p{0.70\columnwidth}r}
\toprule
Strategy & BLEU-4\\
\midrule
Logos $\rightarrow$ SLT1 (lightweight LM) & 3.1\\
Logos $\rightarrow$ SLT2 (pretrained mBART) & 2.9\\
Logos $\rightarrow$ SLT1 $\rightarrow$ SLT2 & 6.8\\
\bottomrule
\end{tabular}
\end{table}

At the next stage, mBART is replaced with T5Gemma 2 (1B--1B), while the specialized video encoder is retained and continues to be trained.

Structured data collection protocol (Section~\ref{sec:03}) produces nested corpora with progressively expanding vocabularies, allowing smaller datasets to be used at early training stages. For example, when training the model on V18, we used V15 at SLT1. However, we did not systematically investigate the use of smaller datasets during pretraining.

Table~\ref{tab:05-training-stages-metrics} reports LLM-as-a-judge scores (Section~\ref{sec:10}) obtained at successive model training stages on the V18 dataset.

\begin{table}[t]
\centering
\small
\caption{LLM-as-a-judge scores (1.0--5.0) on the Free test at different stages of training on V18, compared with professional sign language interpreters. SLT1 was trained on V15.}
\label{tab:05-training-stages-metrics}
\begin{tabular}{p{0.65\columnwidth}r}
\toprule
Stage & LLM score \\
\midrule
SLT1 (lightweight LM) & 2.21 \\
SLT2 (mBART) & 4.04\\
Gemma (T5Gemma 2 1B--1B) & 4.22\\
\midrule
Interpreters & 4.48 \\
\bottomrule
\end{tabular}
\end{table}

\section{Joint Training on RSL and SR}
\label{sec:06}

\subsection{Motivation}

Russian Sign Language (RSL) and Signed Russian (SR) are two distinct forms of signed communication. Both are translated into written Russian in our setting. RSL is a natural language with its own lexicon and grammar: its constituent order may differ substantially from that of spoken Russian, and signs do not map directly onto individual Russian words, and their translation depends on context. SR is a manually coded form of Russian that largely preserves Russian word order and exhibits a more direct sign-to-word correspondence. SR draws on the RSL lexicon and supplements it with signs representing elements of Russian grammar; the two also share visual features and articulation patterns \citep{grenoble1992OverviewRussianSign}. These structural differences suggest that translating RSL into written Russian is generally more challenging than translating SR.

In our data collection setting, SR recordings were easier to obtain because of the greater availability of SR signers, which reflects the increasing prevalence of SR. Given the limited availability of annotated RSL data, we investigated whether joint training with SR could improve RSL translation. Potential benefits include shared visual representations, greater signer and articulation diversity, improved visual-to-text alignment, and regularization through additional training data. However, grammatical differences and differences in sign-to-text correspondence may hinder transfer, motivating an experimental evaluation.

\subsection{Joint Training Methodology}

SignFlow-SLT uses a single model to translate RSL and SR. Given two training datasets,
\begin{align}
D_{\mathrm{RSL}} &= \{(v_i,t_i)\}_{i=1}^{N_R},\\
D_{\mathrm{SR}} &= \{(v_j,t_j)\}_{j=1}^{N_K},
\end{align}
where $v$ is a signing video and $t$ is the corresponding Russian text, joint training uses their union:
\begin{equation}
D_{\mathrm{joint}} = D_{\mathrm{RSL}}\cup D_{\mathrm{SR}}.
\end{equation}
A general weighted joint training objective can be written as
\begin{equation}
\mathcal{L}_{\mathrm{joint}} =
\lambda\mathcal{L}_{\mathrm{RSL}}+(1-\lambda)\mathcal{L}_{\mathrm{SR}},
\end{equation}
where $\lambda$ represents the relative contribution of RSL.

\begin{figure*}[t]
\centering
\includefigure[width=0.95\textwidth]{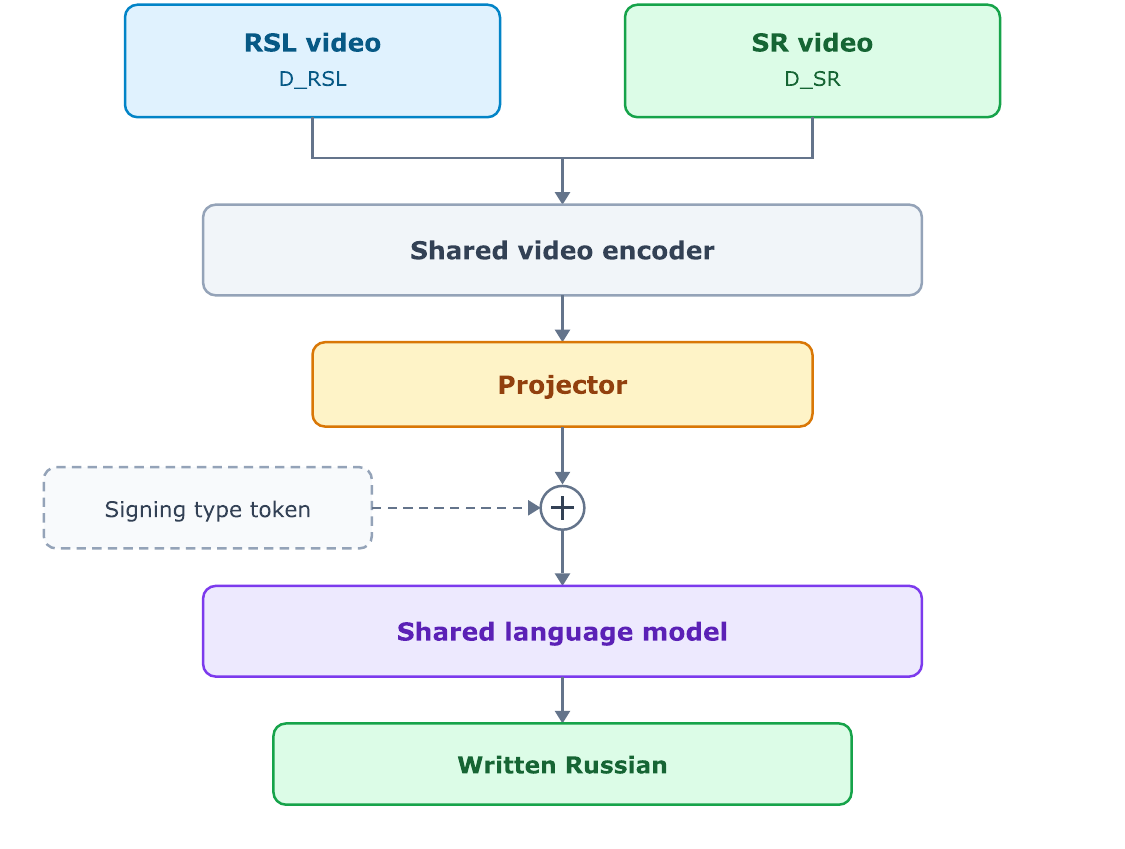}
\caption{Conceptual architecture for joint training on RSL and SR.}
\label{fig:06_01}
\end{figure*}

We compared separate training on RSL and SR with joint training at SLT1 and SLT2. A trainable embedding vector was prepended to the projected video token sequence before it was passed to the LM. We compared a shared prefix signing-type token with separate signing-type tokens selected according to the sample label, either \texttt{ru\_RSL} or \texttt{ru\_KSL} (Figure~\ref{fig:06_01}). In joint training with a shared signing-type token, both forms of signed communication use \texttt{ru\_RSL}.

The current implementation does not use separate signing-type tokens: all RSL and SR samples use the same token \texttt{ru\_RSL}, and the corpora are merged into a single training set. No explicit $\lambda$ is specified; token-level cross-entropy is computed over the combined dataset. The sampling distribution over signing types is governed by text-based sampling: videos sharing the same text are grouped, and one video is sampled uniformly at random from each group at each epoch.

Length-based batching, dynamic batch sizes, and video chunking are described in Section~\ref{sec:09}.

\subsection{Effect of Joint Training on RSL Translation Quality}

We conducted the experiments on the V11 (RSL) and KSL V6 (SR) corpora: 56,220 texts (215,264 videos) and 46,769 texts (96,598 videos), respectively. We also experimented with three-stage training involving separate pretraining on RSL and SR, but these strategies substantially underperformed joint training.

\begin{figure}[t]
\centering
\includegraphics[width=\columnwidth]{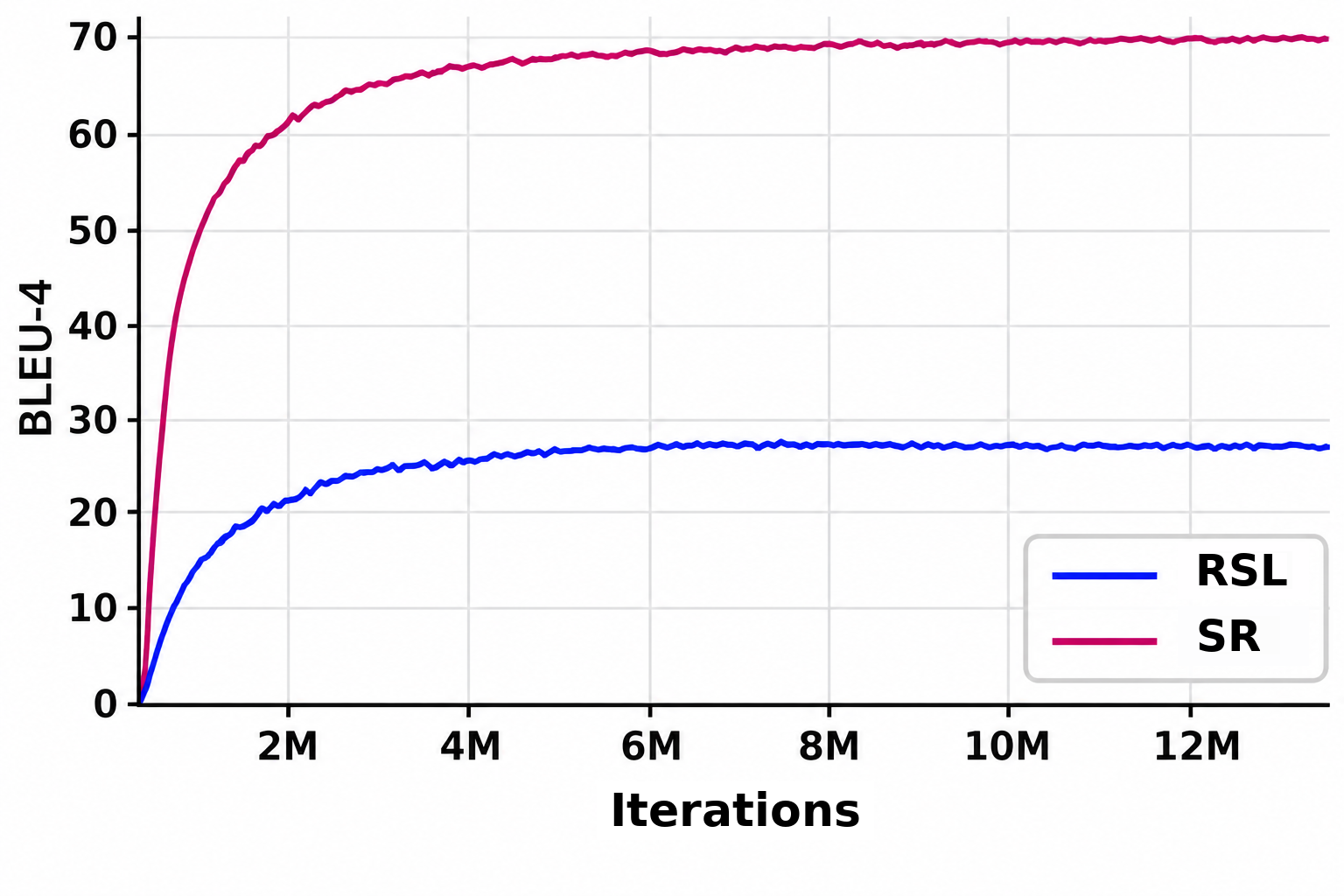}
\caption{BLEU-4 learning curves for SR and RSL.}
\label{fig:06_02}
\end{figure}

BLEU-4 increases more rapidly for SR than for RSL, with a substantially higher final score than on RSL (Figure~\ref{fig:06_02}). This is consistent with the structural differences between the tasks: SR translation more closely resembles transcription, whereas RSL translation additionally requires grammatical restructuring. Absolute BLEU-4 scores are not directly comparable as measures of task difficulty, since the metric is affected by dataset size and structure, the variability of acceptable translations, and test set construction.

\begin{figure}[t]
\centering
\includegraphics[width=\columnwidth]{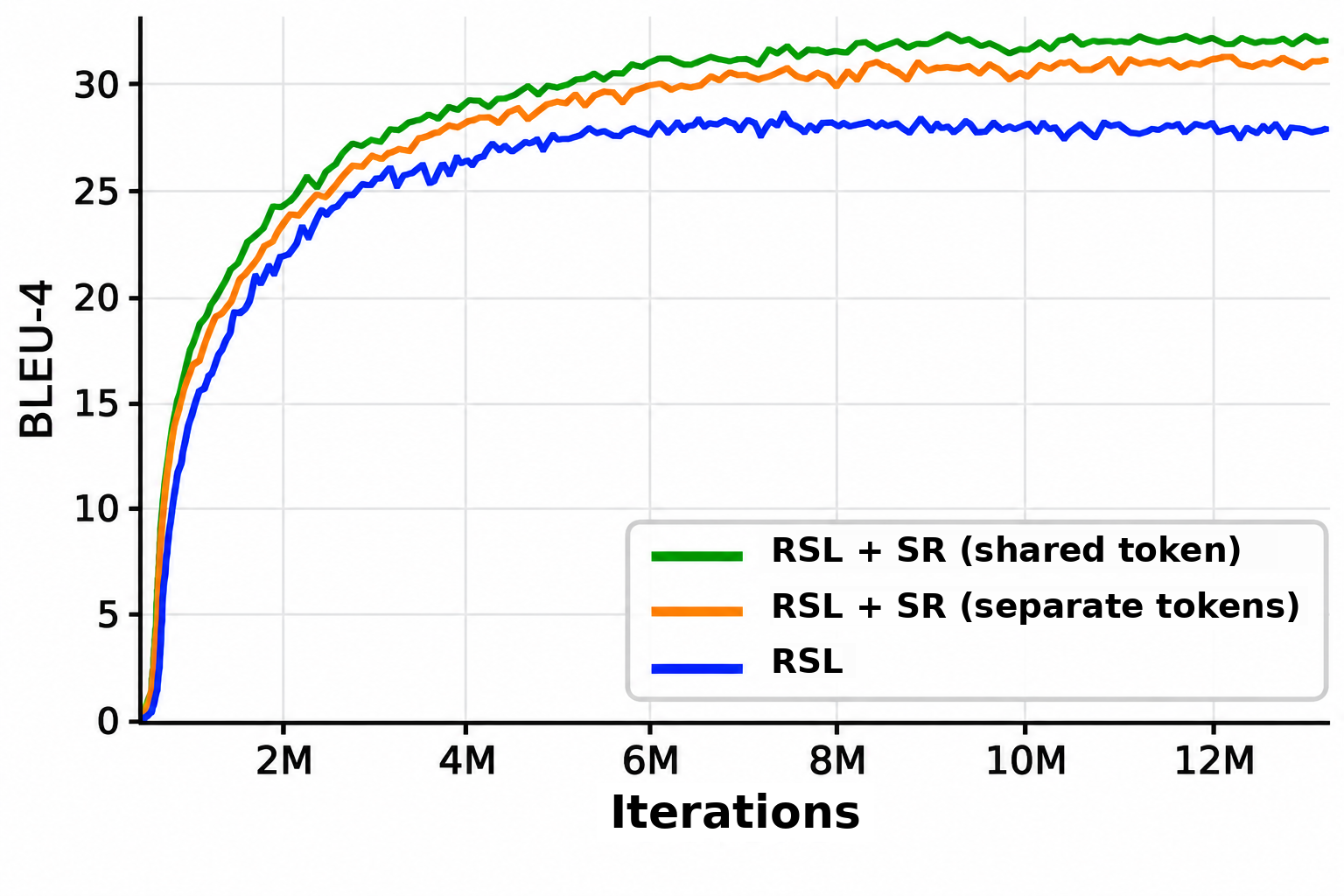}
\caption{Effect of adding SR training data on BLEU-4 on the RSL test set.}
\label{fig:06_03}
\end{figure}

Joint training yields higher RSL BLEU-4 than RSL-only training throughout most of the training process (Figure~\ref{fig:06_03}), indicating positive transfer despite linguistic differences.

Table~\ref{tab:06-impact} compares separate and joint training at SLT1 and SLT2 stages. Joint training improves RSL BLEU-4 with both separate and shared signing-type tokens. The shared signing-type token yields the best result: 31.15 vs 30.30 with separate signing-type tokens and 27.90 with RSL-only training. With the shared token, SR BLEU-4 decreases slightly relative to SR-only training.

\begin{table}[t]
\centering\small
\caption{BLEU-4 on the \texttt{V8\_2K} (RSL) and \texttt{KSL\_V6\_2K} (SR) test sets with separate and joint training at SLT1 and SLT2 stages.}
\label{tab:06-impact}
\begin{tabularx}{\columnwidth}{@{}Xcc@{}}
\toprule
\textbf{Training data} & \textbf{RSL} & \textbf{SR}\\
\midrule
RSL & 27.90 & ---\\
SR & --- & 69.30\\
RSL + SR, separate signing-type tokens & 30.30 & ---\\
RSL + SR, shared signing-type token & 31.15 & 67.22\\
\bottomrule
\end{tabularx}
\end{table}

\subsection{Discussion and Conclusions}

Joint training on RSL and SR at SLT1 and SLT2 stages improves RSL BLEU-4 by 3.25 points (11.6\% relative, see Table~\ref{tab:06-impact}), at the cost of a slight decrease in SR translation quality. Using a shared signing-type token for RSL and SR yields the best result; this configuration was adopted in subsequent SignFlow-SLT development. One possible explanation for positive transfer is that the more direct sign-to-word correspondence in SR facilitates visual-to-text alignment and thereby benefits RSL translation. Testing this hypothesis would require isolating the contributions of the video encoder and language model, which was beyond the scope of this work. Joint training therefore improves RSL translation while retaining the ability to translate SR within a unified model.

\section{Training Data Composition and Generalization}
\label{sec:07}

We investigate how training data composition and signer overlap between training and test sets affect SLT model generalization.

\subsection{Effect of Training Data Composition}

Structured data collection protocol (Section~\ref{sec:03}) provides broad vocabulary coverage and control over lemma frequencies. However, the source texts are generated in written Russian and translated into RSL by native signers, raising the question of whether models trained on translated prompts generalize to natural signed utterances.

Two test sets were used to assess generalization:
\begin{itemize}
\item \textbf{Golden test} --- signed translations of LLM-generated Russian sentences.
\item \textbf{Free test} --- utterances independently formulated by native signers in response to topic prompts.
\end{itemize}

\begin{figure}[t]
\centering
\includegraphics[width=0.98\linewidth]{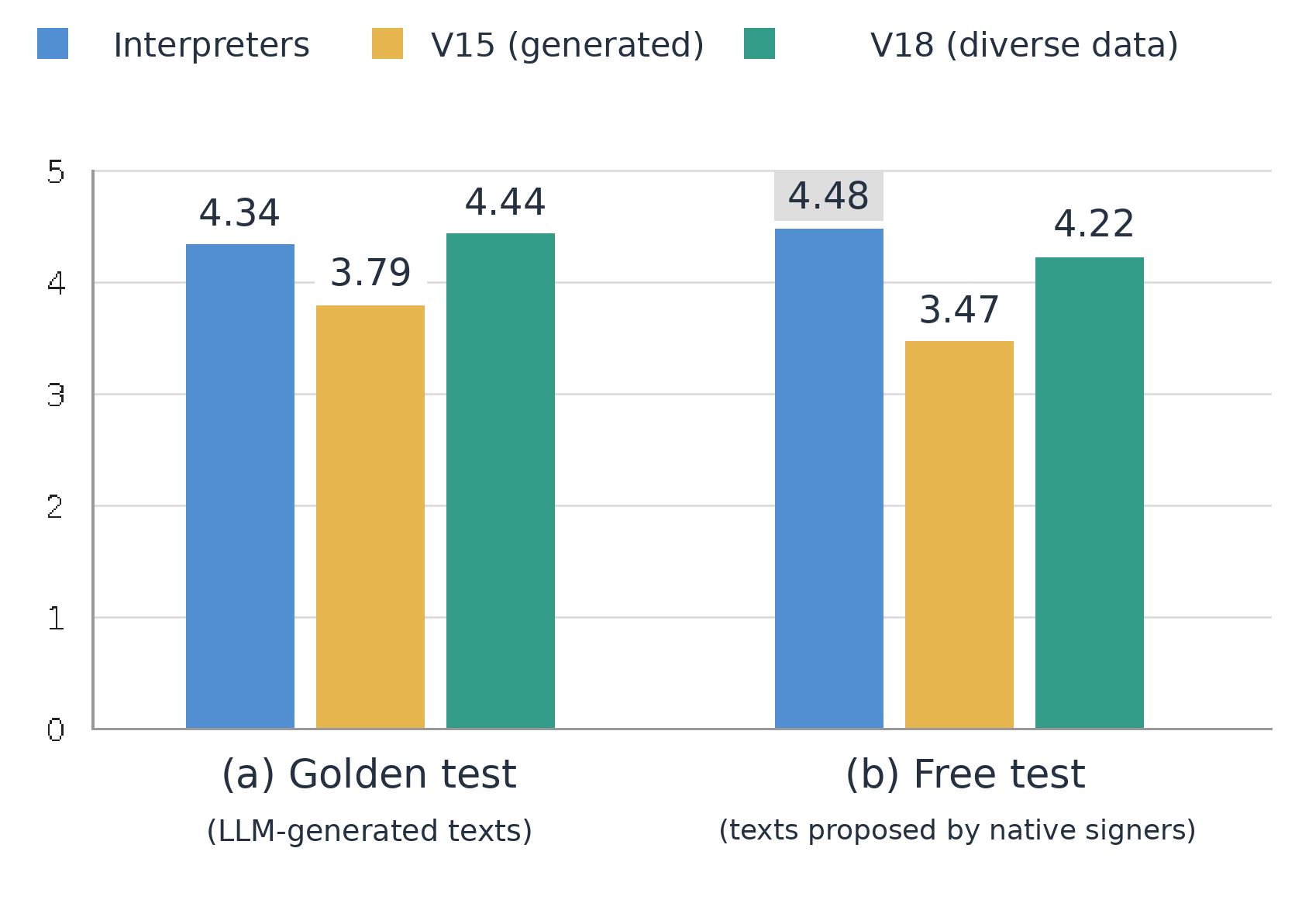}
\caption{Translation quality of professional interpreters and models trained on LLM-prompted recordings (V15) or a more diverse corpus incorporating additional data sources (V18): (a) Golden test (LLM-generated texts); (b) Free test (texts proposed by native signers). Mean LLM-as-a-judge score on a five-point scale (Section~\ref{sec:10}).}
\label{fig:07_benchmarks}
\end{figure}

Figure~\ref{fig:07_benchmarks} compares the translation performance of professional interpreters and models trained on V15 and V18 datasets. The V15 corpus is based on LLM-generated texts; V18 expands the structured dataset and incorporates freely formulated utterances (Free), connected texts (Long Texts), and YouTube videos.

Compared with the Golden test, the Free test yields substantially lower scores for the V15 model but higher scores for professional interpreters, presumably because the utterances are more natural. Even after filtering unsuitable prompts, translations of written Russian sentences do not always reflect natural RSL usage.

The model trained on V18 substantially narrows the gap with professional interpreters on the Free test while also improving performance on the Golden test.

For the ablation study, we used V16, a smaller corpus incorporating the same types of additional data. Four components were excluded individually: additional generated utterances, freely formulated utterances by native signers, connected texts, and YouTube videos.

\begin{figure}[t]
\centering
\includegraphics[width=0.98\linewidth]{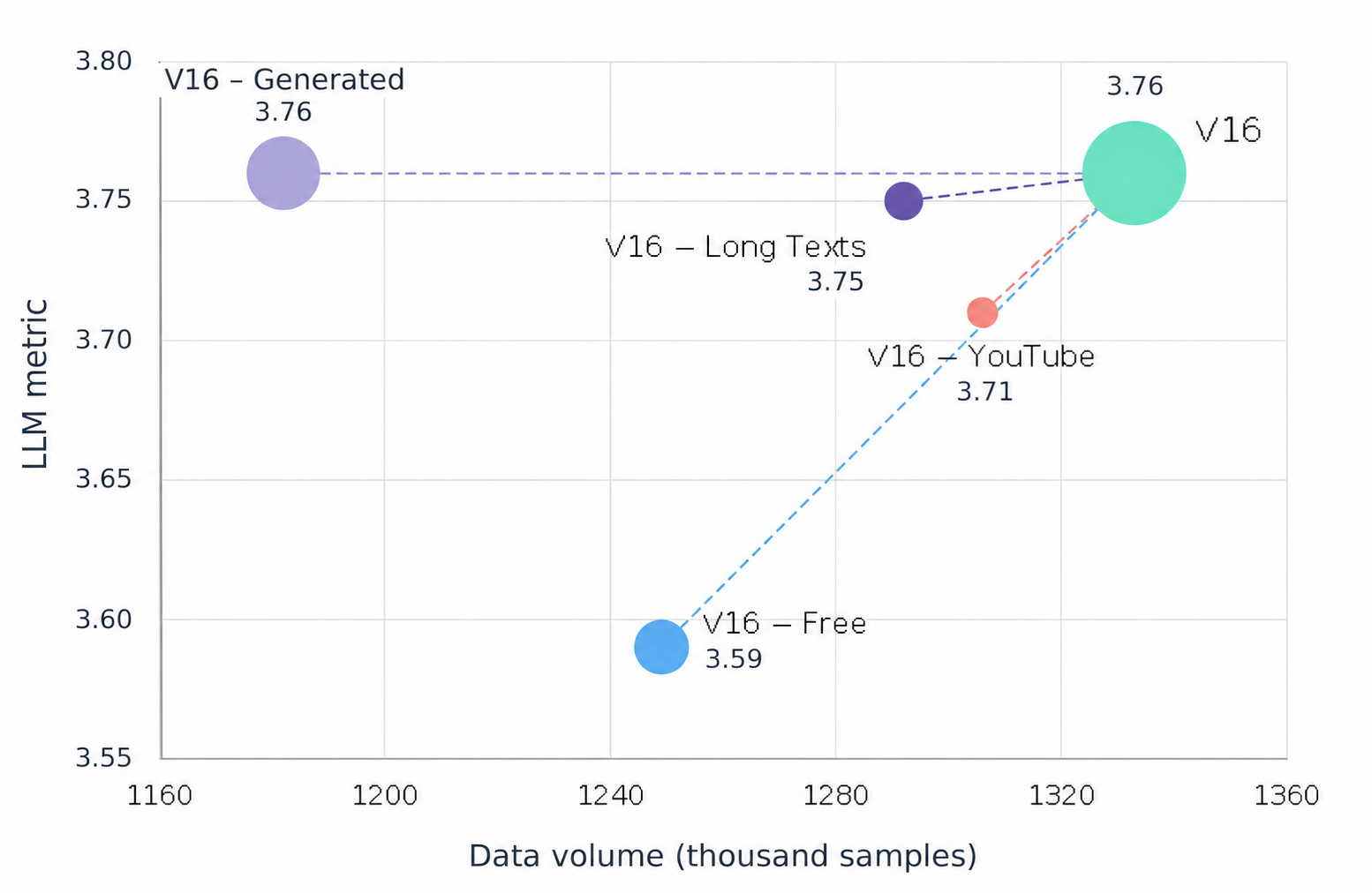}
\caption{Ablation study of individual components of the V16 training corpus. Translation quality was evaluated on the Free test. Marker area is proportional to the amount of data excluded in each experiment. The marker for the full V16 configuration represents the combined size of all ablated subsets.}
\label{fig:07_ablation}
\end{figure}

Figure~\ref{fig:07_ablation} compares translation quality on the Free test across training data configurations.

Removing freely formulated utterances causes the largest decrease in performance on the Free test. Relative to the number of training videos, YouTube data contribute approximately as much as the Free subset. Connected texts contribute relatively little to performance on the Free test. Adding more structured collection data provides no measurable improvement on the Free test in this experiment.

At the corpus sizes studied, natural signed utterances are more effective than additional LLM-prompted recordings for improving generalization to independently formulated signing.

The improvement in Figure~\ref{fig:07_benchmarks} cannot be attributed entirely to data composition. The models trained on V15 and V18 also differ in architecture and training procedure.

\subsection{Effect of Signer Overlap Between Training and Test Sets}

Our standard splitting protocol prevents exact text overlap between training and test sets but allows signer overlap. Given the corpus structure, enforcing both text-disjoint and signer-disjoint splits would substantially reduce the training set size.

The signer overlap between training and test sets may inflate scores through adaptation to individual signing characteristics. We evaluated this effect on V14, which includes RSL and SR.

Because the number of recordings per signer varies, assignment of signers may produce groups with substantially different numbers of recordings. We used a greedy balancing algorithm: signers were sorted by decreasing total number of recordings and successively assigned to whichever of the two groups currently contained fewer recordings. The split was performed jointly for RSL and SR.

The original training and test sets were partitioned by signer group (\textit{part1} and \textit{part2}), preserving text disjoint split.

We trained one model on the training subset of each signer group and evaluated both models on the corresponding two test subsets, separately for RSL and SR.

Two approaches were used to quantify the effect:
\begin{itemize}
\item \(\Delta V\) (Fixed-test-set comparison) --- comparing two models trained on different signer groups on the same test set.
\item \(\Delta H\) (Fixed-model comparison) --- comparing the same model on two test sets containing seen and unseen signers.
\end{itemize}

In both cases, the score on unseen signers was subtracted from the score on seen signers (Table~\ref{tab:07-signers}).

\begin{table*}[t]
\centering
\small
\caption{Effect of signer overlap between training and test sets on RSL and SR translation quality.}
\label{tab:07-signers}
\resizebox{\textwidth}{!}{%
\begin{tabular}{llrrrrrrrrr}
\toprule
Signing type & Training & \multicolumn{3}{c}{Test part1} & \multicolumn{3}{c}{Test part2} & \multicolumn{3}{c}{\(\Delta H\)}\\
\cmidrule(lr){3-5}\cmidrule(lr){6-8}\cmidrule(lr){9-11}
 & & BLEU & METEOR & COMET & BLEU & METEOR & COMET & BLEU & METEOR & COMET\\
\midrule
RSL & part1 & 23.42 & 46.88 & 82.68 & \textit{23.17} & \textit{46.14} & \textit{81.61} & \textbf{0.25} & \textbf{0.74} & \textbf{1.07}\\
 & part2 & \textit{20.16} & \textit{42.59} & \textit{80.11} & 27.60 & 51.19 & 83.55 & \textbf{7.44} & \textbf{8.60} & \textbf{3.44}\\
 & \(\Delta V\) & \textbf{3.26} & \textbf{4.29} & \textbf{2.57} & \textbf{4.43} & \textbf{5.05} & \textbf{1.94} & --- & --- & ---\\
\midrule
SR & part1 & 61.47 & 77.99 & 90.11 & \textit{55.22} & \textit{73.18} & \textit{88.00} & \textbf{6.25} & \textbf{4.81} & \textbf{2.11}\\
 & part2 & \textit{56.61} & \textit{74.18} & \textit{88.28} & 60.88 & 77.58 & 89.94 & \textbf{4.27} & \textbf{3.40} & \textbf{1.66}\\
 & \(\Delta V\) & \textbf{4.86} & \textbf{3.81} & \textbf{1.83} & \textbf{5.66} & \textbf{4.40} & \textbf{1.94} & --- & --- & ---\\
\midrule
\multicolumn{2}{l}{\textbf{Median}} & \multicolumn{6}{c}{\(\Delta V\): \textbf{4.65 / 4.35 / 1.94}} & \textbf{5.26} & \textbf{4.11} & \textbf{1.89}\\
\bottomrule
\end{tabular}}
\par\smallskip
\begin{minipage}{\textwidth}\footnotesize
Scores obtained on signers unseen during training are italicized. \(\Delta V\) and \(\Delta H\) denote score decreases on unseen signers, computed via fixed-test-set and fixed-model comparison, respectively. METEOR and COMET scores are scaled by 100.
\end{minipage}
\end{table*}

The median differences are similar for all three metrics, whereas the observed range of \(\Delta H\) is substantially wider. For RSL, for example, BLEU decreases by 0.25 and 7.44 points in fixed-model comparisons, versus 3.26 and 4.43 in fixed-test-set comparisons.

Differences in test set difficulty may confound estimates based on fixed-model comparisons more strongly than differences between models for fixed-test-set comparisons. Comparing two models on the same test set therefore provides a more robust estimate.

Signer overlap consistently increases evaluation scores in our experiments, although the models retain substantial translation capability on unseen signers. The median COMET decrease on unseen signers is approximately two points on the 0–100 COMET scale.

Each model was trained on only half of the V14 training set. Larger and more diverse training corpora may reduce sensitivity to signer overlap. The measured effect may therefore overestimate signer sensitivity in later SignFlow-SLT models. However, its magnitude has not been directly evaluated for these configurations.
\section{Fingerspelling Recognition within a Unified SLT Model}
\label{sec:08}

\subsection{Motivation and Challenges}

Fingerspelling represents written letters through a sequence of manual articulations. In RSL, fingerspelling is primarily used to convey proper names, geographical names, technical terms, and the exact spelling of other words. Unlike the translation of lexical signs, fingerspelling recognition requires the recovery of an exact character sequence, including rare and previously unseen words.

Specialized fingerspelling recognition models such as HandReader \citep{korotaevHandReaderAdvancedTechniques2026} achieve accuracy well above 90\% on specialized fingerspelling datasets. However, the initial SignFlow-SLT model achieved 1\(-\)CER score of only approximately 65\% on fingerspelling test set Znaki \citep{surovtsevZnakiRussianFingerspelling2026}, despite the presence of fingerspelled segments in the RSL corpus and the inclusion of Znaki fingerspelling train set in training.

During SLT1, 1\(-\)CER on the Znaki training set did not exceed 40\% and did not improve. After the first SLT2 epoch, it approached 100\% on the Znaki training set and stabilized at approximately 65\% on the test set. Simply including fingerspelling in training thus failed to ensure generalization to unseen words. We considered insufficient diversity in Znaki a contributing factor to overfitting, but expanding the real dataset was not feasible due to resource constraints.

We observed that the model frequently replaced rare fingerspelled words, particularly proper names, with more frequent words. We hypothesized that the pretrained LM, beneficial for ordinary SLT because of its strong lexical priors, might favor high-probability lexical hypotheses over the character sequence inferred from the video input. This effect is expected to be weaker or negligible in specialized character-level fingerspelling recognizers.

Motivated by these observations, we investigated two complementary approaches: synthesizing video sequences from individual letters and an auxiliary letter-by-letter recognition task (spelling).

\subsection{Synthetic Fingerspelling Data}

The first method synthesizes fingerspelling video sequences by concatenating randomly selected video samples of the corresponding letters from Bukva \citep{surovtsevBukvaRussianSign2026} in the order specified by the target character sequence.

We prompted Claude Opus 4.5 to generate proper names and other potentially fingerspelled words across 69 categories covering personal names, fictional characters, geographical names, brands, abbreviations, and other potentially fingerspelled words and names. This yielded 121,897 entries containing one to three words. We split them into individual words and excluded words from the Znaki test set \citep{surovtsevZnakiRussianFingerspelling2026} and the most frequent generic nouns occurring there (e.g., the Russian words for city, river, and street in geographical names). The resulting vocabulary contained over 71,000 unique words. Some frequent generic nouns remained, which was not a major concern because such words can also be fingerspelled.

\begin{figure*}[t]
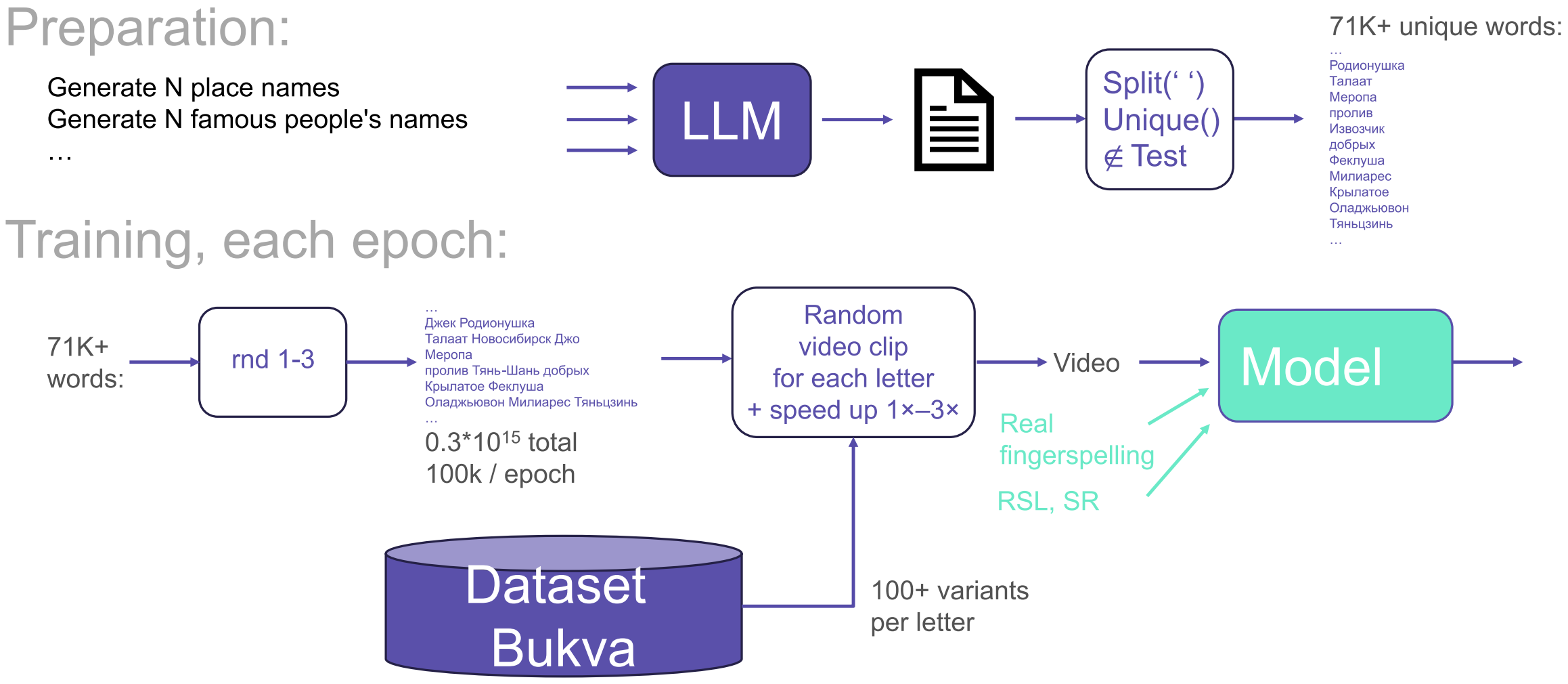

\centering
\includefigure[width=0.95\textwidth]{fig_08_02_SyntheticFingerspelling}
\caption{Generation of synthetic fingerspelling sequences from Bukva.}
\label{fig:08_02}
\end{figure*}

During training, sequences of 1--3 words were randomly sampled from the vocabulary, videos were synthesized dynamically as described above, and then playback speed was increased by a randomly selected factor of 1, 2 or 3 (Figure~\ref{fig:08_02}).

PoseStitch-SLT \citep{joshiPoseStitchSLTLinguisticallyInspired2025} similarly constructs sequences from isolated sign videos in the word order of English sentences to improve sign language recognition. When applied to sequences of lexical signs, this approach has substantial limitations: the sign order and grammatical structure of signed utterances may differ from those of their written-language translations, and isolated signs differ from their realization in continuous signing. The authors of PoseStitch-SLT also acknowledge these limitations and use the synthetic dataset only for pretraining. Concatenation is better justified for fingerspelling because letter order matches written language. Moreover, our primary motivation is to improve the decoder's reliance on visual evidence rather than to reproduce natural coarticulation.

Concatenation does not reproduce natural letter coarticulation but substantially increases the diversity of training sequences.

For each epoch, 100,000 randomly generated, non-repeating synthetic samples were added to the 21,553 Znaki training samples.

\subsection{Auxiliary Character-Level Recognition Task (Spelling)}

The second method modifies the text target. For example, alongside the Russian target ``\texttt{Эдгар По}'' (Russian spelling of Edgar Allan Poe), the model was trained to output the sequence ``\texttt{<spell>Э д г а р П о</spell>}''. Spelling mode was indicated by a dedicated prefix preceding the video tokens.

\begin{figure*}[t]
\centering
\includefigure[width=0.95\textwidth]{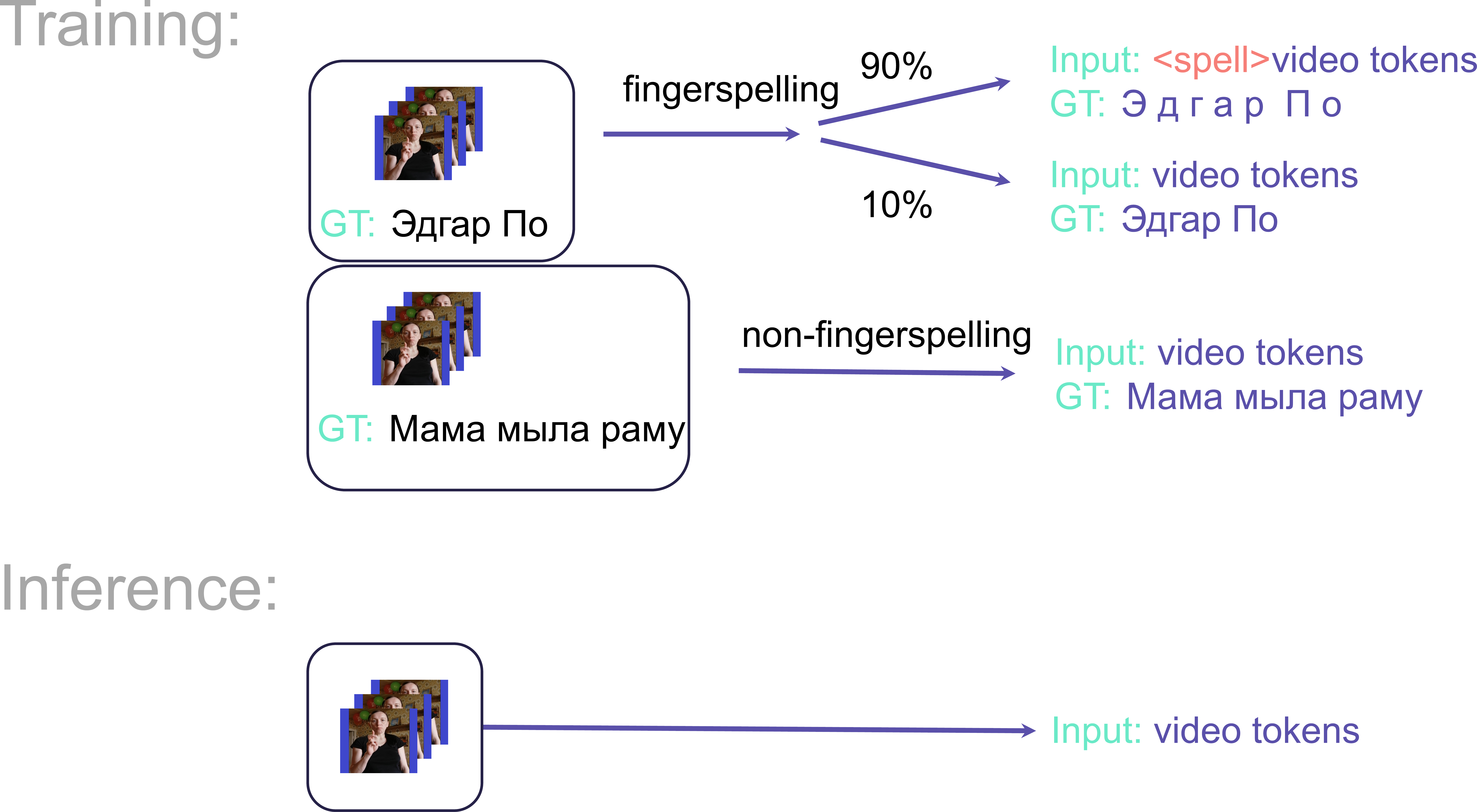}
\caption{Training with the auxiliary spelling task.}
\label{fig:08_03}
\end{figure*}

During training, fingerspelling samples were presented in spelling mode with a specified probability and otherwise with the standard text target. At inference, the prefix was omitted and the model generated standard text (Figure~\ref{fig:08_03}). Separating letters with spaces changes the tokenization of target words, presumably reducing the decoder's reliance on frequent token patterns and encouraging it to recognize individual characters from the video sequence. When combined with synthetic data, a spelling probability of 0.9 yielded the best results among the tested configurations.

\subsection{Experimental Results and Ablation Study}

To reduce computational costs, initial experiments trained SLT2 on Znaki alone, initialized from the same SLT1 checkpoint obtained by training on the full V15 dataset as for the unified model. This enabled investigation of overfitting and preliminary evaluation of both methods.

\begin{figure}[tbp]
\centering
\includegraphics[width=\columnwidth]{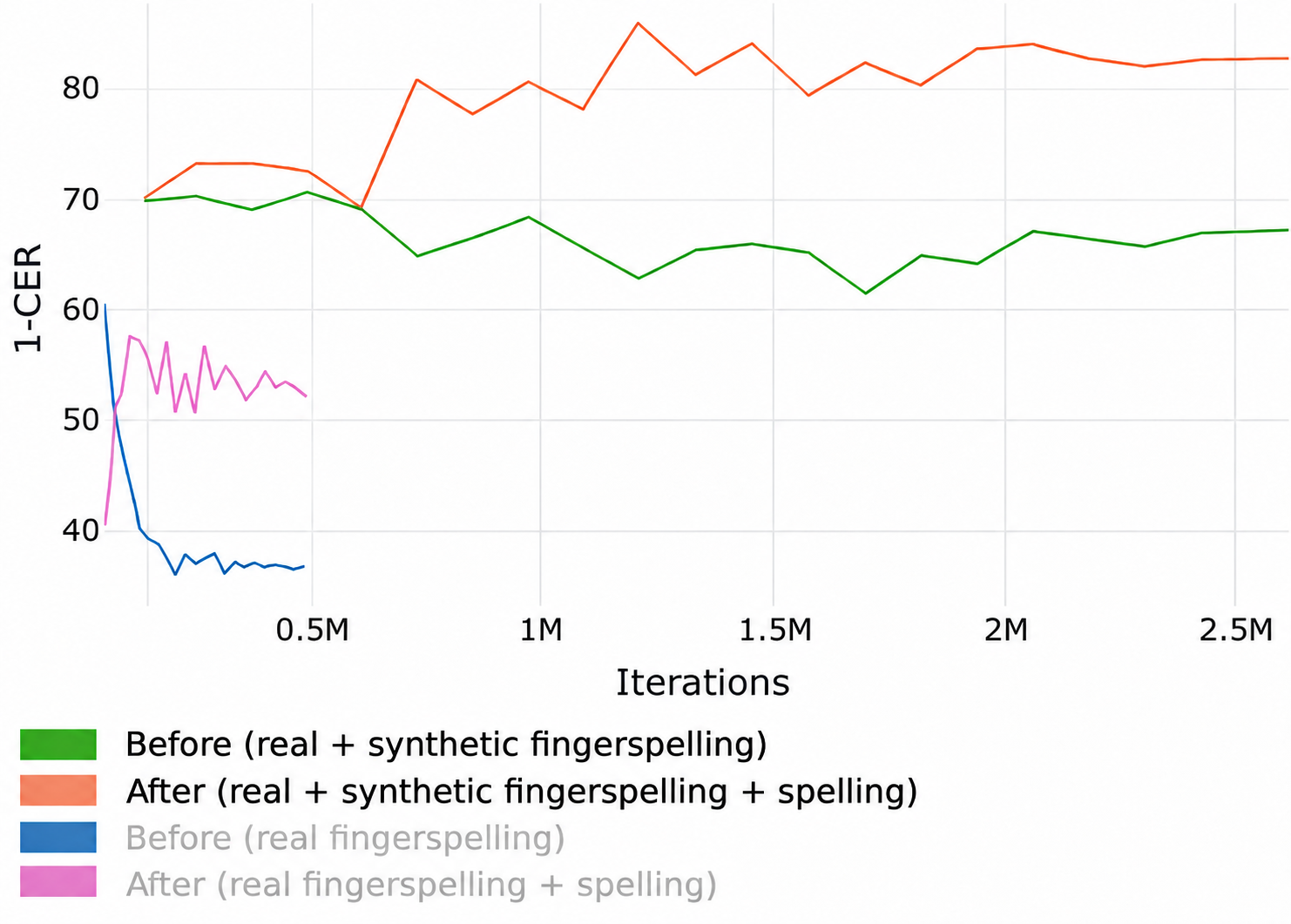}
\caption{Comparison of four fingerspelling training configurations.}
\label{fig:08_04}
\end{figure}

To assess their individual contributions, we evaluated all four combinations of two binary factors: synthetic data augmentation and the auxiliary spelling task (Figure~\ref{fig:08_04}).

Both methods improved performance individually. When SLT2 was trained on Znaki alone, synthetic data increased 1\(-\)CER from 37\% to 67\% without spelling training and from 52\% to 83\% with spelling. Spelling mode raised 1\(-\)CER from 37\% to 52\% without data extension and from 67\% to 83\% combined with synthetic data. Together they increased 1\(-\)CER from 37\% to 83\%. We also investigated the effects of the probability of presenting a sample in spelling mode (Table~\ref{tab:08-spelling-rate}) and the number of synthetic samples per epoch (Table~\ref{tab:08-synthetic-count}).

\begin{table}[t]
\centering
\small
\caption{Effect of the spelling probability on fingerspelling recognition performance (1\(-\)CER, \%). SLT2 initialized from standard SLT1 and trained on Znaki only.}
\label{tab:08-spelling-rate}
\begin{tabularx}{\columnwidth}{>{\raggedright\arraybackslash}X>{\raggedright\arraybackslash}X}
\toprule
Spelling probability & 1\(-\)CER, \% \\
\midrule
0 & 67 \\
0.5 & 80 \\
0.75 & 81 \\
\textbf{0.9} & \textbf{83} \\
0.97 & 80 \\
\bottomrule
\end{tabularx}
\end{table}

\begin{table}[t]
\centering
\small
\caption{Effect of the number of synthetic samples per epoch on fingerspelling recognition performance (1\(-\)CER, \%). SLT2 initialized from standard SLT1 and trained on Znaki only.}
\label{tab:08-synthetic-count}
\begin{tabularx}{\columnwidth}{@{}>{\raggedright\arraybackslash}Xcc@{}}
\toprule
 & \multicolumn{2}{c@{}}{Spelling probability} \\
\cmidrule(l){2-3}
Synthetic samples / epoch & 0.75 & \textbf{0.9} \\
\midrule
\textbf{100 000} & 81 & \textbf{83} \\
50 000 & 75 & 76 \\
\bottomrule
\end{tabularx}
\end{table}

After incorporating both methods into training on the full dataset V18, 1\(-\)CER on the Znaki test set reached 91.5\% for the mBART-based model and 94.0\% for the T5Gemma 2-based model.

These results measure the recognition of isolated fingerspelling sequences from Znaki rather than fingerspelled segments embedded in continuous signing. We did not separately quantify recognition accuracy for fingerspelled segments embedded in continuous signing because of the difficulty of constructing an annotated dataset and developing an automatic evaluation algorithm that extracts possibly corrupted fingerspelling fragments from the model output and match them with ground truth annotation.

Both methods thus substantially improved fingerspelling recognition within the unified SLT model without requiring a separate specialized recognizer. This conclusion has been tested on the isolated fingerspelling benchmark Znaki.
\section{Efficient Processing and Training on Long Video Sequences}
\label{sec:09}

The high computational cost of processing long video sequences with the MViT video encoder was a limitation of the initial implementation of SignFlow-SLT. To address this limitation, we split videos into overlapping temporal chunks, process each chunk independently with the video encoder, and combine the resulting video tokens before passing them to the language model.

To make training on long videos computationally feasible, we also introduced activation checkpointing, workload balancing across GPUs in distributed training, and dynamic batching based on video length.

\subsection{Limitations of the Original Architecture}
\label{sec:09-limitations}

At a fixed spatial resolution, global self-attention in MViT has quadratic complexity with respect to video length. Despite spatial and temporal token downsampling within MViT, processing long videos requires substantial GPU memory.

We consider the configuration described in Section~\ref{sec:04}, with a spatial resolution of $224\times224$ and an original frame rate of 30~fps. The preprocessing stage subsamples frames by a factor of two (to an effective frame rate of 15~fps), and attention matrices are computed on the subsampled sequence. Throughout this section, video lengths are expressed in original frames (30~fps). The inference batch size is 1.

SLT training uses FP32, with autocast and gradient scaling disabled. Inference uses BF16, as we observed no measurable degradation in translation quality in our experiments. Attention matrix memory estimates are given for FP32.

As an example, Table~\ref{tab:09-attention} shows the attention matrix size in the 14th MViTv2 layer for two video lengths.

\begin{table*}[t]
\centering\small
\caption{Attention matrix size in one MViTv2 layer as a function of input video length. Input frame counts refer to the original video (30~fps); attention is computed after temporal subsampling by a factor of two (15~fps). Values are theoretical estimates, not measurements of total GPU memory usage.}
\label{tab:09-attention}
\begin{tabularx}{\textwidth}{>{\raggedright\arraybackslash}Xrr}
\toprule
\textbf{Parameter} & \textbf{Full video} & \textbf{Short chunk}\\
\midrule
Input frames & 1,100 & 62\\
Duration, s & 36.7 & 2.1\\
Query tokens & $\approx 13,400$ & $\approx 740$\\
Key/value tokens & $\approx 53,500$ & $\approx 2,940$\\
Matrix elements per head & $\approx 716$ million & $\approx 2.2$ million\\
Estimated attention matrix memory, FP32 & $\approx 23$ GB & $\approx 69$ MB\\
Relative attention matrix memory & 100\% & $\approx 0.3$\%\\
\bottomrule
\end{tabularx}
\end{table*}

These estimates account only for storing attention matrices in this layer, excluding other intermediate representations, model parameters, and implementation-specific aspects of attention.

As shown in Table~\ref{tab:09-attention}, reducing video length by a factor of approximately 18 reduces number of attention matrix elements and memory footprint by a factor of approximately 330.

Before these optimizations, video length was limited to approximately 300 frames (10~s) during training and 1,100 frames (approximately 37~s) during inference at 30~fps.

Longer videos required additional temporal subsampling, which discarded motion information particularly important for short signs and fingerspelling. Our objective was to process long videos without further reducing the frame rate.

\subsection{Video Processing with Overlapping Temporal Chunks}
\label{sec:09-chunking}

To reduce video encoder complexity, the input video is divided into overlapping chunks of fixed length.

Let the input video sequence be
\begin{equation}
X=(x_0,x_1,\ldots,x_{T-1}),
\end{equation}
where $T$ is the number of frames. Let $L$ denote the chunk length, $O$ the overlap between adjacent chunks, and $S$ the stride between chunk starts:
\begin{equation}
S=L-O.
\end{equation}
Each chunk is processed independently by the same video encoder:
\begin{align}
X_i &= (x_{iS},\ldots,x_{iS+L-1}),\\
Z_i &= E_\theta(X_i).
\end{align}

The outputs of all chunks are merged into a single video token sequence:
\begin{equation}
Z=\operatorname{Merge}(Z_0,Z_1,\ldots,Z_{K-1}),
\end{equation}
which is passed to the language model.

Here, $E_\theta$ is the MViT video encoder, $Z_i$ denotes the resulting video tokens, and $\operatorname{Merge}$ is the token merging operator described below.

\begin{figure*}[t]
\centering
\includegraphics[width=.92\textwidth]{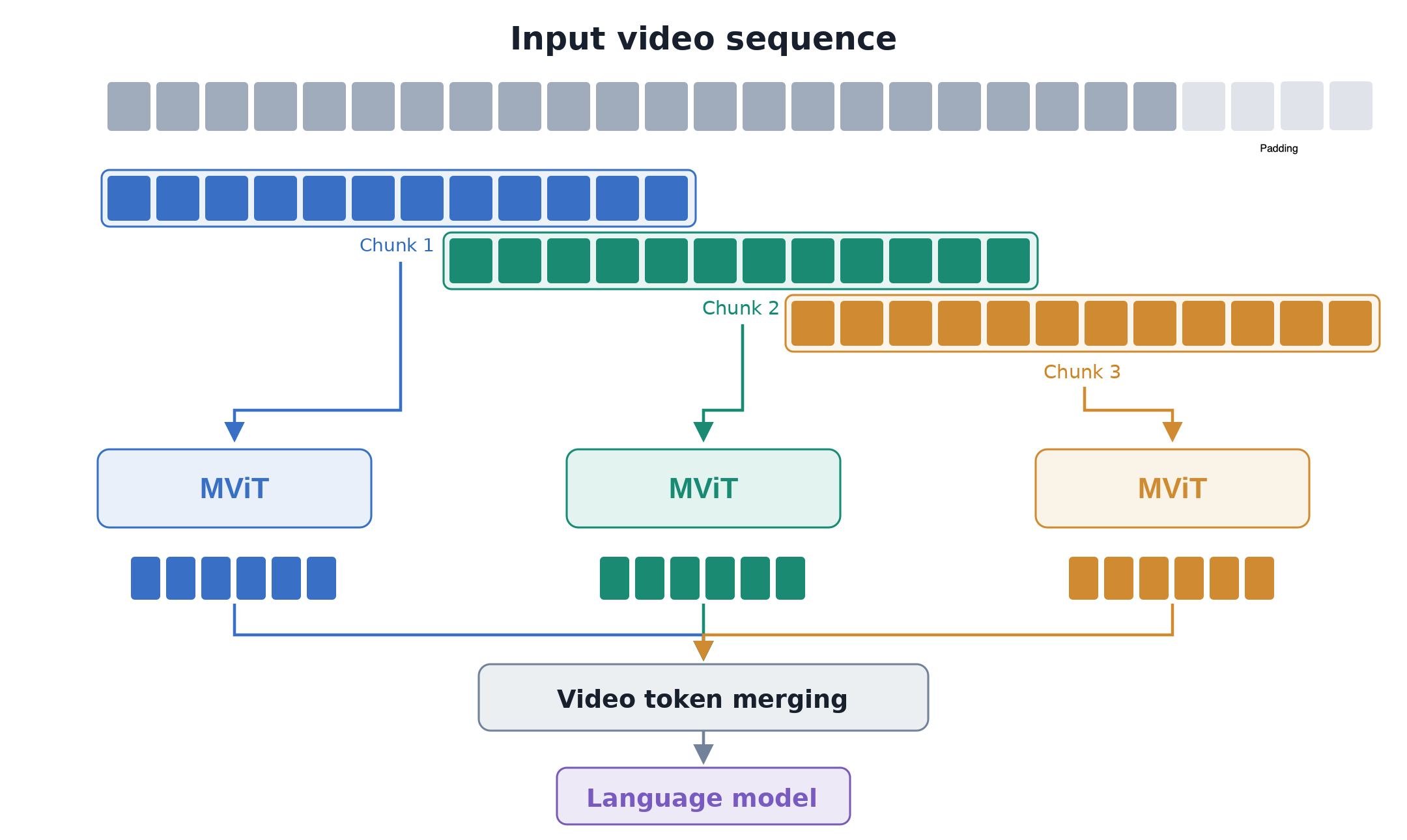}
\caption{Architecture for long video processing using overlapping temporal chunks.}
\label{fig:09-chunking}
\end{figure*}

Figure~\ref{fig:09-chunking} illustrates the overall architecture. Overlap supposedly mitigates boundary effects from independent chunk processing and provides additional temporal context for signs occurring near chunk boundaries.

Our model uses $L = 62$, $S = 40$, and $O = 22$. In experiments with T5Gemma 2 1B--1B \citep{zhangT5Gemma2Seeing2025}\footnote{\url{https://huggingface.co/google/t5gemma-2-1b-1b}}, varying chunk length ($L = 62$ and $L = 158$) and overlap ($O$ from 22 to 54) under otherwise identical conditions changed validation BLEU-4 by no more than approximately 3\% relative, indicating low sensitivity to these parameters within the tested range.

\subsubsection{Temporal Alignment of Video Tokens}
\label{sec:09-alignment}

Merging outputs from adjacent chunks requires alignment of their video token positions.

Let $N$ denote the combined temporal downsampling factor
of preprocessing and the video encoder. In our configuration, this factor combines input frame subsampling (frame\_interval $=2$) and the temporal convolution stride of MViT patch embedding (stride $=2$), giving $N = 2\cdot 2 = 4$. Ignoring boundary effects, the nominal temporal positions of output tokens correspond to input frame indices $0,N,2N,3N,\ldots$.

The nominal global temporal position of token $j$ in chunk $i$ is
\begin{equation}
t_{i,j}=iS+jN.
\end{equation}
To align adjacent chunks, the stride is chosen to be a multiple of the downsampling factor:
\begin{equation}
S\bmod N=0,
\end{equation}
so that overlapping tokens satisfy
\begin{equation}
t_{i,j}=t_{i+1,j-S/N}.
\end{equation}

\begin{figure*}[t]
\centering
\includegraphics[width=.95\textwidth]{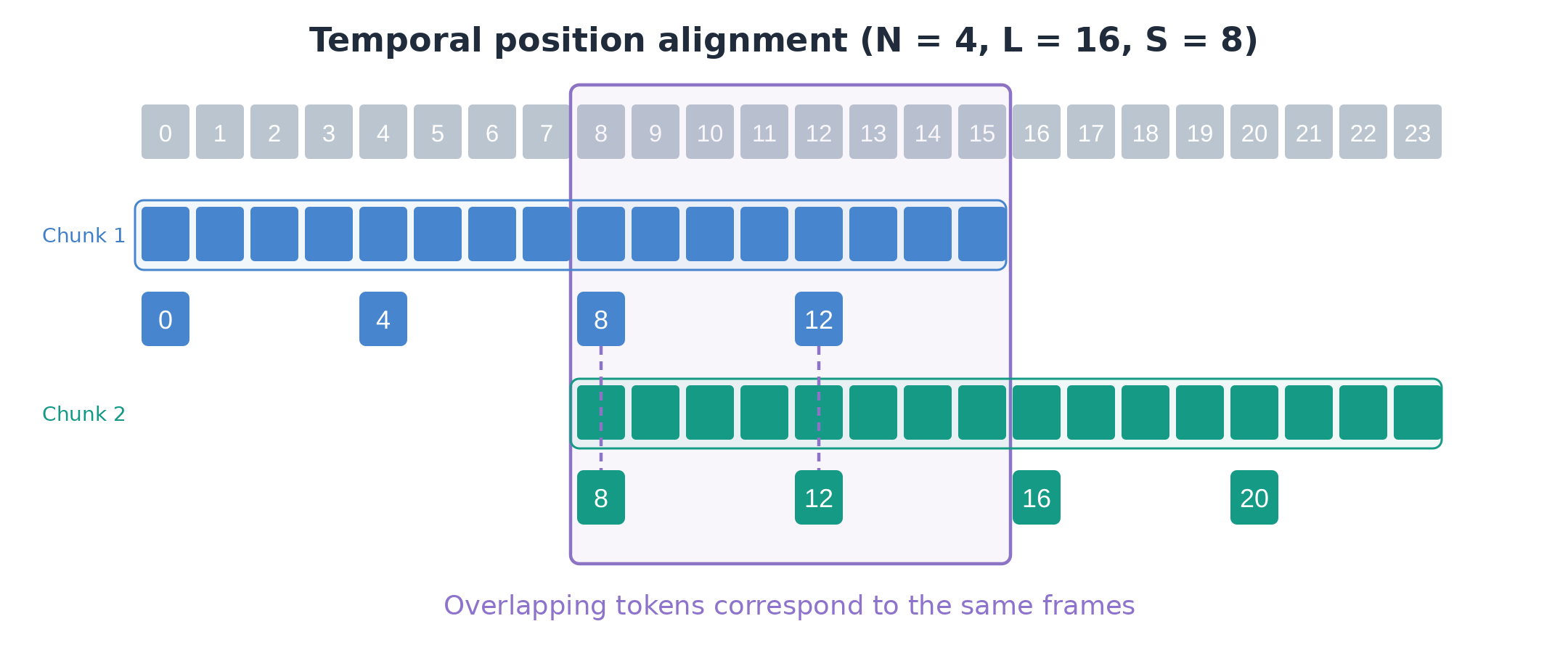}
\caption{Temporal alignment of video tokens from adjacent chunks. Illustrative example: $N=4$, $L=16$, $S=8$. Labels indicate the corresponding input frame indices.}
\label{fig:09-alignment}
\end{figure*}

As illustrated in Figure~\ref{fig:09-alignment}, when the stride is a multiple of the downsampling factor, corresponding output tokens from adjacent chunks refer to the same nominal temporal position in the original video and can be merged without interpolation.

All non-final chunks have identical output token counts and relative positions, allowing a common alignment procedure. The final chunk may be shorter than $L$. The number of chunks for a video of length $T$ is
\begin{equation}
K=1+\max\left(0,\left\lceil\frac{T-L}{S}\right\rceil\right).
\end{equation}
Chunks are passed to the video encoder in microbatches, with equal temporal lengths within each microbatch. A short final chunk is therefore padded along the temporal axis with constant-valued frames to match the longest chunk in the microbatch (typically the full chunk length). The number of valid output tokens for each video is computed analytically from its actual length, accounting for the downsampling factor and MViT parameters. The merged sequence is truncated to this number, discarding tokens corresponding to padded frames.

\subsubsection{Merging Chunk Output Video Tokens}
\label{sec:09-merge}

We considered several methods for merging the outputs of adjacent chunks in overlapping regions.

In the averaging approach, the merged representation at temporal position $t$ is computed as
\begin{equation}
\begin{aligned}
z_t&=\frac{1}{|\mathcal I_t|}\sum_{(i,j)\in\mathcal I_t}z_{i,j},\\
\mathcal I_t&=\{(i,j):iS+jN=t\},
\end{aligned}
\end{equation}

where $z_{i,j}$ is the $j$-th token of the input chunk $Z_i$.  

\begin{figure*}[t]
\centering
\includegraphics[width=.9\textwidth]{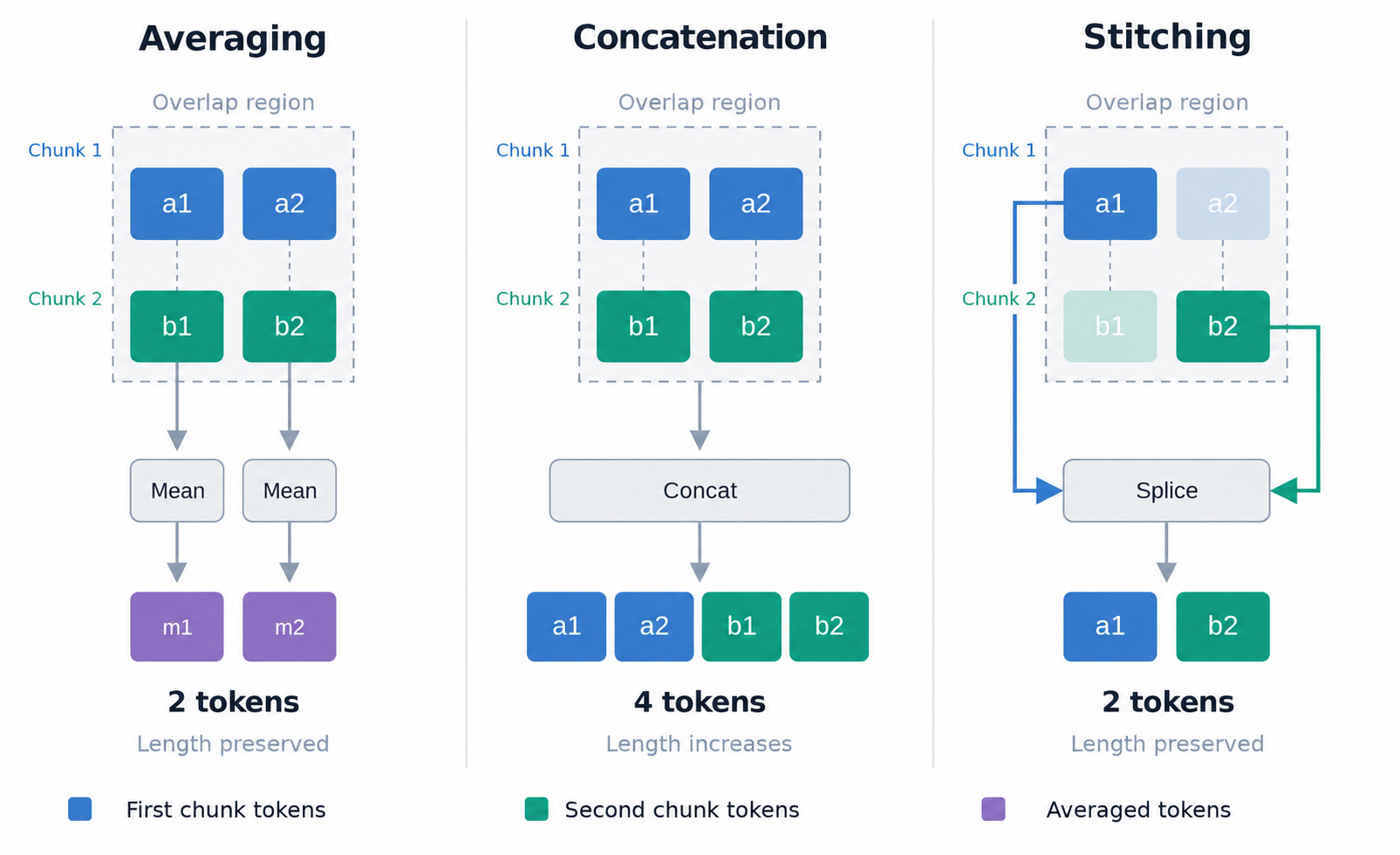}
\caption{Three methods for merging video tokens in overlapping regions: averaging, concatenation with increased sequence length, and length-preserving stitching at a transition point between chunks.}
\label{fig:09-merge}
\end{figure*}

Figure~\ref{fig:09-merge} illustrates the three methods compared experimentally: averaging; stitching at the midpoint of the actual overlapping region, taking the first half from the left chunk and the second half from the right chunk while preserving sequence length; and concatenation, retaining all tokens and increasing sequence length while assigning identical position IDs to tokens supplied to the LM corresponding to the same temporal position.

All validation results reported in this comparison were obtained on V8\_2K benchmark (Section~\ref{sec:03}). In preliminary experiments with mBART on a smaller training corpus V15, stitching outperformed averaging by approximately 4\% in BLEU-4, whereas concatenation performed worst, scoring approximately 18\% below stitching. Concatenation also increases the video token sequence length passed to the language model: for $L=62$ and $S=40$, the increase is approximately 55\% for long videos, since each chunk contributes its full length rather than only the stride (the non-overlapping portion), as in averaging and stitching. Experiments with T5Gemma 2 on a larger corpus V18 confirmed the advantage of stitching over averaging, again yielding an improvement of approximately 4\% in BLEU-4.

\subsubsection{Computational Complexity}

For a full video, the complexity of video encoder global attention blocks at fixed spatial resolution is
\begin{equation}
C_{\mathrm{full}}(T)=\mathcal O(T^2).
\end{equation}
When the video is divided into chunks of length $L$, the number of chunks for long videos is approximately
\begin{equation}
K\approx\frac{T}{L-O},
\end{equation}
and the total attention complexity across all chunks is
\begin{equation}
C_{\mathrm{chunk}}(T)=\mathcal O(KL^2)
=\mathcal O\left(\frac{TL^2}{L-O}\right).
\end{equation}
For fixed $L$ and $O$, complexity scales linearly with the original video length. 
Linear scaling applies to the video encoder, not to the entire model. The language model receives the merged sequence to model dependencies across different temporal regions of the video, so its computational complexity is not affected by chunking.

\subsection{Training with Chunks}
\label{sec:09-checkpointing}

End-to-end training requires intermediate activations to be retained for gradient computation. As the number of chunks increases, the memory required to store these activations grows, limiting the maximum video length. We investigated two approaches to this problem.

\subsubsection{Training on a Random Subset of Chunks}

In the first approach, all chunks were processed, but gradients were computed only for a randomly selected subset; the remaining chunks were processed without retaining activations. The language model received information from the entire video, but gradients were propagated through the video encoder only for the selected chunks. We expected random sampling to provide sufficiently diverse training signals over several iterations, but experiments showed that this approach was less effective for optimizing the video encoder compared with activation checkpointing approach described below.

In the comparison experiments, one random chunk per video was selected for gradient computation. These experiments used long chunks (length 314, stride 240) and a batch size of 2; GPU memory constraints prevented gradient computation through more than one chunk per video. The short final chunk was excluded from random selection to avoid propagating gradients only through this chunk when the total number of chunks was small. Training on all chunks using activation checkpointing outperformed the single-random-chunk approach by approximately 22\% in validation BLEU-4.

\subsubsection{Processing All Chunks with Activation Checkpointing}

The final configuration uses activation checkpointing. Chunks are processed in microbatches: during the forward pass, only the tensors required to reconstruct the computation are retained, and intermediate video encoder activations are recomputed during the backward pass.

Checkpointing is applied adaptively. If the number of chunks in the local batch does not exceed the maximum microbatch size, all chunks are processed in one pass, retaining activations without recomputation. Otherwise, they are divided into microbatches, each processed with checkpointing (the unit of recomputation is a microbatch rather than an individual layer). The maximum microbatch size depends on available GPU memory: on an NVIDIA H100 (80~GB), it was 20 chunks for mBART (0.6B) and 15 for T5Gemma 2 1B–1B. This enables gradient propagation through all chunks under GPU memory constraints.

\begin{figure*}[t]
\centering
\includegraphics[width=.9\textwidth]{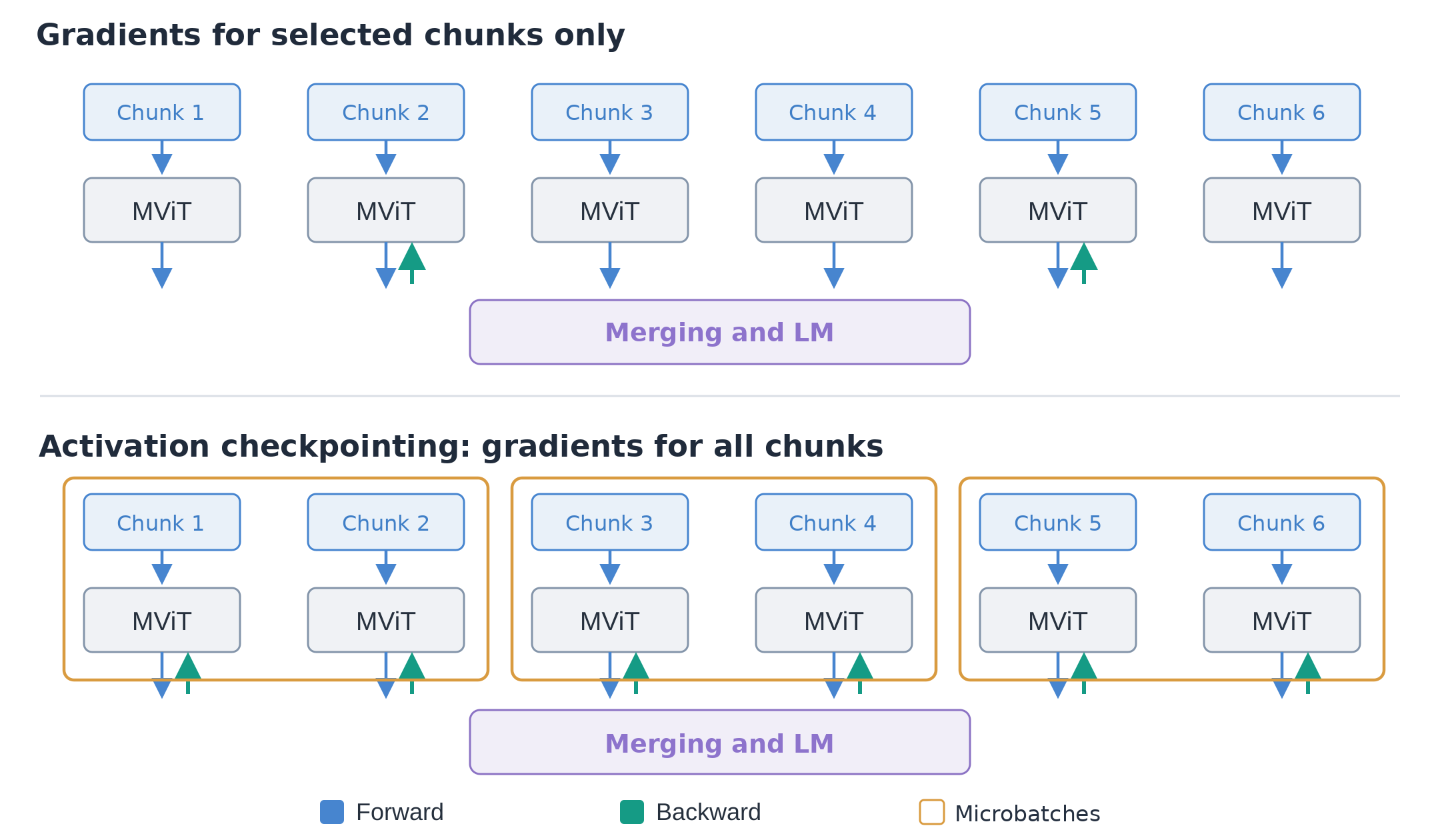}
\caption{Comparison of two approaches to video encoder training on long video sequences.}
\label{fig:09-checkpointing}
\end{figure*}

The two approaches are compared in Figure~\ref{fig:09-checkpointing} and Table~\ref{tab:09-checkpointing}.

\begin{table*}[t]
\centering\small
\caption{Comparison of video encoder training methods with chunking.}
\label{tab:09-checkpointing}
\begin{tabularx}{\textwidth}{>{\raggedright\arraybackslash}Xcc}
\toprule
\textbf{Property} & \textbf{Random chunks} & \textbf{Checkpointing}\\
\midrule
All frames processed in the forward pass & $\checkmark$ & $\checkmark$\\
Gradient propagation through all chunks & $\times$ & $\checkmark$\\
Reduced memory for retained activations & $\checkmark$ & $\checkmark$\\
Activation recomputation & $\times$ & $\checkmark$\\
Full end-to-end training on the entire sequence & Limited & $\checkmark$\\
Used in the final configuration & $\times$ & $\checkmark$\\
\bottomrule
\end{tabularx}
\end{table*}

Despite the recomputation overhead, activation checkpointing was selected because it enabled gradient propagation through all chunks and yielded better translation quality.

\subsection{Dynamic Batching and Distributed Load Balancing}
\label{sec:09-balancing}

Removing the video-length constraint by chunking increased variability in both computational cost and target text length.

Previously, long videos were subsampled to a specified maximum length, so the ratio of maximum and minimum video lengths within a batch generally did not exceed 1.5 and rarely reached 2; this variability had little effect on training speed or stability. With chunking, additional subsampling became unnecessary, and substantially larger length ratios became possible.

For V15\_ext3 (over 1 million samples, median length 250 frames), the ratio of maximum to minimum video length in a local batch of two videos had a median of 1.3 and a 90th percentile of 1.9 before chunking (subsampling to 300 frames), versus 1.4 and 2.4 after chunking (full length), with outliers reaching 20--30. Variability is greater on the larger V18 dataset, which contains longer videos. Smart Sampler (described below) bounds this ratio by $1/(1-\delta)\approx1.11$ ($\delta=0.10$), reducing the median to 1.04 and the 90th percentile to 1.08.

Previously minor problems thus became significant: uneven GPU workloads, batch size constrained by the longest samples, and substantial variation in number of target tokens per optimization step across iterations.

The proposed methods are not specific to chunking and apply to training on variable-length videos regardless of the processing method, although chunking made them particularly important in our setting.

\subsubsection{GPU Workload Balancing}

With PyTorch DistributedDataParallel (DDP), each GPU processes its own local batch. Random batching leads to substantially different GPU workloads because video lengths vary.

Since gradient synchronization waits for all GPUs, iteration time is approximately determined by the most computationally expensive local batch:
\begin{equation}
t_{\mathrm{step}}\approx\max_{g=1,\ldots,G}t_g+t_{\mathrm{sync}},
\end{equation}
where $G$ is the number of GPUs, $t_g$ is the local batch processing time on GPU $g$, and $t_{\mathrm{sync}}$ is the synchronization overhead. Faster GPUs consequently spend part of the iteration waiting for slower GPUs. Padding videos of different lengths to a common length introduces additional overhead.

\begin{figure*}[t]
\centering
\includegraphics[width=.88\textwidth]{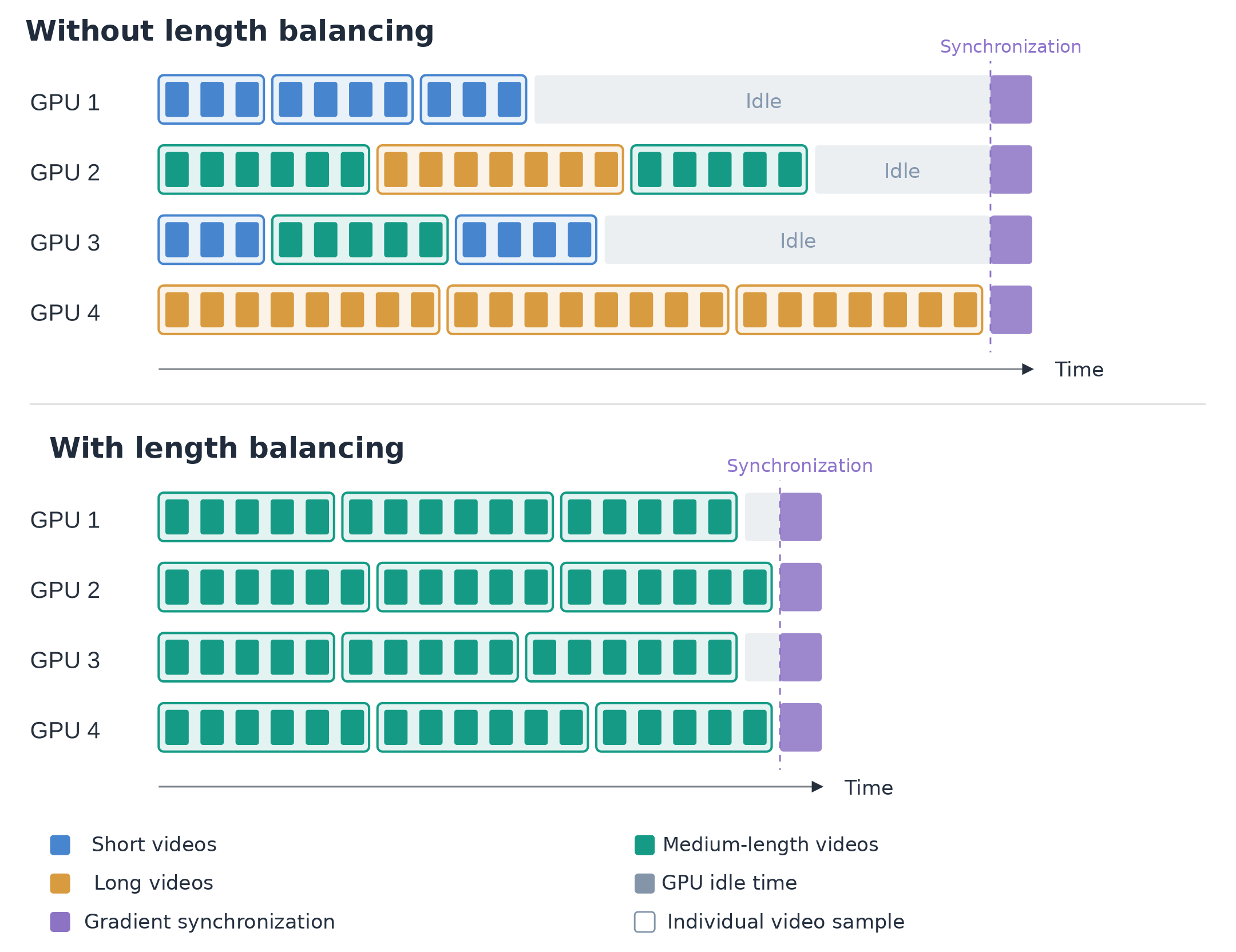}
\caption{Effect of video-length-based load balancing on GPU utilization in distributed training. Even with equal numbers of samples, GPU workloads may differ; devices that finish earlier wait for gradient synchronization.}
\label{fig:09-gpu-balancing}
\end{figure*}

Figure~\ref{fig:09-gpu-balancing} illustrates the effect of workload imbalance on iteration time.

Without load balancing, chunking was expected to increase training time per epoch by approximately 40\%, reflecting the additional frames processed due to the removal of sampling and chunk overlap. In practice, however, training time per epoch increased by up to a factor of three. Table~\ref{tab:09-epoch} reports relative epoch durations on the V15\_ext3 subset (1.06 million samples, 281 million frames; 32 H100 GPUs, local batch size 2), normalized to training without chunking.

\begin{table}[t]
\centering\small
\caption{Relative epoch duration on the V15\_ext3 subset, normalized to training without chunking.}
\label{tab:09-epoch}
\begin{tabularx}{\columnwidth}{>{\raggedright\arraybackslash}Xr}
\toprule
\textbf{Configuration} & \textbf{Epoch duration}\\
\midrule
Without chunking & $1.0\times$\\
Chunking, ideal balancing (estimated) & $1.36\times$\\
Chunking, random batches & $2.3\times$\\
Chunking, Smart Sampler + dynamic BS & $1.44\times$\\
\bottomrule
\end{tabularx}
\end{table}

\begin{figure*}[t]
\centering
\includegraphics[width=.92\textwidth]{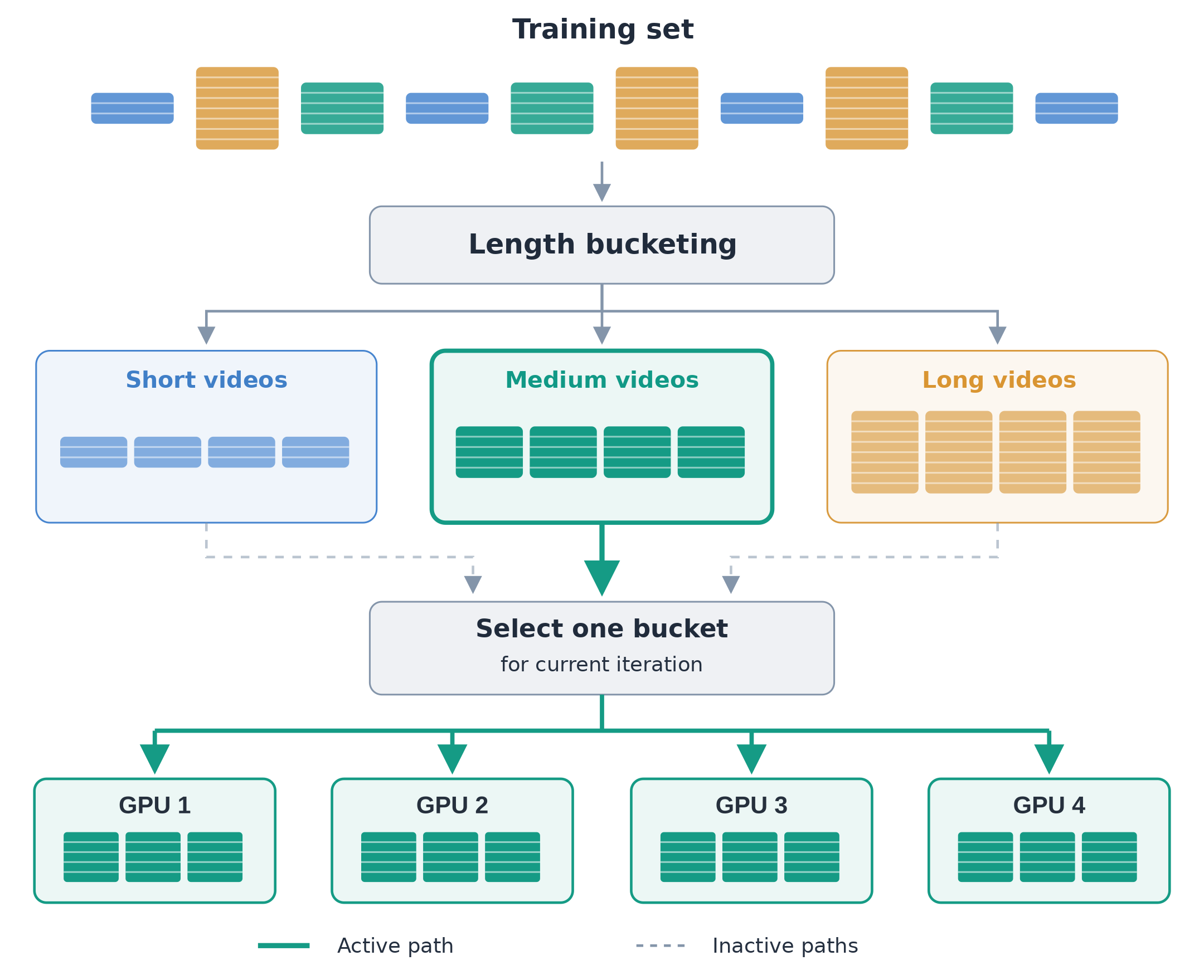}
\caption{Smart Sampler. At each iteration, a single group shared across all GPUs is selected, and local batches are formed from distinct videos of comparable duration.}
\label{fig:09-smart-sampler}
\end{figure*}

To address this imbalance, we developed Smart Sampler, a batching algorithm that groups samples by video length so that all GPUs process videos of similar lengths within an iteration, reducing padding within local batches and GPU idle time (Figure~\ref{fig:09-smart-sampler}).

At the beginning of each epoch, samples are sorted by video length in descending order and greedily partitioned into groups of similar lengths. Each group is built around the longest remaining sample (the anchor) and includes samples whose lengths are at least $(1-\delta)$ times the anchor length ($\delta=0.10$). The size of each group except the last is adjusted to a multiple of the global batch size. Samples within each group are shuffled, global batches are formed, and their order is shuffled again. Each global batch is partitioned across GPUs, so that each device receives a subset of videos of similar lengths. Combined with dynamic batch sizing (Section~\ref{sec:09-dynamic-bs}), Smart Sampler brings epoch duration close to the ideally balanced case (within $6\%$).

\subsubsection{Dynamic Batching and Token-Level Batch Size Stabilization}
\label{sec:09-dynamic-bs}

With a fixed batch size (BS), its maximum is constrained by the longest videos. Consequently, short videos leave GPU memory underutilized, and fewer samples are processed per iteration than would otherwise be possible.

We therefore adjust BS dynamically: larger batches for short videos and smaller batches for long videos, down to one sample per GPU. This improves GPU memory utilization and reduces the number of iterations per epoch.

Dynamic batching offers an additional benefit related to the token-level SLT loss. Cross-entropy is computed for each target token and averaged over all non-padding target tokens in the batch\footnote{For single GPU. In case of DDP formulae are more complex}:
\begin{equation}
\mathcal L_B(\theta)=\frac{1}{M_B}
\sum_{i=1}^{B}\sum_{j=1}^{m_i}\ell_{i,j}(\theta),
\quad
M_B=\sum_{i=1}^{B}m_i,
\end{equation}
where $B$ is the number of samples, $m_i$ is the number of target tokens in example $i$, and $M_B$ is their sum over the batch. The gradient is
\begin{equation}
\nabla_\theta\mathcal L_B=
\frac{1}{M_B}\sum_{i=1}^{B}\sum_{j=1}^{m_i}
\nabla_\theta\ell_{i,j}.
\end{equation}

The number of averaged gradient contributions is determined not by the number of videos but by the total number of target tokens $M_B$, which we call the number of target tokens per optimization step:
\begin{equation}
B_{\mathrm{eff}}^{\mathrm{tok}}=M_B.
\end{equation}
This is not equivalent to batch size in samples (tokens from the same video are statistically dependent), but the number of tokens over which the gradient is averaged is an important optimization characteristic.

\begin{figure*}[t]
\centering
\includegraphics[width=.9\textwidth]{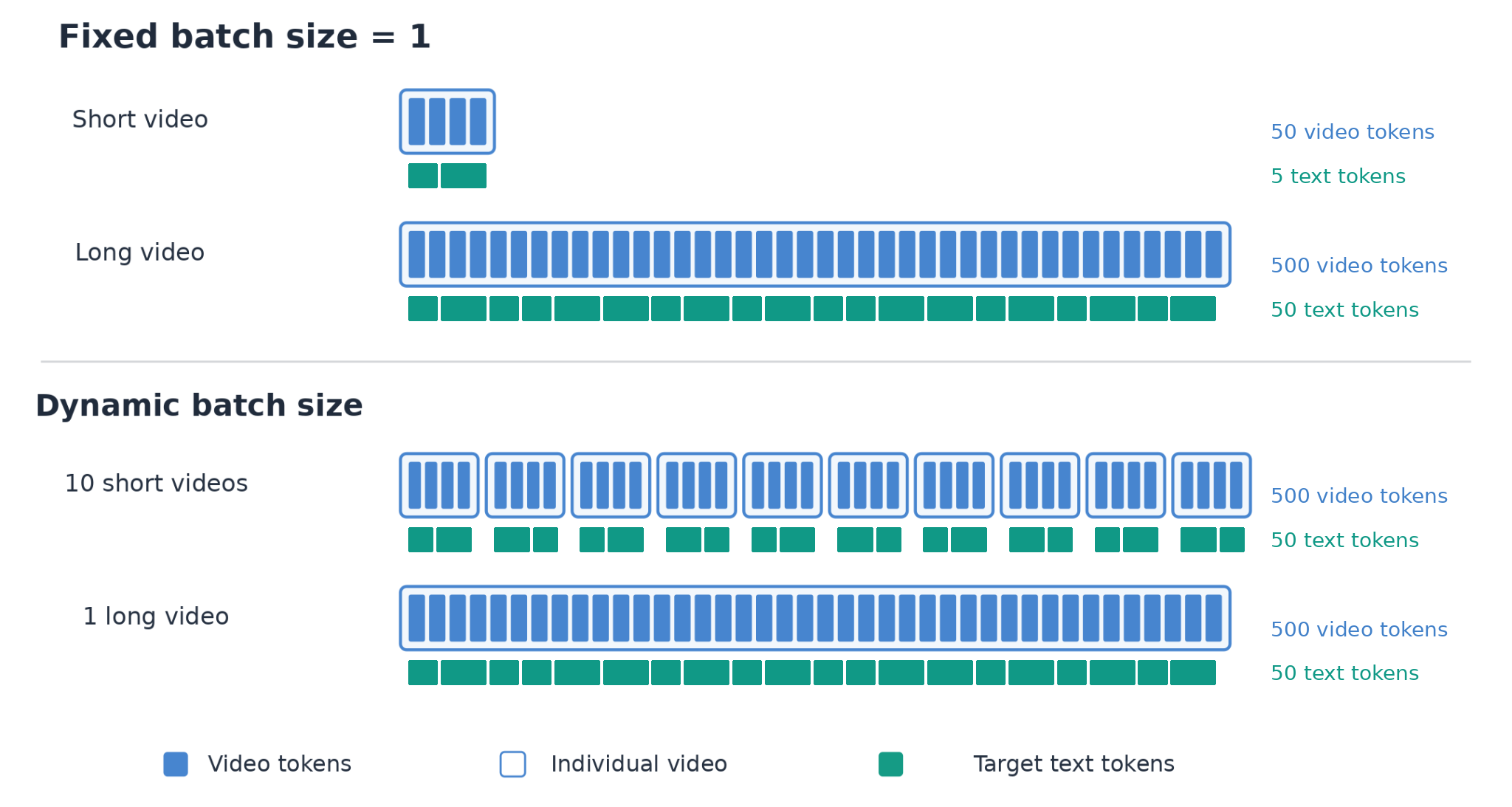}
\caption{Comparison of fixed and dynamic batch sizes in terms of the numbers of video and target text tokens processed. Boxes represent individual video sequences; cross-entropy is averaged over target text tokens from all samples in the batch. The video token counts are illustrative.}
\label{fig:09-dynamic-batch}
\end{figure*}

Consider an illustrative example in which GPU memory accommodates either ten short videos of 50 video tokens each or one long video of 500 tokens in a single pass. For simplicity, assume that the number of target text tokens is proportional to the number of video tokens. With a fixed BS determined by the longest samples, batches of short and long videos differ tenfold in number of target tokens per optimization step; with dynamic BS, the total numbers of video and target text tokens are equal in both cases. Figure~\ref{fig:09-dynamic-batch} illustrates this example. The effect on real data is evaluated below.

Text length is not strictly proportional to video length, but in SLT, longer videos tend to have longer annotations. Batches with approximately constant video token counts are therefore expected to exhibit less variation in target text token counts.

With fixed BS, stabilizing the number of gradient contributions per update might require gradient accumulation with a variable number of accumulation steps and corresponding loss normalization. Dynamic batching approximately stabilizes the number of target tokens per optimization step directly during batch construction.

This facilitates the use of uniform learning-rate and gradient-accumulation settings across video lengths. Gradient accumulation can be omitted or applied with the same settings across video lengths, allowing uniform optimization settings.

The distribution of target text token counts per optimization step (global batch, 32 GPUs) was estimated on the V15\_ext3 subset using the mBART tokenizer. Length-based grouping for load balancing alone increases token count variability, whereas dynamic batching reduces it by approximately one third while maintaining load balancing (Table~\ref{tab:09-token-cv}).

\begin{table*}[t]
\centering\small
\caption{Variability in target text token counts per optimization step (V15\_ext3, mBART tokenizer).}
\label{tab:09-token-cv}
\begin{tabularx}{\textwidth}{>{\raggedright\arraybackslash}Xrrr}
\toprule
\textbf{Batching method} & \textbf{Coefficient of variation} & \textbf{Median} & \textbf{Interquartile range (Q1; Q3)}\\
\midrule
Random batches & $0.05$ & $\approx 940$ & $910$; $970$\\
Fixed BS (length-based) & $0.25$ & $\approx 920$ & $760$; $1110$\\
Dynamic BS & $0.16$ & $\approx 1050$ & $940$; $1170$\\
\bottomrule
\end{tabularx}
\end{table*}

On V15\_ext3, the relationship between target text and video token counts is approximately linear (Table~\ref{tab:09-token-slope}): for RSL and SR, there is approximately one text token per seven video tokens; for fingerspelling, the relationship has a substantially smaller slope and weaker correlation. Stabilizing video token counts therefore approximately stabilizes target text token counts as well.

\begin{table}[t]
\centering\small
\caption{Relationship between target text and video token counts (V15\_ext3): linear fit slope and Pearson correlation.}
\label{tab:09-token-slope}
\begin{tabularx}{\columnwidth}{>{\raggedright\arraybackslash}Xcc}
\toprule
\textbf{Signing type} & \textbf{Slope} & \textbf{Pearson $r$}\\
\midrule
RSL and SR & $\approx 0.14$ & $\approx 0.65$\\
Fingerspelling & $\approx 0.056$ & $\approx 0.45$\\
\bottomrule
\end{tabularx}
\end{table}

Batch size for each group is chosen to keep the number of chunks processed per GPU approximately constant: the local batch size is $\max\!\left(\lfloor C_{\max}/K_{\mathrm{gr}}\rfloor,\,B_{\min}\right)$, where $C_{\max}$ is the maximum number of chunks per video encoder pass and $K_{\mathrm{gr}}$ is the chunk count of the longest video in the group. BS decreases to as little as one sample for long videos and increases for short videos.

\subsection{Experimental Results}
\label{sec:09-results}

Overlapping chunking extended the range of supported video lengths and reduced memory requirements, while activation checkpointing and optimized batching enabled efficient end-to-end training on long videos. Table~\ref{tab:09-results} summarizes the main results. Maximum training and inference frame counts are reported for mBART (for T5Gemma 2, video length is limited by the available data); epoch duration is estimated for V15\_ext3 on 32 H100 GPUs with Smart Sampler; BLEU-4 on long videos is measured on a benchmark of 233 videos longer than 30~s.

\begin{table*}[t]
\centering\small
\caption{Results of optimizing long video processing.}
\label{tab:09-results}
\begin{tabularx}{\textwidth}{>{\raggedright\arraybackslash}Xrr}
\toprule
\textbf{Property} & \textbf{Before optimization} & \textbf{After optimization}\\
\midrule
Maximum input frames at inference & $1,100$ & $4,000$\\
Relative maximum video length & $1.0\times$ & $\approx3.64\times$\\
Relative GPU memory usage at inference & 100\% & $18.5$\%\\
BLEU-4 on videos longer than 30~s & $39.7$ & $45.3$\\
Maximum training frames & $\approx300$ & $\approx4000$\\
Epoch duration & $1.0\times$ & $\approx1.44\times$\\
\bottomrule
\end{tabularx}
\end{table*}

As shown in Table~\ref{tab:09-results}, the maximum video length at inference increased by a factor of approximately 3.6, while GPU memory usage decreased by approximately 80\%.

The comparison was conducted on an inference benchmark. For its longest video (1,100 frames), peak GPU memory allocation for the mBART-based model (0.6B) decreased from $48.5$~GB (FP32, without chunking) to $8.97$~GB (FP32, with chunking), a reduction by a factor of approximately $5.4$. For the T5Gemma 2-based model (2B) with chunking, peak FP32 memory allocation on the same 1,100 frames was $15.13$~GB, reflecting the larger language model.

With chunking, maximum video length is constrained not only by the video encoder but also by the maximum language model input length. Initial experiments used mBART, whose encoder supports up to 1,024 tokens. In addition to video tokens, the encoder input contains special tokens: a trainable CLS token and, in the corresponding modes, a fingerspelling recognition prefix (3 tokens) and preceding textual context. Target language tokens and BOS/EOS belong to the decoder and do not consume this budget. The video token limit is therefore set to approximately 1000, leaving room for special tokens. With $N=4$, this corresponds to approximately 4,000 video frames; the limit is imposed by mBART rather than chunking.

Switching to T5Gemma 2 (maximum input length of 128,000 tokens) effectively removes this constraint for our data: the longest video in the current dataset (approximately 11,500 frames) corresponds to $\approx 2875$ video tokens ($11,500/N$, $N=4$), more than 40 times below the model's input length limit.

\subsubsection{Effect on Translation Quality for Long Videos}

Processing long videos without additional temporal subsampling preserves more motion information. On the benchmark of videos longer than 30~s ($\approx 900$ frames), chunking yielded a relative improvement of 14\% in BLEU-4.

\subsection{Conclusions}
\label{sec:09-conclusions}

We developed a combination of architectural and algorithmic optimizations for efficient long video processing.

Dividing videos into overlapping chunks of fixed length reduced video encoder attention complexity from quadratic to linear in video length for fixed chunking parameters. Choosing a stride that is a multiple of the temporal downsampling factor enabled temporal alignment of output video tokens without interpolation.

Activation checkpointing enabled end-to-end training with gradient propagation through all chunks under GPU memory constraints.

Processing long videos without additional temporal subsampling increased variability in sample lengths, making previously minor issues of GPU workload imbalance and fluctuations of number of target tokens per optimization step significant. Dynamic batching reduces padding and GPU idle time, improves GPU memory utilization, stabilizes the number of target tokens per optimization step, and facilitates the use of uniform optimization settings across video lengths. It is also applicable to video-to-text training without chunking.

Overall, the maximum input video length at inference increased from 1,100 to 4,000 frames. This limit is imposed by mBART and does not apply to T5Gemma 2. The chunk-based video encoder imposes no fixed architectural limit on the total video length. GPU memory usage decreased by approximately 80\%, and BLEU-4 on test videos longer than 30~s improved by 14\% relative to the baseline without chunking. Further ablation studies are needed to quantify the contributions of individual optimizations.

\section{Evaluation Protocol and Quality Metrics}
\label{sec:10}

\subsection{Challenges in Evaluating Sign Language Translation}
\label{sec:10-problem}

Sign Language Translation (SLT) traditionally uses machine translation metrics based primarily on surface-form similarity to reference translations: BLEU \citep{papineniBleuMethodAutomatic2002}, ROUGE \citep{linROUGEPackageAutomatic2004}, METEOR \citep{banerjeeMETEORAutomaticMetric2005}, and chrF \citep{popovicChrFCharacterNgram2015}.

A single signed utterance may have lexically different but semantically equivalent translations. This is particularly relevant to RSL, whose grammatical structure differs substantially from that of Russian. Conversely, errors involving negation, the subject or object of an action, or causal relationships can alter meaning despite high lexical similarity.

On the Golden test, SignFlow-SLT outperformed professional translators according to traditional metrics but performed substantially worse according to subjective expert assessments. This motivated the development of a semantic metric.

\subsection{Development of a Calibrated LLM-as-a-Judge Metric}
\label{sec:10-llm}

\begin{figure*}[t]
\centering
\includefigure[width=\textwidth]{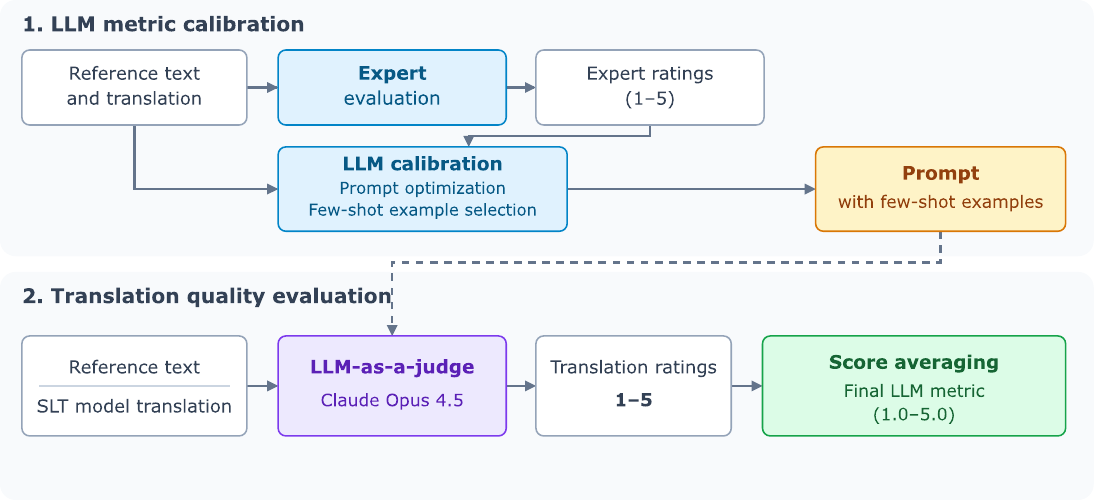}
\caption{Calibration and application of the LLM-as-a-judge metric for SLT.}
\label{fig:10-calibrated}
\end{figure*}

In the LLM-as-a-judge approach, a language model assesses the semantic agreement between a candidate translation and a reference translation. Rather than directly applying an arbitrary LLM, we first calibrate the judge against human ratings (Figure~\ref{fig:10-calibrated}).

The development procedure comprises:
\begin{itemize}
\item constructing a benchmark of reference--translation pairs with human ratings on a five-point ordinal scale;
\item developing and optimizing a prompt containing evaluation criteria;
\item selecting few-shot samples;
\item comparing proprietary LLMs in terms of agreement with human ratings.
\end{itemize}

After calibration, the LLM rates each translation on a five-point scale. The dataset-level score is the mean rating across all test samples:

\begin{equation}
S_{\mathrm{LLM}}=\frac{1}{N}\sum_{i=1}^{N}s_i,
\end{equation}
where $N$ is the number of samples and $s_i$ is the rating of translation $i$.

Agreement with human ratings was measured using two indicators:

\textbf{Spearman rank correlation coefficient:}
\begin{equation}
\rho=\operatorname{corr}\bigl(
\operatorname{rank}(\mathbf{s}),\operatorname{rank}(\mathbf{h})
\bigr),
\end{equation}
where $\mathbf{s}$ and $\mathbf{h}$ are the automatic and human ratings, respectively.

\textbf{Large-disagreement rate (2+ error rate)}: the proportion of samples for which the LLM rating differs from the human rating by two or more points:
\begin{equation}
E_{2+}=\frac{1}{N}\sum_{i=1}^{N}
\mathbf{1}\!\left[|s_i-h_i|\ge 2\right].
\end{equation}

Unlike correlation, the second indicator captures the frequency of large discrepancies.

\subsubsection{Calibration Dataset}
For metric calibration and evaluation, we collected 6,600 reference--translation pairs balanced by sentence length and preliminary translation quality estimates obtained using an open-source LLM. Pairs were drawn from SLT model predictions in various experiments. To achieve a balanced distribution across quality classes, additional samples were generated using Gemini 2.5 Pro by generating sentences of specified lengths on various topics and augmenting them to match the target rating class.

\subsubsection{Annotation and Aggregation}
Annotation was performed on a crowdsourcing platform, with an average of ten ratings per sample. Annotator agreement was measured as the proportion of annotators selecting the most frequent response. The final class of each sample was determined by rounding the mean rating to the nearest integer. Annotators assessed how well the translation conveyed the original meaning according to three criteria: semantic correspondence, accuracy of information transfer (distortions, omissions, and additions), and clarity and grammatical correctness. The five-point scale was defined as follows:
\begin{itemize}
\item 1 --- the sentences have nothing in common;
\item 2 --- some words overlap, but the meaning is entirely lost;
\item 3 --- part of the meaning is conveyed, but distortions remain (important words are replaced, details are changed, or information absent from the original is added);
\item 4 --- the main meaning is conveyed, with minor differences (number, gender, tense, or omission of unimportant words);
\item 5 --- the meaning is conveyed completely, without extraneous information; paraphrasing without loss of meaning is acceptable.
\end{itemize}
The same criteria and rating scale were included in the LLM metric prompt.

\subsubsection{Validation Set and Few-Shot Samples Selection}
A validation set of 500 samples (100 per rating class) was selected from the annotated data, prioritizing the longest sentences with the highest annotator agreement. Sets of few-shot samples for the prompt were constructed from the remaining samples. The generation temperature was set to 0 for reproducibility. The few-shot sample set was selected by maximizing
\begin{equation}
\mathrm{Score}=\tfrac{1}{2}\bigl(\rho_{\mathrm{common}}+\rho_{\mathrm{mid}}\bigr)-E_{2+}-0.1\,\mathrm{KL},
\end{equation}
where $\rho_{\mathrm{common}}$ is the correlation across the entire validation set, $\rho_{\mathrm{mid}}$ is the correlation within intermediate classes 2/3/4 (the extreme classes 1 and 5 are easier to distinguish), $E_{2+}$ is the large-disagreement rate, and $\mathrm{KL}$ is the Kullback--Leibler divergence between the model and annotator rating distributions. We tested one and two samples per class, as well as two samples for classes 1 and 5 and four for classes 2/3/4.

\subsubsection{Comparison of Proprietary LLMs}
Proprietary models were compared on 180 samples annotated during the preparation of crowdsourcing quality-control tasks, using an intermediate prompt version (Table~\ref{tab:10-proprietary}). Correlations were similar across models, with Claude Opus 4.5 and Claude Sonnet 4.5 achieving the lowest large-disagreement rate; of the two, Claude Opus 4.5 had a slightly higher correlation within the intermediate classes. Few-shot examples slightly increased correlation and generally reduced large discrepancies; their benefit was substantially more pronounced when evaluating the final metric configuration (results below). Claude Opus 4.5 was selected for the final pipeline.

\begin{table*}[t]
\centering
\small
\caption{Comparison of proprietary LLMs on 180 samples using an intermediate prompt version. $\rho$ is Spearman correlation with human ratings, $\rho_{2/3/4}$ is correlation within intermediate classes, and $E_{2+}$ is the large-disagreement rate.}
\label{tab:10-proprietary}
\begin{tabularx}{\textwidth}{>{\raggedright\arraybackslash}X l c c c}
\toprule
\textbf{Model} & \textbf{Mode} & $\boldsymbol{\rho}$ & $\boldsymbol{\rho_{2/3/4}}$ & $\boldsymbol{E_{2+}}$\\
\midrule
Claude Sonnet 4.5 & few-shot & \textbf{0.87} & 0.77 & \textbf{1.7\%}\\
 & zero-shot & 0.86 & 0.76 & 2.8\%\\
Claude Opus 4.5 & few-shot & \textbf{0.87} & 0.79 & \textbf{1.7\%}\\
 & zero-shot & 0.86 & 0.76 & 2.8\%\\
Gemini 2.5 Pro & few-shot & 0.85 & \textbf{0.81} & 5.6\%\\
 & zero-shot & 0.84 & 0.77 & 6.1\%\\
Gemini 3 Pro Preview & few-shot & \textbf{0.87} & 0.78 & 3.3\%\\
 & zero-shot & 0.86 & 0.76 & 3.9\%\\
\bottomrule
\end{tabularx}
\end{table*}

\subsubsection{Final Configuration}
The final prompt uses two few-shot samples per class (temperature 0). On the main benchmark (Section~\ref{sec:10-local}), this configuration with Claude Opus 4.5 achieved an overall correlation of 0.92 and a large-disagreement rate of 0.8\%, compared with 0.86 and 4.4\% without few-shot samples. Correlation within intermediate classes 2/3/4 is 0.84 versus 0.74.

The Claude-based metric substantially outperforms BLEU-4 and ROUGE-L in correlation with human ratings: 0.92 versus 0.57 and 0.64, respectively (the full pairwise metric correlation matrix is shown in Figure~\ref{fig:10-heatmap}).

\subsection{Local Alternatives to the Claude-Based LLM Metric}
\label{sec:10-local}

Reliance on a paid external API complicates large-scale evaluation and integration into the training pipeline. To integrate the metric into the SLT training pipeline, we investigated three categories of locally executable metrics:
\begin{itemize}
\item computationally efficient BLEU, ROUGE, METEOR, and chrF;
\item a local LLM implementation of our LLM-as-a-judge metric;
\item pretrained neural evaluation metrics, COMET and BLEURT.
\end{itemize}

Comparisons with the Claude Opus 4.5 implementation were conducted on the main benchmark of 4,750 reference--translation pairs, hereafter referred to as 5K. This benchmark is a class-balanced subsample of the original 6,600 pairs: after excluding the 500 validation samples and the samples included in the final few-shot candidate sets, 4,750 pairs is the largest class-balanced selection the remaining pool allows (950 per rating class, additionally balanced by sentence length). Other models and metrics were also evaluated on this benchmark.

\subsubsection{Local Implementation of the LLM Metric}

We investigated open-weight LLMs deployable on a single H100 GPU (80~GB), all evaluated in few-shot mode with the final prompt. The models included Qwen 3.6-35B-A3B, Qwen 3.5-122B-A10B (quantized), LLaMA 3.3 70B (quantized), DeepSeek-R1-Distill-Qwen-32B and DeepSeek-R1-Distill-Llama-70B-FP8 (both without reasoning mode), and Gemma 4-31B-it. Table~\ref{tab:10-local} presents the results.

Gemma 4 achieved the highest agreement with human ratings among the evaluated local models: correlation with human ratings matched Claude's baseline correlation of 0.92, while the large-disagreement rate increased from 0.8\% to 2.4\%. This eliminates the need for an external API albeit with a higher large-disagreement rate.

\begin{table*}[t]
\centering
\small
\caption{Open-weight LLMs as judges on the 5K benchmark (single H100 GPU, 80~GB, few-shot, final prompt). $\rho_{\mathrm{H}}$ is correlation with human ratings, $\rho_{\mathrm{C}}$ is correlation with Claude Opus 4.5 ratings, $E_{2+}$ is the large-disagreement rate, \texttt{Total runtime} is total time for processing the 5K benchmark, \texttt{s/query} represents time for 5-sample batch query. For Claude Opus 4.5, $\rho_{\mathrm{H}}=0.92$ and $E_{2+}=0.8\%$. Quantized versions are marked with $*$.}
\label{tab:10-local}
\begin{tabularx}{\textwidth}{>{\raggedright\arraybackslash}X c c c c c}
\toprule
\textbf{Model} & $\boldsymbol{\rho_{\mathrm{H}}}$ & $\boldsymbol{\rho_{\mathrm{C}}}$ & $\boldsymbol{E_{2+}}$ & \textbf{Total runtime} & \textbf{s/query}\\
\midrule
Qwen 3.6-35B-A3B & 0.90 & 0.92 & 3.6\% & 2 min 49 s & 0.18\\
Qwen 3.5-122B-A10B$^{*}$ & 0.90 & 0.93 & 2.6\% & 4 min 43 s & 0.30\\
LLaMA 3.3 70B$^{*}$ & 0.89 & 0.92 & 3.6\% & 8 min 41 s & 0.55\\
DeepSeek-R1-Distill-Qwen-32B & 0.88 & 0.91 & 3.9\% & 8 min 55 s & 0.56\\
DeepSeek-R1-Distill-Llama-70B-FP8$^{*}$ & 0.87 & 0.90 & 3.5\% & 8 min 50 s & 0.56\\
Gemma 4-31B-it & \textbf{0.92} & \textbf{0.95} & \textbf{2.4\%} & 7 min 39 s & 0.48\\
\bottomrule
\end{tabularx}
\end{table*}

\begin{figure*}[t]
\centering
\includegraphics[width=.88\textwidth]{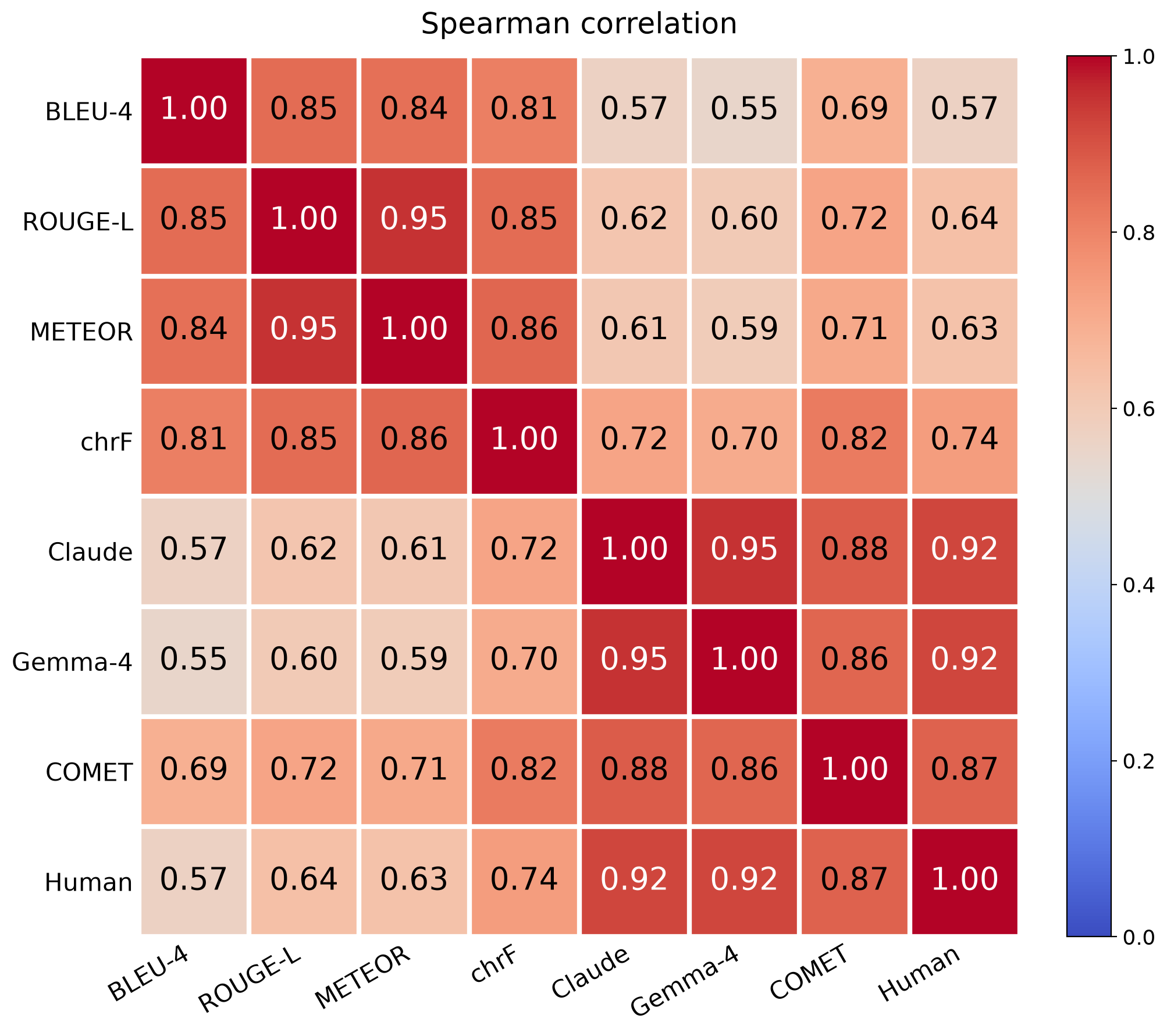}
\caption{Pairwise Spearman correlations between evaluation metrics and human ratings on the 5K benchmark.}
\label{fig:10-heatmap}
\end{figure*}

\subsubsection{Using the COMET Metric}

COMET (Crosslingual Optimized Metric for Evaluation of Translation) \citep{reiCOMETNeuralFramework2020} is a specialized machine translation metric trained to predict human ratings from textual representations produced by a pretrained language model rather than relying solely on explicit lexical-overlap statistics.

We used the \texttt{unbabel-comet==2.2.7} package and the \texttt{Unbabel/wmt22-comet-da} checkpoint.

COMET normally takes three inputs: the source text, the reference translation, and the machine translation, with the source contributing to only a subset of the model's internal features. In our setting, the source utterance in sign language is not available in textual form, so the source field was left empty and the metric effectively relied only on the reference--hypothesis pair. In this configuration, the model receives no informative source-language input and is therefore applied outside its original training conditions. COMET retains high rank agreement with human ratings and is suitable for checkpoint selection during training, but its absolute scores are systematically inflated and should not be interpreted using the standard COMET scale.

COMET's correlation with human ratings (0.87) is lower than that of the LLM metric but higher than those of all classical metrics investigated. Its lower computational cost compared with generative LLMs enables regular use during SLT model training and evaluation.

We also considered BLEURT, whose correlation with human ratings was 0.67, substantially below COMET. BLEURT was therefore not used further and is omitted from Figure~\ref{fig:10-heatmap}.

\subsubsection{Comparative Evaluation Results}

The pairwise Spearman correlation matrix (Figure~\ref{fig:10-heatmap}) characterizes the consistency of sample rankings across metrics and human ratings.

The correlation between the Claude and Gemma 4 implementations of the LLM metric was 0.95. COMET correlated with these implementations at 0.88 and 0.86, respectively.

Although COMET and BLEURT runtimes were not measured separately, both metrics are computationally inexpensive compared with generative LLM judges. Since COMET and BLEURT scores do not have a predefined mapping to the five-point human rating scale, large-disagreement rates were not computed for these metrics.

\subsubsection{Cost and Selection of the Claude Version}
In our evaluation configuration, the average inference cost was approximately \$0.001 per reference--translation pair, or about \$5 for the 5K benchmark. We evaluated the effect of model version using newer models: Claude Opus 4.8 (correlation 0.92, large-disagreement rate 0.66\%) and Claude Opus 5 (0.92 and 0.58\%), compared with Claude Opus 4.5 (0.92 and 0.8\%). The differences are minor, while switching to a newer model complicates retrospective comparisons with earlier experiments. We therefore retained Claude Opus 4.5 in the final pipeline.

\subsection{Conclusions}
\label{sec:10-conclusion}

COMET shows stronger agreement with human semantic quality ratings (0.87) than all evaluated classical metrics, including the best-performing one, chrF (0.74). BLEU, ROUGE, METEOR, and chrF remain useful as supplementary metrics for comparison with published work.

Among the evaluated metrics, the calibrated LLM-based metric achieved the highest agreement with human ratings on 5K benchmark. The Gemma 4 implementation enables local LLM-based semantic evaluation without relying on an external API. COMET was selected for routine experiments and integration into the training pipeline as a compromise between evaluation quality and computational efficiency.

All evaluated metrics rely on textual references rather than the original signed utterances. Consequently, their ability to assess translation quality remains limited by the adequacy of the reference translations.
\section{Limitations and Conclusion}
\label{sec:13}

\subsection{Summary of Findings}

We presented SignFlow-SLT, a unified model for translating continuous Russian Sign Language (RSL) and Signed Russian (SR) directly from RGB video into written Russian, including the recognition of fingerspelling embedded in continuous signing, without gloss annotations for continuous utterances. Our results highlight the complementary roles of training data composition, model architecture, and training strategy in improving SLT performance.

\textbf{Training data.} We constructed a corpus of 2.33 million videos totaling approximately 6,100 hours (V19). The final models were trained on V18, comprising 2.16 million videos. Our structured data collection method enables controlled expansion of lexical coverage and the construction of progressively more challenging nested training subsets. However, our experiments indicate that, beyond a certain corpus size, improving the naturalness of training utterances can be more beneficial than further increasing the amount of structured data. Freely formulated utterances collected from RSL signers made the largest contribution to improving translation quality on natural signing. YouTube data also yielded substantial improvements relative to the amount of additional training data. Structured data collection and the collection of naturally produced signing thus serve complementary purposes.

\textbf{Architecture and training strategy.} We proposed a two-level video encoder combining local spatiotemporal processing with long-range dependency modeling, together with FaceCrop, a face-guided video cropping method. Experiments demonstrated the benefits of stagewise training, progressing from isolated sign recognition pretraining to continuous SLT with a lightweight LM and subsequently a full-size pretrained LM. Despite grammatical differences between RSL and SR, joint training on both signing varieties improves RSL translation.

\textbf{Fingerspelling within a unified SLT model.} Our experiments show that simply adding fingerspelling samples to the SLT training corpus is insufficient for reliable recognition of unseen fingerspelled words. The ablation study demonstrates the complementary benefits of synthetic fingerspelling and the auxiliary spelling task. Trained on V18, the final models achieved \(1-\mathrm{CER}\) scores of 91.5\% for the mBART-based model and 94.0\% for T5Gemma 2 on the Znaki test set. These results demonstrate that low character error rates can be achieved within a unified SLT model, without a separate fingerspelling recognizer.

\textbf{Long-video processing.} Encoding overlapping video chunks reduces memory requirements and enables the processing of longer video sequences. Activation checkpointing, dynamic batching, and load balancing further improve distributed training efficiency, enabling the processing of longer signed utterances and multi-sentence texts.

\textbf{Translation quality evaluation.} We demonstrated the limitations of conventional lexical metrics for assessing semantic accuracy in sign language translation. Our LLM-as-a-judge metric, calibrated against expert ratings, achieved a Spearman rank correlation of 0.92 with human judgments, compared with 0.57 for BLEU-4. A locally deployed evaluator based on Gemma 4 31B enables semantic evaluation without relying on external LLM APIs. Of the off-the-shelf metrics examined, COMET performed best (0.87) and was selected for regular model evaluation during training.

Together, the proposed methods substantially reduced the gap in semantic evaluation scores between automatic and professional translation of natural signing. On the Free test, the mean semantic score increased from 3.47 to 4.22 on a five-point scale, compared with 4.48 for professional interpreter translations. These gains reflect the combined effects of changes in training data composition, model architecture, and training strategy.

\subsection{Limitations}

\textbf{Topical coverage and linguistic naturalness.} Despite its scale, the corpus remains limited in topical and grammatical diversity, partly because a substantial portion of the signed utterances was elicited from predefined written Russian sentences. High translation scores on the Golden test should not be interpreted as evidence of equally strong performance on natural signing. The Free test better reflects naturally produced signing but remains limited in topical coverage, signer diversity, and recording conditions.

\textbf{Effect of signer overlap.} Our primary evaluation protocol ensures that target texts do not overlap between training and test sets, but allows signer overlap. In our V14 experiments, signer-independent evaluation resulted in a median COMET decrease of approximately two points on a 0--100 scale. Although these results suggest that the model generalizes to unseen signers, the observed performance gap should not be treated as a universal correction factor for the final model's scores. Further evaluation on test sets with neither signer nor target-text overlap is needed.

\textbf{Video recording conditions.} FaceCrop reduces sensitivity to variations in signer position and scale but does not address hand occlusion, low video resolution, unusual camera viewpoints, or relevant body regions being outside the field of view. Robustness to these factors requires systematic investigation.

\textbf{Fingerspelling.} The reported \(1-\mathrm{CER}\) scores of 92--94\% measure the unified SLT model's ability to recognize fingerspelled sequences on the specialized Znaki test set. We did not separately evaluate the recognition accuracy of fingerspelled words embedded in continuous signed utterances. Moreover, CER does not fully reflect the semantic consequences of errors: even a single character error in a proper name may change the identity of the referenced entity.

\textbf{Video duration.} Overlapping chunking mitigates the video encoder's memory constraints, but the maximum supported video duration remains constrained by the language model's input sequence length limit. The technical ability to process long videos does not guarantee that discourse context, cross-sentence dependencies, and spatial reference relations will be preserved accurately when translating connected texts.

\textbf{Semantic reliability.} A high mean translation quality score does not rule out critical semantic errors, particularly those involving negation, numerical information, proper names, and logical relations. Similarly, strong aggregate correlations between automatic metrics and expert judgments do not guarantee reliable evaluation of individual translations. The evaluated reference-based metrics assess generated translations against reference texts rather than the original signing videos, making their reliability dependent on reference translation quality. Comparable mean evaluation scores do not imply comparable translation reliability across different communication settings.

\textbf{Experimental configurations and released model.} Our experiments used different corpus versions and model configurations. Results obtained with individual experimental configurations do not necessarily reflect the performance of the publicly released model.

\subsection{Future Work}

Our findings suggest the following directions for future research:

\begin{itemize}
\item Expanding the corpus of natural signing with freely formulated utterances, dialogues, multi-sentence discourse, and videos from independent sources, with an emphasis on the real-world communication needs of RSL users.
\item Constructing dedicated evaluation sets to systematically assess the effects of topic, signer variability, recording conditions, video duration, and embedded fingerspelling.
\item Developing methods for long-video translation that preserve discourse context and semantic dependencies across sentences.
\item Improving semantic reliability through the detection of critical semantic errors and the development of confidence estimation methods for generated translations.
\item Developing training strategies for heterogeneous datasets that jointly account for data composition, task complexity, and model capacity.
\end{itemize}

Overall, our results demonstrate the potential of gloss-free RGB-based SLT for practical Russian Sign Language translation. The public release of the SignFlow-SLT model and software (\url{https://github.com/ai-forever/SignFlow-SLT}) provides a foundation for further research and the development of accessible technologies that facilitate communication between deaf and hearing people and improve access to digital services.

\bibliography{main}

\begin{thebibliography}{58}
\providecommand{\natexlab}[1]{#1}

\bibitem[{Albanie et~al.(2021)Albanie, Varol, Momeni, Bull, Afouras, Chowdhury, Fox, Woll, Cooper, McParland, and Zisserman}]{albanie2021BBCOxfordBritishSign}
Samuel Albanie, G{\"u}l Varol, Liliane Momeni, Hannah Bull, Triantafyllos Afouras, Himel Chowdhury, Neil Fox, Bencie Woll, Rob Cooper, Andrew McParland, and Andrew Zisserman. 2021.
\newblock \href {https://doi.org/10.48550/arXiv.2111.03635} {{BBC-Oxford British Sign Language Dataset}}.
\newblock \emph{Preprint}, arXiv:2111.03635.
\newblock Technical report.

\bibitem[{Artiaga et~al.(2025)Artiaga, Kamila, Afli, Lynch, and Hasanuzzaman}]{artiagaRethinkingSignLanguage2025}
Keren Artiaga, Sabyasachi Kamila, Haithem Afli, Conor Lynch, and Mohammed Hasanuzzaman. 2025.
\newblock \href {https://doi.org/10.18653/v1/2025.findings-emnlp.997} {Rethinking sign language translation: The impact of signer dependence on model evaluation}.
\newblock In \emph{Findings of the Association for Computational Linguistics: EMNLP 2025}, pages 18379--18391, Suzhou, China. Association for Computational Linguistics.

\bibitem[{Banerjee and Lavie(2005)}]{banerjeeMETEORAutomaticMetric2005}
Satanjeev Banerjee and Alon Lavie. 2005.
\newblock \href {https://aclanthology.org/W05-0909/} {{METEOR}: An automatic metric for {MT} evaluation with improved correlation with human judgments}.
\newblock In \emph{Proceedings of the ACL Workshop on Intrinsic and Extrinsic Evaluation Measures for Machine Translation and/or Summarization}, pages 65--72, Ann Arbor, Michigan. Association for Computational Linguistics.

\bibitem[{Camgoz et~al.(2018)Camgoz, Hadfield, Koller, Ney, and Bowden}]{camgoz2018neural}
Necati~Cihan Camgoz, Simon Hadfield, Oscar Koller, Hermann Ney, and Richard Bowden. 2018.
\newblock \href {https://doi.org/10.1109/CVPR.2018.00812} {Neural sign language translation}.
\newblock In \emph{Proceedings of the IEEE Conference on Computer Vision and Pattern Recognition (CVPR)}, pages 7784--7793.

\bibitem[{Chen et~al.(2025)Chen, Zhou, Huang, Wan, Hu, Shi, Liang, Lei, and Zhang}]{chen2024C2RLContentContext}
Zhigang Chen, Benjia Zhou, Yiqing Huang, Jun Wan, Yibo Hu, Hailin Shi, Yanyan Liang, Zhen Lei, and Du~Zhang. 2025.
\newblock \href {https://doi.org/10.1109/TCSVT.2025.3553052} {{C$^{2}$RL}: Content and context representation learning for gloss-free sign language translation and retrieval}.
\newblock \emph{IEEE Transactions on Circuits and Systems for Video Technology}, 35(9):8533--8544.

\bibitem[{Chen et~al.(2024)Chen, Zhou, Li, Wan, Lei, Jiang, Lu, and Zhao}]{chen2024factorized}
Zhigang Chen, Benjia Zhou, Jun Li, Jun Wan, Zhen Lei, Ning Jiang, Quan Lu, and Guoqing Zhao. 2024.
\newblock \href {https://aclanthology.org/2024.lrec-main.620/} {{Factorized Learning Assisted with Large Language Model for Gloss-free Sign Language Translation}}.
\newblock In \emph{Proceedings of the 2024 Joint International Conference on Computational Linguistics, Language Resources and Evaluation (LREC-COLING 2024)}, pages 7071--7081, Torino, Italia. ELRA and ICCL.

\bibitem[{{DeafNet}(2026)}]{deafnetVOGInterpreters2026}
{DeafNet}. 2026.
\newblock \href {https://www.deafnet.ru/new.phtml?c=70&id=26593} {Материалы деловой программы ВОГ}.

\bibitem[{Duarte et~al.(2021)Duarte, Palaskar, Ventura, Ghadiyaram, DeHaan, Metze, Torres, and Giro-i Nieto}]{duarte2021how2sign}
Amanda Duarte, Shruti Palaskar, Lucas Ventura, Deepti Ghadiyaram, Kenneth DeHaan, Florian Metze, Jordi Torres, and Xavier Giro-i Nieto. 2021.
\newblock \href {https://doi.org/10.1109/CVPR46437.2021.00276} {{How2Sign}: A large-scale multimodal dataset for continuous {American} sign language}.
\newblock In \emph{Proceedings of the IEEE/CVF Conference on Computer Vision and Pattern Recognition (CVPR)}, pages 2735--2744.

\bibitem[{Gong et~al.(2024)Gong, Foo, He, Rahmani, and Liu}]{gong2024llms}
Jia Gong, Lin~Geng Foo, Yixuan He, Hossein Rahmani, and Jun Liu. 2024.
\newblock \href {https://doi.org/10.1109/CVPR52733.2024.01738} {{LLMs are Good Sign Language Translators}}.
\newblock In \emph{Proceedings of the IEEE/CVF Conference on Computer Vision and Pattern Recognition (CVPR)}, pages 18362--18372.

\bibitem[{Grenoble(1992)}]{grenoble1992OverviewRussianSign}
Lenore~A. Grenoble. 1992.
\newblock \href {https://doi.org/10.1353/sls.1992.0027} {An overview of russian sign language}.
\newblock \emph{Sign Language Studies}, 77:321--338.

\bibitem[{Gueuwou et~al.(2023)Gueuwou, Siake, Leong, and M{\"u}ller}]{gueuwou2023jwsign}
Shester Gueuwou, Sophie Siake, Colin Leong, and Mathias M{\"u}ller. 2023.
\newblock \href {https://doi.org/10.18653/v1/2023.findings-emnlp.664} {{JWSign}: A highly multilingual corpus of {Bible} translations for more diversity in sign language processing}.
\newblock In \emph{Findings of the Association for Computational Linguistics: EMNLP 2023}, pages 9907--9927, Singapore. Association for Computational Linguistics.

\bibitem[{Hu et~al.(2023)Hu, Pu, Zhou, and Li}]{hu2022CollaborativeMultilingualContinuous}
H.~Hu, J.~Pu, W.~Zhou, and H.~Li. 2023.
\newblock \href {https://doi.org/10.1109/TMM.2022.3223260} {{Collaborative Multilingual Continuous Sign Language Recognition: A Unified Framework}}.
\newblock \emph{IEEE Transactions on Multimedia}, 25:7559--7570.

\bibitem[{Jang et~al.(2025)Jang, Raajesh, Momeni, Varol, and Zisserman}]{jang2025context}
Youngjoon Jang, Haran Raajesh, Liliane Momeni, G{\"u}l Varol, and Andrew Zisserman. 2025.
\newblock \href {https://openaccess.thecvf.com/content/CVPR2025/html/Jang_Lost_in_Translation_Found_in_Context_Sign_Language_Translation_with_CVPR_2025_paper.html} {Lost in translation, found in context: Sign language translation with contextual cues}.
\newblock In \emph{Proceedings of the IEEE/CVF Conference on Computer Vision and Pattern Recognition (CVPR)}, pages 8742--8752.

\bibitem[{Jiao et~al.(2024)Jiao, Min, and Chen}]{jiaoVisualAlignmentPretraining2025}
Peiqi Jiao, Yuecong Min, and Xilin Chen. 2024.
\newblock \href {https://doi.org/10.1007/978-3-031-72946-1_20} {{Visual Alignment Pre-training for Sign Language Translation}}.
\newblock In \emph{Computer Vision -- ECCV 2024}, volume 15100 of \emph{Lecture Notes in Computer Science}, pages 349--367. Springer.

\bibitem[{Johnston(2010)}]{johnston2010auslan}
Trevor Johnston. 2010.
\newblock \href {https://doi.org/10.1075/ijcl.15.1.05joh} {From archive to corpus: Transcription and annotation in the creation of signed language corpora}.
\newblock \emph{International Journal of Corpus Linguistics}, 15(1):106--131.

\bibitem[{Joshi et~al.(2024)Joshi, Mohanty, Kanakanti, Mangla, Choudhary, Barbate, and Modi}]{joshi2024isign}
Abhinav Joshi, Romit Mohanty, Mounika Kanakanti, Andesha Mangla, Sudeep Choudhary, Monali Barbate, and Ashutosh Modi. 2024.
\newblock \href {https://doi.org/10.18653/v1/2024.findings-acl.643} {i{S}ign: A benchmark for {Indian} {Sign} {Language} processing}.
\newblock In \emph{Findings of the Association for Computational Linguistics: ACL 2024}, pages 10827--10844, Bangkok, Thailand. Association for Computational Linguistics.

\bibitem[{Joshi et~al.(2025)Joshi, Sharma, Singh, and Modi}]{joshiPoseStitchSLTLinguisticallyInspired2025}
Abhinav Joshi, Vaibhav Sharma, Sanjeet Singh, and Ashutosh Modi. 2025.
\newblock \href {https://doi.org/10.18653/v1/2025.emnlp-main.698} {{P}ose{S}titch-{SLT}: Linguistically inspired pose-stitching for end-to-end sign language translation}.
\newblock In \emph{Proceedings of the 2025 Conference on Empirical Methods in Natural Language Processing}, pages 13834--13853, Suzhou, China. Association for Computational Linguistics.

\bibitem[{Kapitanov et~al.(2023)Kapitanov, Kvanchiani, Nagaev, and Petrova}]{kapitanovSlovoRussianSign2023}
Alexander Kapitanov, Karina Kvanchiani, Alexander Nagaev, and Elizaveta Petrova. 2023.
\newblock \href {https://doi.org/10.1007/978-3-031-44137-0_6} {Slovo: {Russian} sign language dataset}.
\newblock In \emph{Computer Vision Systems}, volume 14253 of \emph{Lecture Notes in Computer Science}, pages 63--73, Cham. Springer.

\bibitem[{Kocmi and Federmann(2023)}]{kocmi2023gemba}
Tom Kocmi and Christian Federmann. 2023.
\newblock \href {https://aclanthology.org/2023.eamt-1.19/} {Large language models are state-of-the-art evaluators of translation quality}.
\newblock In \emph{Proceedings of the 24th Annual Conference of the European Association for Machine Translation}, pages 193--203, Tampere, Finland. European Association for Machine Translation.

\bibitem[{Korotaev et~al.(2026)Korotaev, Surovtsev, Kapitanov, Kvanchiani, and Nagaev}]{korotaevHandReaderAdvancedTechniques2026}
Pavel Korotaev, Petr Surovtsev, Alexander Kapitanov, Karina Kvanchiani, and Alexander Nagaev. 2026.
\newblock \href {https://doi.org/10.18653/2026.wslp-1.19} {{H}and{R}eader: Advanced techniques for efficient fingerspelling recognition}.
\newblock In \emph{Proceedings of the Second Workshop on Sign Language Processing}, pages 193--202, Budapest, Hungary. Association for Computational Linguistics.

\bibitem[{Kvanchiani et~al.(2025)Kvanchiani, Kraynov, Petrova, Surovtsev, Nagaev, and Kapitanov}]{kvanchiani2024TrainingStrategiesIsolated}
Karina Kvanchiani, Roman Kraynov, Elizaveta Petrova, Petr Surovtsev, Alexander Nagaev, and Alexander Kapitanov. 2025.
\newblock \href {https://doi.org/10.24132/JWSCG.2025-3} {{Training Strategies for Isolated Sign Language Recognition}}.
\newblock \emph{Journal of WSCG}, 33(1-2).

\bibitem[{Li et~al.(2020{\natexlab{a}})Li, Rodriguez, Yu, and Li}]{li2020WLASL}
Dongxu Li, Cristian Rodriguez, Xin Yu, and Hongdong Li. 2020{\natexlab{a}}.
\newblock \href {https://doi.org/10.1109/WACV45572.2020.9093512} {{Word-level Deep Sign Language Recognition from Video: A New Large-scale Dataset and Methods Comparison}}.
\newblock In \emph{Proceedings of the IEEE/CVF Winter Conference on Applications of Computer Vision (WACV)}, pages 1459--1469.

\bibitem[{Li et~al.(2020{\natexlab{b}})Li, Xu, Yu, Zhang, Swift, Suominen, and Li}]{li2020tspnet}
Dongxu Li, Chenchen Xu, Xin Yu, Kaihao Zhang, Benjamin Swift, Hanna Suominen, and Hongdong Li. 2020{\natexlab{b}}.
\newblock \href {https://proceedings.neurips.cc/paper_files/paper/2020/hash/8c00dee24c9878fea090ed070b44f1ab-Abstract.html} {{TSPNet}: Hierarchical feature learning via temporal semantic pyramid for sign language translation}.
\newblock In \emph{Advances in Neural Information Processing Systems}, volume~33, pages 12034--12045.

\bibitem[{Li et~al.(2022)Li, Wu, Fan, Mangalam, Xiong, Malik, and Feichtenhofer}]{li2022mvitv2}
Yanghao Li, Chao-Yuan Wu, Haoqi Fan, Karttikeya Mangalam, Bo~Xiong, Jitendra Malik, and Christoph Feichtenhofer. 2022.
\newblock \href {https://doi.org/10.1109/CVPR52688.2022.00476} {{MViTv2}: Improved multiscale vision transformers for classification and detection}.
\newblock In \emph{Proceedings of the IEEE/CVF Conference on Computer Vision and Pattern Recognition (CVPR)}, pages 4804--4814.

\bibitem[{Li et~al.(2025)Li, Zhou, Zhao, Wu, Hu, and Li}]{li2025UniSignUnifiedSign}
Z.~Li, W.~Zhou, W.~Zhao, K.~Wu, H.~Hu, and H.~Li. 2025.
\newblock \href {https://proceedings.iclr.cc/paper_files/paper/2025/hash/260a14acce2a89dad36adc8eefe7c59e-Abstract-Conference.html} {{Uni-Sign: Toward Unified Sign Language Understanding at Scale}}.
\newblock In \emph{International Conference on Learning Representations}.

\bibitem[{Lin(2004)}]{linROUGEPackageAutomatic2004}
Chin-Yew Lin. 2004.
\newblock \href {https://aclanthology.org/W04-1013/} {{ROUGE}: A package for automatic evaluation of summaries}.
\newblock In \emph{Text Summarization Branches Out}, pages 74--81, Barcelona, Spain. Association for Computational Linguistics.

\bibitem[{Liu et~al.(2020)Liu, Gu, Goyal, Li, Edunov, Ghazvininejad, Lewis, and Zettlemoyer}]{liuMultilingualDenoisingPretraining2020}
Yinhan Liu, Jiatao Gu, Naman Goyal, Xian Li, Sergey Edunov, Marjan Ghazvininejad, Mike Lewis, and Luke Zettlemoyer. 2020.
\newblock \href {https://doi.org/10.1162/tacl_a_00343} {{Multilingual Denoising Pre-training for Neural Machine Translation}}.
\newblock \emph{Transactions of the Association for Computational Linguistics}, 8:726--742.

\bibitem[{Liu et~al.(2024)Liu, Yang, Huang, Zhang, Huang, Wei, Deng, Sun, and Zhang}]{liu2024calibrating}
Yuxuan Liu, Tianchi Yang, Shaohan Huang, Zihan Zhang, Haizhen Huang, Furu Wei, Weiwei Deng, Feng Sun, and Qi~Zhang. 2024.
\newblock \href {https://aclanthology.org/2024.lrec-main.237/} {Calibrating {LLM}-based evaluator}.
\newblock In \emph{Proceedings of the 2024 Joint International Conference on Computational Linguistics, Language Resources and Evaluation (LREC-COLING 2024)}, pages 2638--2656, Torino, Italia. ELRA and ICCL.

\bibitem[{Low et~al.(2025)Low, Mercanoglu~Sincan, and Bowden}]{lowSAGESegmentAwareGlossFree2025}
J.~H. Low, O.~Mercanoglu~Sincan, and R.~Bowden. 2025.
\newblock \href {https://openaccess.thecvf.com/content/ICCV2025W/MSLR/html/Low_SAGE_Segment-Aware_Gloss-Free_Encoding_for_Token-Efficient_Sign_Language_Translation_ICCVW_2025_paper.html} {{SAGE: Segment-Aware Gloss-Free Encoding for Token-Efficient Sign Language Translation}}.
\newblock In \emph{Proceedings of the IEEE/CVF International Conference on Computer Vision Workshops}, pages 5011--5020.

\bibitem[{Mercanoglu~Sincan et~al.(2025)Mercanoglu~Sincan, Low, Asasi, and Bowden}]{sincan2025unbiased}
Ozge Mercanoglu~Sincan, Jian~He Low, Sobhan Asasi, and Richard Bowden. 2025.
\newblock \href {https://doi.org/10.1016/j.cviu.2025.104498} {Gloss-free sign language translation: An unbiased evaluation of progress in the field}.
\newblock \emph{Computer Vision and Image Understanding}, 261:104498.

\bibitem[{Min et~al.(2021)Min, Hao, Chai, and Chen}]{min2021visual}
Yuecong Min, Aiming Hao, Xiujuan Chai, and Xilin Chen. 2021.
\newblock \href {https://doi.org/10.1109/ICCV48922.2021.01134} {{Visual Alignment Constraint for Continuous Sign Language Recognition}}.
\newblock In \emph{Proceedings of the IEEE/CVF International Conference on Computer Vision (ICCV)}, pages 11542--11551.

\bibitem[{Ovodov et~al.(2025)Ovodov, Surovtsev, Kvanchiani, Kapitanov, and Nagaev}]{ovodovLogosWellTemperedPretrain2025}
Ilya Ovodov, Petr Surovtsev, Karina Kvanchiani, Alexander Kapitanov, and Alexander Nagaev. 2025.
\newblock \href {https://doi.org/10.18653/v1/2025.emnlp-main.1238} {{Logos as a Well-Tempered Pre-train for Sign Language Recognition}}.
\newblock In \emph{Proceedings of the 2025 Conference on Empirical Methods in Natural Language Processing}, pages 24340--24353, Suzhou, China. Association for Computational Linguistics.

\bibitem[{Papineni et~al.(2002)Papineni, Roukos, Ward, and Zhu}]{papineniBleuMethodAutomatic2002}
Kishore Papineni, Salim Roukos, Todd Ward, and Wei-Jing Zhu. 2002.
\newblock \href {https://doi.org/10.3115/1073083.1073135} {{BLEU}: a method for automatic evaluation of machine translation}.
\newblock In \emph{Proceedings of the 40th Annual Meeting of the Association for Computational Linguistics}, pages 311--318, Philadelphia, Pennsylvania, USA. Association for Computational Linguistics.

\bibitem[{Plavunov and Ebzeeva(2026)}]{plavunov2026rsl}
I.~N. Plavunov and Y.~N. Ebzeeva. 2026.
\newblock \href {https://doi.org/10.22363/2687-0088-50181} {Artificial intelligence in russian sign language recognition: Bridging sign phonology and translation systems}.
\newblock \emph{Russian Journal of Linguistics}, 30(3):531--556.

\bibitem[{Popovi{\'c}(2015)}]{popovicChrFCharacterNgram2015}
Maja Popovi{\'c}. 2015.
\newblock \href {https://doi.org/10.18653/v1/W15-3049} {chr{F}: character n-gram {F}-score for automatic {MT} evaluation}.
\newblock In \emph{Proceedings of the Tenth Workshop on Statistical Machine Translation}, pages 392--395, Lisbon, Portugal. Association for Computational Linguistics.

\bibitem[{Rei et~al.(2020)Rei, Stewart, Farinha, and Lavie}]{reiCOMETNeuralFramework2020}
Ricardo Rei, Craig Stewart, Ana~C. Farinha, and Alon Lavie. 2020.
\newblock \href {https://doi.org/10.18653/v1/2020.emnlp-main.213} {{COMET}: A neural framework for {MT} evaluation}.
\newblock In \emph{Proceedings of the 2020 Conference on Empirical Methods in Natural Language Processing (EMNLP)}, pages 2685--2702, Online. Association for Computational Linguistics.

\bibitem[{Schulder et~al.(2024)Schulder, Blanck, Hanke, Hofmann, Hong, Jeziorski, König, König, Konrad, Langer, Nishio, and Rathmann}]{schulder2024dgs}
Marc Schulder, Dolly Blanck, Thomas Hanke, Ilona Hofmann, Sung-Eun Hong, Olga Jeziorski, Lutz König, Susanne König, Reiner Konrad, Gabriele Langer, Rie Nishio, and Christian Rathmann. 2024.
\newblock \href {https://doi.org/10.25592/uhhfdm.14231} {Data statement for the public {DGS Corpus}}.
\newblock Technical Report AP06-2020-01, version 3, Universität Hamburg.

\bibitem[{Shi et~al.(2022)Shi, Brentari, Shakhnarovich, and Livescu}]{shi2022openasl}
Bowen Shi, Diane Brentari, Gregory Shakhnarovich, and Karen Livescu. 2022.
\newblock \href {https://doi.org/10.18653/v1/2022.emnlp-main.427} {Open-domain sign language translation learned from online video}.
\newblock In \emph{Proceedings of the 2022 Conference on Empirical Methods in Natural Language Processing}, pages 6365--6379, Abu Dhabi, United Arab Emirates. Association for Computational Linguistics.

\bibitem[{Shi et~al.(2019)Shi, Martinez Del~Rio, Keane, Brentari, Shakhnarovich, and Livescu}]{shi2019FingerspellingRecognitionWild}
Bowen Shi, Aurora Martinez Del~Rio, Jonathan Keane, Diane Brentari, Greg Shakhnarovich, and Karen Livescu. 2019.
\newblock \href {https://doi.org/10.1109/ICCV.2019.00550} {{Fingerspelling Recognition in the Wild with Iterative Visual Attention}}.
\newblock In \emph{Proceedings of the IEEE/CVF International Conference on Computer Vision (ICCV)}, pages 5400--5409.

\bibitem[{Sincan and Keles(2020)}]{sincan2020AUTSLLargeScale}
Ozge~Mercanoglu Sincan and Hacer~Yalim Keles. 2020.
\newblock \href {https://doi.org/10.1109/ACCESS.2020.3028072} {{AUTSL}: A large scale multi-modal {Turkish} sign language dataset and baseline methods}.
\newblock \emph{IEEE Access}, 8:181340--181355.

\bibitem[{Surovtsev et~al.(2026{\natexlab{a}})Surovtsev, Korotaev, Nagaev, and Kapitanov}]{surovtsevZnakiRussianFingerspelling2026}
Petr Surovtsev, Pavel Korotaev, Alexander Nagaev, and Alexander Kapitanov. 2026{\natexlab{a}}.
\newblock \href {https://aclanthology.org/2026.wslp-1.20/} {Znaki: A {R}ussian fingerspelling recognition dataset}.
\newblock In \emph{Proceedings of the Second Workshop on Sign Language Processing}, pages 203--212, Budapest, Hungary. Association for Computational Linguistics.

\bibitem[{Surovtsev et~al.(2026{\natexlab{b}})Surovtsev, Nagaev, Kvanchiani, Petrova, and Kapitanov}]{surovtsevBukvaRussianSign2026}
Petr Surovtsev, Alexander Nagaev, Karina Kvanchiani, Elizaveta Petrova, and Alexander Kapitanov. 2026{\natexlab{b}}.
\newblock \href {https://aclanthology.org/2026.wslp-1.15/} {Bukva: {R}ussian {S}ign {L}anguage alphabet}.
\newblock In \emph{Proceedings of the Second Workshop on Sign Language Processing}, pages 147--161, Budapest, Hungary. Association for Computational Linguistics.

\bibitem[{Tang et~al.(2020)Tang, Tran, Li, Chen, Goyal, Chaudhary, Gu, and Fan}]{tang2020MultilingualTranslationExtensible}
Yuqing Tang, Chau Tran, Xian Li, Peng-Jen Chen, Naman Goyal, Vishrav Chaudhary, Jiatao Gu, and Angela Fan. 2020.
\newblock \href {https://doi.org/10.48550/arXiv.2008.00401} {{Multilingual Translation with Extensible Multilingual Pretraining and Finetuning}}.
\newblock \emph{Preprint}, arXiv:2008.00401.

\bibitem[{Tanzer(2025)}]{tanzer2025fingerspelling}
Garrett Tanzer. 2025.
\newblock \href {https://doi.org/10.18653/v1/2025.naacl-long.19} {Fingerspelling within sign language translation}.
\newblock In \emph{Proceedings of the 2025 Conference of the Nations of the Americas Chapter of the Association for Computational Linguistics: Human Language Technologies (Volume 1: Long Papers)}, pages 385--464, Albuquerque, New Mexico. Association for Computational Linguistics.

\bibitem[{Tanzer and Zhang(2025)}]{tanzer2025youtubesl25}
Garrett Tanzer and Biao Zhang. 2025.
\newblock \href {https://proceedings.iclr.cc/paper_files/paper/2025/hash/cbbb65dc108e8ac2f82cba25bc5992fc-Abstract-Conference.html} {{YouTube-SL-25}: A large-scale, open-domain multilingual sign language parallel corpus}.
\newblock In \emph{International Conference on Learning Representations}.

\bibitem[{Uthus et~al.(2023)Uthus, Tanzer, and Georg}]{uthus2023youtube}
David Uthus, Garrett Tanzer, and Manfred Georg. 2023.
\newblock \href {https://proceedings.neurips.cc/paper_files/paper/2023/hash/5c61452daca5f0c260e683b317d13a3f-Abstract-Datasets_and_Benchmarks.html} {{YouTube-ASL}: A large-scale, open-domain {American} sign language-{English} parallel corpus}.
\newblock In \emph{Advances in Neural Information Processing Systems}, volume~36, pages 29029--29047.

\bibitem[{Varol et~al.(2021)Varol, Momeni, Albanie, Afouras, and Zisserman}]{varol2021ReadAttendTemporal}
G{\"u}l Varol, Liliane Momeni, Samuel Albanie, Triantafyllos Afouras, and Andrew Zisserman. 2021.
\newblock \href {https://doi.org/10.1109/CVPR46437.2021.01658} {{Read and Attend: Temporal Localisation in Sign Language Videos}}.
\newblock In \emph{Proceedings of the IEEE/CVF Conference on Computer Vision and Pattern Recognition (CVPR)}, pages 16857--16866.

\bibitem[{Wei and Chen(2023)}]{wei2023ImprovingContinuousSign}
F.~Wei and Y.~Chen. 2023.
\newblock \href {https://openaccess.thecvf.com/content/ICCV2023/html/Wei_Improving_Continuous_Sign_Language_Recognition_with_Cross-Lingual_Signs_ICCV_2023_paper.html} {{Improving Continuous Sign Language Recognition with Cross-lingual Signs}}.
\newblock In \emph{Proceedings of the IEEE/CVF International Conference on Computer Vision}, pages 23612--23621.

\bibitem[{Wong et~al.(2024)Wong, Camgoz, and Bowden}]{wong2024sign2gpt}
Ryan Wong, Necati~Cihan Camgoz, and Richard Bowden. 2024.
\newblock \href {https://openreview.net/forum?id=LqaEEs3UxU} {{Sign2GPT}: Leveraging large language models for gloss-free sign language translation}.
\newblock In \emph{The Twelfth International Conference on Learning Representations (ICLR)}.

\bibitem[{Wu et~al.(2023)Wu, Peng, and Yu}]{wu2023yunet}
Wei Wu, Hanyang Peng, and Shiqi Yu. 2023.
\newblock \href {https://doi.org/10.1007/s11633-023-1423-y} {{YuNet}: A tiny millisecond-level face detector}.
\newblock \emph{Machine Intelligence Research}, 20(5):656--665.

\bibitem[{Yazdani et~al.(2026)Yazdani, Hamidullah, Espa{\~n}a-Bonet, Avramidis, and van Genabith}]{yazdani2026evaluation}
Shakib Yazdani, Yasser Hamidullah, Cristina Espa{\~n}a-Bonet, Eleftherios Avramidis, and Josef van Genabith. 2026.
\newblock \href {https://doi.org/10.63317/4n2sooe4fb2i} {A critical study of automatic evaluation in sign language translation}.
\newblock In \emph{Proceedings of the Fifteenth Language Resources and Evaluation Conference}, pages 9535--9548, Palma de Mallorca, Spain. ELRA Language Resource Association.

\bibitem[{Yin et~al.(2022)Yin, Zhao, Jin, Zhang, Zeng, and He}]{yin2022MLSLTMultilingualSign}
A.~Yin, Z.~Zhao, W.~Jin, M.~Zhang, X.~Zeng, and X.~He. 2022.
\newblock \href {https://openaccess.thecvf.com/content/CVPR2022/html/Yin_MLSLT_Towards_Multilingual_Sign_Language_Translation_CVPR_2022_paper.html} {{MLSLT: Towards Multilingual Sign Language Translation}}.
\newblock In \emph{Proceedings of the IEEE/CVF Conference on Computer Vision and Pattern Recognition}, pages 5109--5119.

\bibitem[{Zhang et~al.(2025)Zhang, Suganthan, Liu, Philippov, Dua, Hora, Black, Martins, Sanseviero, Pathak, Hardin, Visin, Zhang, Kenealy, Yin, Song, Lacombe, Joulin, Warkentin, and Roberts}]{zhangT5Gemma2Seeing2025}
Biao Zhang, Paul Suganthan, Ga{\"e}l Liu, Ilya Philippov, Sahil Dua, Ben Hora, Kat Black, Gus Martins, Omar Sanseviero, Shreya Pathak, Cassidy Hardin, Francesco Visin, Jiageng Zhang, Kathleen Kenealy, Qin Yin, Xiaodan Song, Olivier Lacombe, Armand Joulin, Tris Warkentin, and Adam Roberts. 2025.
\newblock \href {https://doi.org/10.48550/arXiv.2512.14856} {{T5Gemma 2}: Seeing, reading, and understanding longer}.
\newblock \emph{Preprint}, arXiv:2512.14856.
\newblock Technical report.

\bibitem[{Zhang et~al.(2024)Zhang, Tanzer, and Firat}]{zhang2024ScalingSignLanguage}
Biao Zhang, Garrett Tanzer, and Orhan Firat. 2024.
\newblock \href {https://proceedings.neurips.cc/paper_files/paper/2024/hash/ced76a666704e381c3039871ffe558ee-Abstract-Conference.html} {{Scaling Sign Language Translation}}.
\newblock In \emph{Advances in Neural Information Processing Systems}, volume~37, pages 114018--114047.

\bibitem[{Zhou et~al.(2023)Zhou, Chen, Clap{\'e}s, Wan, Liang, Escalera, Lei, and Zhang}]{zhouGlossfreeSignLanguage2023}
Benjia Zhou, Zhigang Chen, Albert Clap{\'e}s, Jun Wan, Yanyan Liang, Sergio Escalera, Zhen Lei, and Du~Zhang. 2023.
\newblock \href {https://openaccess.thecvf.com/content/ICCV2023/html/Zhou_Gloss-Free_Sign_Language_Translation_Improving_from_Visual-Language_Pretraining_ICCV_2023_paper.html} {{Gloss-Free Sign Language Translation: Improving from Visual-Language Pretraining}}.
\newblock In \emph{Proceedings of the IEEE/CVF International Conference on Computer Vision (ICCV)}, pages 20871--20881.

\bibitem[{Zhou et~al.(2021)Zhou, Zhou, Qi, Pu, and Li}]{zhou2021csldaily}
Hao Zhou, Wengang Zhou, Weizhen Qi, Junfu Pu, and Houqiang Li. 2021.
\newblock \href {https://openaccess.thecvf.com/content/CVPR2021/html/Zhou_Improving_Sign_Language_Translation_With_Monolingual_Data_by_Sign_Back-Translation_CVPR_2021_paper.html} {Improving sign language translation with monolingual data by sign back-translation}.
\newblock In \emph{Proceedings of the IEEE/CVF Conference on Computer Vision and Pattern Recognition (CVPR)}, pages 1316--1325.

\bibitem[{{Всероссийское общество глухих}(2024)}]{vogAbout2024}
{Всероссийское общество глухих}. 2024.
\newblock \href {https://voginfo.ru/about/} {О ВОГ}.
\newblock Данные статистического отчёта за 2024 год.

\bibitem[{{НИУ ВШЭ}(2025)}]{hseRSLInterpreters2025}
{НИУ ВШЭ}. 2025.
\newblock \href {https://www.hse.ru/news/science/1097901284.html} {Лингвисты впервые описали историю подготовки переводчиков русского жестового языка}.

\end{thebibliography}
\end{document}